\documentclass{article}

\usepackage{iclr2027_conference,times}
\newcommand{\showdraftnotes}{0}

\usepackage[T1]{fontenc}
\usepackage{microtype}
\usepackage{mathtools,amssymb,amsthm,bm}
\usepackage{graphicx}
\usepackage{array,booktabs,tabularx}
\usepackage{xcolor}

\usepackage{colortbl}
\usepackage{float}
\usepackage{thmtools,thm-restate}
\usepackage{mdframed}
\usepackage{needspace}
\usepackage{xparse,xspace,relsize,pifont,etoolbox}

\floatstyle{ruled}
\newfloat{algorithm}{tbp}{loa}
\floatname{algorithm}{Algorithm}

\usepackage{wrapfig}
\restylefloat{algorithm}
\newcommand{\finishwrap}{%
  \par
  \ifnum\value{WF@wrappedlines}>1
    \vspace{\dimexpr\value{WF@wrappedlines}\baselineskip-\baselineskip\relax}%
  \fi
  \WFclear}

\providecommand{\showdraftnotes}{1}
\ifnum\showdraftnotes=1
  \usepackage[textsize=tiny]{todonotes}
\else
  \usepackage[disable,textsize=tiny]{todonotes}
\fi

\usepackage{hyperref}
\definecolor{paperlink}{HTML}{812846}
\definecolor{papercite}{HTML}{936E4C}
\hypersetup{colorlinks=true,linkcolor=paperlink,
  urlcolor=papercite,citecolor=papercite}
\usepackage[capitalize,noabbrev]{cleveref}

\newcommand{\norm}[1]{\left\lVert#1\right\rVert}

\NewDocumentCommand{\E}{g}{\mathbb{E}\IfNoValueF{#1}{\left[#1\right]}}

\DeclareMathOperator*{\argmin}{arg\,min}

\DeclareMathOperator{\lmo}{lmo}

\definecolor{bgcolor}{rgb}{0.76,0.88,0.50}
\definecolor{bgcolor0}{rgb}{0.93,0.99,1}
\definecolor{bgcolor1}{rgb}{0.8,1,1}
\definecolor{bgcolor2}{rgb}{0.8,1,0.8}
\definecolor{bgcolor3}{rgb}{0.50,0.90,0.50}
\definecolor{mydarkgreen}{RGB}{39,130,67}
\definecolor{mydarkorange}{RGB}{236,147,14}
\definecolor{mydarkred}{RGB}{192,47,25}
\definecolor{ruby}{RGB}{155,17,30}
\definecolor{chili}{RGB}{191,0,0}
\definecolor{sangria}{RGB}{146,0,10}
\definecolor{burgundy}{RGB}{128,0,32}
\definecolor{darkred}{RGB}{132,0,0}
\definecolor{cherry}{RGB}{192,0,0}

\theoremstyle{plain}
\newtheorem{theorem}{Theorem}
\newtheorem{lemma}{Lemma}
\newtheorem{proposition}{Proposition}
\newtheorem{corollary}{Corollary}

\theoremstyle{definition}
\newtheorem{definition}{Definition}
\newtheorem{assumption}{Assumption}

\NewDocumentEnvironment{Definition}{O{}}
  {\ifstrempty{#1}{\begin{definition}}{\begin{definition}[#1]}}{\end{definition}}
\theoremstyle{plain}
\crefname{algorithm}{Algorithm}{Algorithms}
\crefname{assumption}{Assumption}{Assumptions}

\NewDocumentCommand{\prooflink}{O{Proof} m}{\hyperref[#2]{#1}}

\DeclareRobustCommand{\resultref}[2]{#1~\ref{#2}}
\NewDocumentEnvironment{proofof}{m m}
  {\begin{proof}[Proof of \resultref{#1}{#2}]}{\end{proof}}
\newcommand*{\sketchproofname}{Sketch of Proof}

\newcommand{\restatementtext}{}
\DeclareRobustCommand{\restatementheading}{\restatementtext}
\newtheorem*{restateinner}{\restatementheading}
\theoremstyle{definition}
\newtheorem*{restatedefinitioninner}{\restatementheading}
\theoremstyle{plain}
\NewDocumentEnvironment{restate-theorem}{O{} m}
  {\renewcommand{\restatementtext}{\resultref{Theorem}{#2} (detailed statement)}%
   \ifstrempty{#1}{\begin{restateinner}}{\begin{restateinner}[#1]}}{\end{restateinner}}
\NewDocumentEnvironment{restate-lemma}{O{} m}
  {\renewcommand{\restatementtext}{\resultref{Lemma}{#2} (restated)}%
   \ifstrempty{#1}{\begin{restateinner}}{\begin{restateinner}[#1]}}{\end{restateinner}}
\NewDocumentEnvironment{restate-proposition}{O{} m}
  {\renewcommand{\restatementtext}{\resultref{Proposition}{#2} (restated)}%
   \ifstrempty{#1}{\begin{restateinner}}{\begin{restateinner}[#1]}}{\end{restateinner}}
\NewDocumentEnvironment{restate-corollary}{O{} m}
  {\renewcommand{\restatementtext}{\resultref{Corollary}{#2} (restated)}%
   \ifstrempty{#1}{\begin{restateinner}}{\begin{restateinner}[#1]}}{\end{restateinner}}
\NewDocumentEnvironment{restate-assumption}{O{} m}
  {\renewcommand{\restatementtext}{\resultref{Assumption}{#2} (restated)}%
   \ifstrempty{#1}{\begin{restatedefinitioninner}}{\begin{restatedefinitioninner}[#1]}}{\end{restatedefinitioninner}}
\NewDocumentEnvironment{restate-definition}{O{} m}
  {\renewcommand{\restatementtext}{\resultref{Definition}{#2} (restated)}%
   \ifstrempty{#1}{\begin{restatedefinitioninner}}{\begin{restatedefinitioninner}[#1]}}{\end{restatedefinitioninner}}

\mdfdefinestyle{paperbox}{
  hidealllines=true,backgroundcolor=gray!13,
  skipabove=8pt,skipbelow=8pt,
  innertopmargin=4pt,innerbottommargin=4pt,
  innerleftmargin=5pt,innerrightmargin=5pt}
\newmdenv[style=paperbox]{myboxed}
\NewDocumentEnvironment{boxedtheorem}{O{}}
  {\begin{myboxed}\ifstrempty{#1}{\begin{theorem}}{\begin{theorem}[#1]}}
  {\end{theorem}\end{myboxed}}
\NewDocumentEnvironment{restate-boxedtheorem}{O{} m}
  {\begin{myboxed}\begin{restate-theorem}[#1]{#2}}
  {\end{restate-theorem}\end{myboxed}}
\NewDocumentEnvironment{boxedlemma}{O{}}
  {\begin{myboxed}\ifstrempty{#1}{\begin{lemma}}{\begin{lemma}[#1]}}
  {\end{lemma}\end{myboxed}}
\NewDocumentEnvironment{restate-boxedlemma}{O{} m}
  {\begin{myboxed}\begin{restate-lemma}[#1]{#2}}
  {\end{restate-lemma}\end{myboxed}}
\NewDocumentEnvironment{boxedproposition}{O{}}
  {\begin{myboxed}\ifstrempty{#1}{\begin{proposition}}{\begin{proposition}[#1]}}
  {\end{proposition}\end{myboxed}}
\NewDocumentEnvironment{restate-boxedproposition}{O{} m}
  {\begin{myboxed}\begin{restate-proposition}[#1]{#2}}
  {\end{restate-proposition}\end{myboxed}}
\NewDocumentEnvironment{boxedcorollary}{O{}}
  {\begin{myboxed}\ifstrempty{#1}{\begin{corollary}}{\begin{corollary}[#1]}}
  {\end{corollary}\end{myboxed}}
\NewDocumentEnvironment{restate-boxedcorollary}{O{} m}
  {\begin{myboxed}\begin{restate-corollary}[#1]{#2}}
  {\end{restate-corollary}\end{myboxed}}
\NewDocumentEnvironment{boxedassumption}{O{}}
  {\begin{myboxed}\ifstrempty{#1}{\begin{assumption}}{\begin{assumption}[#1]}}
  {\end{assumption}\end{myboxed}}
\NewDocumentEnvironment{restate-boxedassumption}{O{} m}
  {\begin{myboxed}\begin{restate-assumption}[#1]{#2}}
  {\end{restate-assumption}\end{myboxed}}
\NewDocumentEnvironment{boxeddefinition}{O{}}
  {\begin{myboxed}\ifstrempty{#1}{\begin{definition}}{\begin{definition}[#1]}}
  {\end{definition}\end{myboxed}}
\NewDocumentEnvironment{restate-boxeddefinition}{O{} m}
  {\begin{myboxed}\begin{restate-definition}[#1]{#2}}
  {\end{restate-definition}\end{myboxed}}

\usepackage{url}

\title{PipeTempo: Stagewise Accumulation for\\Asynchronous Pipeline-Parallel Training}
\author{Artavazd Maranjyan\textsuperscript{1}\thanks{Equal contribution.},\quad
  Philip Zmushko\textsuperscript{2}\footnotemark[1]\kern0.42em\thanks{Work done while visiting EPFL.},\quad
  Dan Alistarh\textsuperscript{2},\quad
  Volkan Cevher\textsuperscript{1}\\
  \normalfont\textsuperscript{1}\'Ecole Polytechnique F\'ed\'erale de Lausanne\quad
  \textsuperscript{2}Institute of Science and Technology Austria
}
\hypersetup{
  pdftitle={PipeTempo: Stagewise Accumulation for Asynchronous Pipeline-Parallel Training},
  pdfauthor={Artavazd Maranjyan, Philip Zmushko, Dan Alistarh, Volkan Cevher}
}
\iclrfinalcopy

\begin{document}
\maketitle
\lhead{Preprint}

\begin{abstract}
In GPU-rich language-model pretraining, large concurrent batches can improve hardware utilization, but synchronous training combines them into large batches per optimizer update, leaving fewer optimizer updates within a fixed token budget. We show that asynchronous training can improve model quality with smaller update batches at the same concurrent batch size and token budget, despite stale gradients. We introduce PipeTempo, which sets each pipeline stage's accumulation interval from its local delay. Later stages use smaller batches and update more often, enabling more frequent updates than PipeDream-2BW while limiting local staleness to one update and retaining at most two weight versions per stage. We generalize the convergence analysis of stochastic conditional-gradient updates with momentum to coupled pipeline stages with arbitrary fixed accumulation intervals. Under an expected $\mu$-Kurdyka--\L{}ojasiewicz condition, we prove convergence for both PipeTempo and PipeDream, preserving the synchronous method's leading $\widetilde O(\varepsilon^{-3})$ stochastic complexity for expected loss gap $\varepsilon$. Language-model pretraining experiments with Muon on FineWeb-Edu show lower validation loss than synchronous training, PipeDream, and PipeDream-2BW at matched token budgets and large concurrent batch sizes.
\end{abstract}

\section{Introduction}\label{sec:introduction}
\enlargethispage{\baselineskip}%
\begin{wrapfigure}[24]{r}{0.49\textwidth}
\centering
\includegraphics[width=\linewidth]{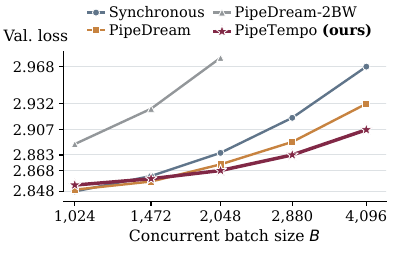}
\caption{Final validation loss of SmolLM2-135M after 2.71B tokens, for pipeline depth $S=8$. $B$ is the concurrent batch size and equals the synchronous update batch; PipeDream and PipeTempo use microbatches of $B/8$ sequences. Asynchronous methods additionally use weight prediction (WP) \citep{chen2022sapipe} or Error Feedback (EF) \citep{zmushko2026onestep} to compensate for delay. PipeDream and PipeTempo, which update on smaller batches, scale to large $B$ better than synchronous training.}
\label{fig:batch-teaser}
\end{wrapfigure}
In this work, we show that \emph{asynchronous optimization can improve
large-scale training in GPU-rich settings}: when synchronous batches are
too large, the benefit of more
frequent updates can outweigh the cost of stale gradients. We consider
a setting where a large GPU cluster is available and the goal is to
pretrain a language model of a given architecture and size on a \emph{fixed token
budget} as quickly as possible, while preserving model quality.
Spreading a fixed amount of work across more GPUs leaves less computation
per GPU. Using each GPU efficiently as the cluster grows can therefore require
more work in parallel, which in turn means processing more tokens at the
same time. Synchronous training combines these tokens into one
optimizer step, increasing the batch size.

\begin{figure}[t]
\centering
\includegraphics[width=\linewidth]{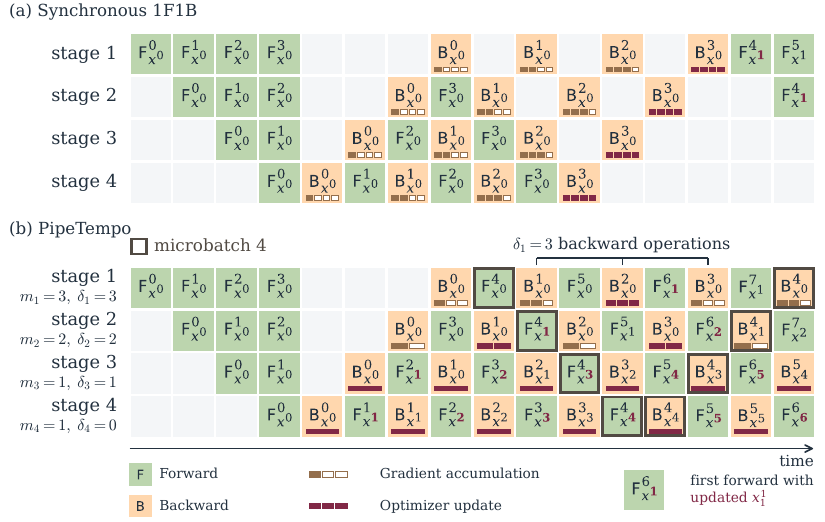}
\caption{(a) Synchronous 1F1B with four microbatches per update;
(b) PipeTempo with accumulation intervals $(3,2,1,1)$.
Both use the same microbatch size and time scale.
$F^t$ and $B^t$ denote the forward and backward of microbatch $t$;
$x^k$ is a stage-local weight version. In (b), counting the backwards between
the outlined $F^4$ and $B^4$ gives $\delta_s=S-s$; the bracket marks
$B^1,B^2,B^3$ at stage 1. Segmented indicators count gradients since the last update;
full indicators mark updates. Setting all $m_s=1$ recovers
PipeDream with the same operation order, but an update after every
backward and correspondingly different version labels.
Appendix~\ref{app:schedules} compares the schedules
and weight versions of PipeDream, PipeDream-2BW, and PipeTempo.}
\label{fig:pipeline-delay}\label{fig:pipeline}
\end{figure}

Larger batches, however, do not remain useful indefinitely. Beyond a
\emph{critical batch size}, increasing the batch gives diminishing
reductions in the number of optimizer steps needed to reach a target
loss \citep{mccandlish2018empirical,zhang2025criticalbatch,merrill2025critical-cbs2}.
Under a fixed token budget, excessively large batches can lead to worse
final loss even after tuning the learning rate
\citep{bergsma2025powerlines,li2025steplaw}. This happens because larger
batches leave fewer optimizer steps within the same budget, and the
reduction in gradient noise may no longer compensate for the loss of
updates. Despite considerable effort to develop optimizers that tolerate
larger batches \citep{you2017lars,you2020lamb}, this remains a challenge,
including for Muon \citep{jordan2024muon}, which has recently gained popularity for language-model
pretraining \citep{muon2025practical,kimiteam2025kimiK2}.
This limitation also appears in theory: for stochastic
conditional-gradient methods closely aligned with Muon, \citet{bst} derive
a convergence bound that stops improving and eventually worsens as batch
size grows under a fixed token budget.

The batch needed to use a large GPU cluster efficiently can exceed the
range that is useful for optimization. Within a given synchronous setup,
keeping the batch smaller can instead mean lower GPU utilization,
limiting how much the available hardware can accelerate training. Recent reports
from practitioners suggest that this tradeoff is already shaping
large-scale training decisions. For example, the Falcon-H1 report
describes limiting batch-size growth to balance throughput against
convergence \citep{falcon2025h1}. Similar considerations appear in other
recent training reports
\citep{zyphra2025zaya1,ajroldi2026openeurollm,cheon2026axk1}.

This tension raises a practical question: can we keep the GPUs well
utilized without making each update batch too large? Asynchronous
optimization offers a way to do so \citep{recht2011hogwild}. Instead of
waiting to combine all concurrent work into one batch, it applies
completed gradients while the remaining computations continue. This
allows more frequent updates with smaller batches, at the cost of some
gradients becoming stale before they are applied.

We study this approach in pipeline-parallel training. PipeDream, a
pioneering asynchronous pipeline-parallel method
\citep{narayanan2019pipedream}, uses a one-forward-one-backward (1F1B)
schedule: in steady state, each stage alternates forward and backward
passes and updates after every microbatch's backward pass. The
forward--backward operation order is illustrated in
Figure~\ref{fig:pipeline-delay}(b).
Other microbatches continue through the pipeline while that stage
updates, so training does not repeatedly stop to drain and refill the
pipeline. This allows each stage to update using a single microbatch
rather than accumulating a large batch before every step.

However, this aggressive reduction in batch size comes at the cost of
increasing gradient staleness. For $S$ stages
numbered from input to output, stage $s$ performs $\delta_s=S-s$ other
backward passes between a microbatch's forward and backward in steady
state, as illustrated in Figure~\ref{fig:schedule-comparison}(a) in Appendix~\ref{app:schedules}. Since every
backward triggers an update, the gradient is applied to weights that
are already $\delta_s$ local updates newer. This staleness grows
with pipeline depth $S$.
Frequent updates also come with a memory cost: preserving
forward--backward consistency requires storing up to $\delta_s+1$
weight versions per stage.

PipeDream-2BW \citep{narayanan2021memory} addresses these staleness and
memory costs while retaining the same 1F1B operation order. It
accumulates $m\ge S$ microbatches before each update, using the same
window at every stage. Together with coordinated weight-version
selection, this limits gradient staleness to one update and requires
only two weight versions per stage, independently of pipeline depth.
\citet{zmushko2026onestep} show that Muon can closely approach
synchronous training quality under a one-step delay, but their batch-size
sweeps also show that the gap grows at larger batch sizes.
However, accumulating at least $S$ microbatches at every
stage gives up the small update batches that motivated our turn to
asynchrony, leaving the original batch-size problem unresolved.
In our fixed-token-budget comparison, PipeDream-2BW's final validation
loss increases with batch size, and its gap to PipeDream
widens (Figure~\ref{fig:batch-teaser}).

Our goal is to move closer to PipeDream's update frequency while
retaining PipeDream-2BW's bounds on staleness and weight storage.
With the microbatch size fixed, this requires accumulating fewer
microbatches. The stages' different positions suggest
how to do this.
The first stage must wait for a microbatch to travel through the rest of the
network and back. By contrast, the last stage can run its backward immediately
after its forward, so $\delta_S=0$. Yet PipeDream-2BW makes both stages
wait for the same number of gradients, unnecessarily increasing the
last stage's batch per update. This leads to our design question:
\emph{How small can each stage's update batch be while limiting its local
staleness to one update?}

We introduce PipeTempo, where each stage \emph{updates at its own tempo}:
stage $s$ uses the accumulation interval $m_s=\max\{1,\delta_s\}$.
Under ordered pipeline execution
with weight stashing, this is the shortest fixed interval that limits
local staleness to one update. Each stage averages its accumulated
gradients and then calls
the optimizer once; later stages use smaller batches and update more
often. The last stage updates after every microbatch, as in PipeDream,
while earlier stages accumulate enough to control their staleness and
weight-storage cost. Each backward uses weights at most one local update old.
Figure~\ref{fig:pipeline-delay}(b) shows this schedule for four stages.
PipeTempo reduces the update batch wherever the pipeline permits it.

\Needspace{4\baselineskip}
\paragraph{Contributions.}\label{sec:contributions}
\textbf{(i) Smaller update batches with controlled staleness.}
We introduce PipeTempo (Algorithm~\ref{alg:pipeline}), which sets each
stage's accumulation interval from its local delay so that later stages
use smaller batches and update more often
(Figure~\ref{fig:pipeline-delay}(b)). It enables more frequent updates than
PipeDream-2BW \citep{narayanan2021memory} while limiting local staleness
to one update and retaining at most two weight versions per stage
(Proposition~\ref{prop:storage}).
The accumulation rule can be used with any stage-local optimizer.

\textbf{(ii) A general convergence theory for stagewise accumulation.}
We extend the analysis of stochastic conditional gradient (SCG)
\citep{scion,bst} to coupled pipeline stages with arbitrary fixed
accumulation intervals. Appendix~\ref{app:theorem} bounds the loss
of the returned model with stage-specific learning rates and
momentum, including a Nesterov correction. Under an expected
$\mu$-Kurdyka--\L{}ojasiewicz ($\mu$-KL) condition at the gradient reads,
Corollary~\ref{thm:main} gives matched parameter choices for both
exponential moving average (EMA) and Nesterov momentum. With either choice, PipeTempo and ordered,
weight-stashed PipeDream retain synchronous SCG's leading
$\widetilde O(\varepsilon^{-3})$ stochastic complexity.

\textbf{(iii) Smaller update batches can outweigh the cost of staleness.}
In language-model pretraining with Muon, PipeTempo outperforms synchronous
training and PipeDream+EF at the largest tested concurrent batch sizes
with matched token budgets. With selective weight prediction, it recovers
roughly half the loss gap between synchronous runs at large and optimal
batch sizes. A zero-delay reference isolates how gradient delay affects
loss while keeping stagewise batches and update frequencies fixed. We
ablate accumulation weights, update schedules, and weight prediction
(Appendix~\ref{app:empirical-analysis}).
Section~\ref{sec:systems-result} and Appendix~\ref{app:throughput} report
throughput, peak memory and an iso-time loss comparison.

\section{Related Work}\label{sec:related-work}

Our analysis builds on SCG methods with momentum \citep{scion}. Under a $\mu$-KL condition,
\citet{bst} derive bounds that predict how the benefits of larger batches
saturate and eventually reverse under a fixed token budget. Their
language-model experiments support these predicted regimes and stepsize
scalings. This empirical agreement motivates extending the SCG framework
to asynchronous pipeline training.

Gradient accumulation already plays a role in controlling
pipeline staleness. ADL uses uniform accumulation and provides convergence
guarantees for SGD \citep{zhuang2021accumulated}. AMDP combines accumulation
with synchronized replicas across multiple pipeline directions. Its analysis
covers SGD, momentum SGD, and Adam-type updates under a one-step
delayed-gradient model, but not methods based on a linear minimization oracle (LMO) \citep{chen2026amdp}. PACI uses accumulation and local flow control to retain
one weight copy per stage; its theory bounds forward--backward weight
inconsistency but does not establish optimization convergence
\citep{elam2026breakingbubble}. PipeTempo sets each stage's accumulation
interval from its own delay, enabling more frequent updates at later
stages while preserving matching forward and backward weights.

Other pipeline convergence analyses cover Adam-type updates
\citep{jung2026mitigating} and randomized stale-block SGD
\citep{ilin2026pp}. These guarantees do not cover SCG updates with unequal
accumulation intervals under ordered 1F1B execution. We jointly analyze
such updates at mixed-version reads under an expected $\mu$-KL condition,
retaining synchronous SCG's leading stochastic convergence order.
Appendix~\ref{app:related-work} discusses further related methods.

\section{PipeTempo}\label{sec:algorithm}
We consider the stochastic optimization problem
\[
\textstyle
\min_{x\in\mathcal X} F(x),\qquad
F(x)=\E_\xi[f(x;\xi)],\qquad
\mathcal X=\prod_{s=1}^S\mathcal X_s,
\]
where $f(x;\xi)$ is the loss on microbatch $\xi$.
The model parameters $x=(x_1,\ldots,x_S)$ are partitioned into $S$
blocks, with $x_s\in\mathcal X_s$ assigned to pipeline stage $s$
on a separate GPU.

\paragraph{Pipeline execution and weight versions.}\label{sec:motivation}
Independent microbatches $\xi_t$, indexed by
$t=0,1,\ldots$, pass forward through stages $1,\ldots,S$; their losses
are then backpropagated in the reverse direction. An upstream stage must
wait for a microbatch's downstream backward before computing its own
gradient. Meanwhile, it can process other microbatches. We use the ordered
1F1B schedule in
Figure~\ref{fig:pipeline-delay}(b): in steady state, each stage alternates
forwards and backwards, processing microbatches in order in each direction.
$F^t$ and $B^t$ identify the matching operations of microbatch $t$.

Synchronous 1F1B (Figure~\ref{fig:pipeline-delay}(a))
drains the pipeline between update batches \citep{narayanan2021memory}.
PipeTempo (Figure~\ref{fig:pipeline-delay}(b)) updates stages while other
microbatches remain in flight, so weights may change between a forward and
its matching backward. A backward could use these newer weights, but would then generally
not compute the gradient of its original forward. We adopt PipeDream's
weight stashing: each forward selects the latest local weights and retains
that version for its matching backward \citep{narayanan2019pipedream}.
Microbatches sharing a version use one buffer.

The stage's position determines how much other work
intervenes. In steady state, stage $s$ performs $\delta_s$ other backwards
between a microbatch's forward and backward, where
\[
\textstyle
\delta_s=S-s.
\]
During startup, this count is $\min\{t,\delta_s\}$.
For the outlined microbatch in Figure~\ref{fig:pipeline-delay}(b), stage 1
executes $B^1,B^2,B^3$ between $F^4$ and $B^4$, whereas stage 4 executes
none. Earlier stages therefore have more opportunities for weights to
change before the matching backward.

PipeTempo uses accumulation to keep updates frequent
while retaining at most one old weight version. Stage $s$ updates every
$m_s\ge1$ backwards. A replaced version can remain needed for up to
$\delta_s$ further backwards; spacing updates by at least this interval
lets its buffer be reused at the next update. Shorter waits therefore
permit more frequent updates. Each backward uses its forward's stashed
weights, while the window's average updates the latest weights.

Let $x_s^k$ denote stage $s$'s weights after $k$ local
optimizer updates. When forward $t$ starts,
$\max\{t-\delta_s,0\}$ backwards have completed locally. Dividing this
count by $m_s$ and taking the floor counts completed update windows and
therefore gives the version selected by that forward:
\begin{equation}
\textstyle
y_s^t=x_s^{v_s(t)},\qquad
v_s(t)=\left\lfloor\frac{\max\{t-\delta_s,0\}}{m_s}\right\rfloor,
\qquad g_s^t=\nabla_s f(y^t;\xi_t),
\label{eq:reads}
\end{equation}
Here $y^t=(y_1^t,\ldots,y_S^t)$ combines the versions
selected across stages. In Figure~\ref{fig:pipeline-delay}(b),
$y^4=(x_1^0,x_2^1,x_3^3,x_4^4)$. These reads occur at different physical
times and can have different local version indices. Matching
forward/backward weights ensure that the stages compute blocks of the same
full-model gradient $\nabla f(y^4;\xi_4)$, with the blocks becoming available
as the backward traverses the pipeline.

\paragraph{Choosing the accumulation interval.}\label{sec:storage}
Local staleness counts a stage's updates between a forward and its
matching backward. We count buffers beyond the current weights,
excluding activations, optimizer state, and workspace.

\Needspace{11\baselineskip}
\begin{proposition}[Local staleness and weight storage]\label{prop:storage}
For any fixed integer $m_s\ge1$, $\lceil\delta_s/m_s\rceil$ bounds both
local staleness and the number of additional weight buffers at stage $s$.
Both bounds are tight.
\end{proposition}
\begin{proof}
Before backward $t$, local staleness is
$\lfloor t/m_s\rfloor-v_s(t)\le\lceil\delta_s/m_s\rceil$,
with equality at $t=\delta_s+m_s-1$.
Replaced versions remain needed for at most $\delta_s$ backwards.
Updates occur every $m_s$ backwards; freeing buffers before coincident
updates leaves at most $\lceil\delta_s/m_s\rceil$ old versions.
In a continuing run, each version's last forward immediately precedes
replacement, giving the full $\delta_s$-backward lifetime and attaining
the storage bound after $\lceil\delta_s/m_s\rceil$ updates.
\end{proof}

Both bounds are at most one exactly when $m_s\ge\delta_s$.
PipeTempo chooses the shortest interval:
\[
\textstyle
\boxed{\textstyle m_s=\max\{1,\delta_s\}=\max\{1,S-s\}.}
\]
Later stages therefore use smaller update batches and
update more frequently at a fixed microbatch budget. Each stage retains
at most two weight copies; the output stage updates after every backward
and needs only its current copy.

PipeTempo permits mixed-version reads across stages.
PipeDream-2BW \citep{narayanan2021memory} instead uses a common window
$m\ge S$ and coordinates version selection: newly created weights may
wait before being selected by a forward. PipeTempo always selects the
latest local weights. Uniform accumulation alone would therefore not
reproduce PipeDream-2BW; Appendix~\ref{app:schedules} compares the schedules.

\paragraph{Accumulation and optimizer updates.}
Stages complete their windows independently.
Changing $m_s$ changes the update batch while preserving the microbatch
size and 1F1B operation order.

\Needspace{13\baselineskip}
\begin{wrapalgorithm}{r}{0.52\textwidth}
\caption{PipeTempo with SCG at stage $s$}\label{alg:pipeline}
\begin{tabbing}
\hspace{0.7em}\=\hspace{0.7em}\=\kill
Initially $d_s=\bar g_s=0$.\\
\textbf{Forward $t$:} use $y_s^t=x_s$.\\
\textbf{Backward $t$:}\\
\>Compute $g_s^t$ using $y_s^t$.\\
\>$\bar g_s\gets\bar g_s+g_s^t/m_s$.\\
\>\textbf{If} $m_s$ divides $t+1$:\\
\>\>$d_s\gets(1-\alpha_s)d_s+\alpha_s\bar g_s$.\\
\>\>$x_s\gets(1-\gamma_s)x_s+\gamma_s\eta\lmo_s(d_s)$.\\
\>\>$\bar g_s\gets0$.
\end{tabbing}
\end{wrapalgorithm}
\leavevmode
Stage $s$ averages each complete window of raw gradients,
\begin{equation}
\textstyle
\bar g_s^k=\frac1{m_s}\sum_{j=km_s}^{(k+1)m_s-1}g_s^j,
\label{eq:window-average}
\end{equation}
\leavevmode
then passes $\bar g_s^k$ to its optimizer for one step
and resets the accumulator. Momentum and weights stay fixed within the
window. This allows a stage-local optimizer to be used without modifying
its internal updates.

For the convergence analysis, we use SCG \citep{scion}.
Starting from $d_s^0=0$, each window updates momentum and
weights as follows, for $k\ge0$:
\begin{align}
\textstyle d_s^{k+1}&\textstyle =(1-\alpha_s)d_s^k+\alpha_s\bar g_s^k,
\notag\\
\textstyle x_s^{k+1}&\textstyle =(1-\gamma_s)x_s^k+
\gamma_s\eta\lmo_s(d_s^{k+1}).
\label{eq:publication}
\end{align}

With the layerwise norm choices of \citet{scion}, these updates
recover the constrained \textsc{Scion} form, applied here to each stage's
accumulated gradient. The SCG framework is closely aligned with Muon
\citep{bst}, which we use in the experiments.

Here $\lmo_s(d)\in\argmin_{\norm{u}_s\le1}\langle d,u\rangle$,
for a chosen norm $\norm{\cdot}_s$ on $\mathcal X_s$.
The EMA coefficient is $0<\alpha_s\le1$, and $\gamma_s>0$ is the
stage stepsize. The radius $\eta>0$ controls the norm of the weights,
as in \citet{bst}. Equivalently,~\eqref{eq:publication} uses weight-decay coefficient $1/\eta$.
\finishwrap

\section{Theory}\label{sec:results}
We bound the number of microbatches SCG needs to reach
a target expected loss gap. Each stage contributes a block of the
same full-model gradient at the mixed read $y^t$. Other stages can
change $\nabla_s F(y^t)$ even while $y_s^t$ stays fixed, so the analysis
treats the stage updates jointly.

For the ordered pipeline, $\delta_s=S-s$. The analysis allows any
fixed integer windows $m_s\ge1$ and nonnegative integer delays with the read
rule~\eqref{eq:reads}. Define
\[
\textstyle
M=\max_s m_s,\qquad H=\max_s(\delta_s+m_s-1).
\]
Here $M$ is the largest window, and $H$ bounds the combined delay from
pipeline execution and accumulation: $t-m_s v_s(t)\le H$.
We consider integer horizons $T\ge M$.

Once the $T$ admitted microbatches have finished, stage $s$ has made
$\lfloor T/m_s\rfloor$ updates. Let $K_T=\min_s m_s\lfloor T/m_s\rfloor$ be the earliest of
the stages' last complete-window boundaries. The returned model is
$x^{\mathrm{out}}=(x_s^{\lfloor T/m_s\rfloor})_s$.

\paragraph{Assumptions.}\label{sec:assumptions}
Each $\mathcal X_s$ is a finite-dimensional real inner-product space.
We use the product norm $\norm{x}=\max_s\norm{x_s}_s$ and its dual
$\norm{h}_*=\sum_s\norm{h_s}_{s,*}$.
Let $\rho>0$ be a norm-equivalence constant satisfying
$\norm{h}_*\le\rho\norm{h}_2$, where $\norm{\cdot}_2$ is induced by
the product inner product. Each stage LMO uses a fixed measurable
choice of minimizer, with $\lmo_s(0)=0$.

\begin{assumption}[Smoothness]\label{ass:smooth}
$F$ is differentiable, and there exists $L>0$ such that
\[
\textstyle
\norm{\nabla F(x)-\nabla F(y)}_*\le L\norm{x-y}
\qquad\text{for all }x,y\in\mathcal X.
\]
\end{assumption}
\begin{assumption}[Expected $\mu$-KL]\label{ass:kl}
Let $F_*:=\inf_{x\in\mathcal X}F(x)>-\infty$.
There exists $\mu>0$ such that
\[
\textstyle
\E[\norm{\nabla F(y^t)}_*]\ge\mu\E[F(y^t)-F_*],
\qquad 0\le t<K_T.
\]
\end{assumption}
We use the $\mu$-KL inequality of \citet{bst} in expectation at the
actual gradient reads, starting with $y^0=x^0$.
\begin{assumption}[Unbiasedness and bounded variance]\label{ass:noise}
The microbatches $\xi_t$ are independent draws from the law of $\xi$.
The jointly measurable stochastic gradient is unbiased and has bounded
variance:
\[
\textstyle
\E_\xi[\nabla f(x;\xi)]=\nabla F(x),\qquad
\E_\xi[\norm{\nabla f(x;\xi)-\nabla F(x)}_2^2]\le\sigma^2
\]
for all $x\in\mathcal X$ and some $\sigma\ge0$.
\end{assumption}

\paragraph{EMA and Nesterov.}
Keep the EMA update for $d_s^{k+1}$ in Algorithm~\ref{alg:pipeline}
and use $\lmo_s(u_s^{k+1})$ in the weight update, where
\[
u_s^{k+1}=(1-\omega\alpha_s)d_s^{k+1}
 +\omega\alpha_s\bar g_s^k,\qquad \omega\in\{0,1\}.
\]
With $\omega=0$, we use the updated EMA buffer directly. With $\omega=1$,
we mix it with the current window's average as in Muon's Nesterov
momentum step~\citep{jordan2024muon}. Both use the same pipeline read rule.

\paragraph{Matched scaling.}
The choices $\gamma_s=m_s\gamma$ and $\alpha_s=1-(1-\alpha)^{m_s}$
match the effective stepsize and EMA retention per microbatch across stages.

\Needspace{8\baselineskip}
\phantomsection\label{sec:selection}
\begin{theorem}[Matched scaling for EMA and Nesterov]\label{thm:matched-scaling}
Fix $x^0$ and a target $0<\varepsilon<F(x^0)-F_*$. For either momentum
variant, use the matched parameters and logarithmic radius of
Section~\ref{app:parameters}, assuming this radius is at least $2\norm{x^0}$.
If Assumptions~\ref{ass:smooth}--\ref{ass:noise} hold for the prescribed
runs with a common $\mu$, the returned model satisfies
$\E[F(x^{\mathrm{out}})-F_*]\le\varepsilon$ with a sufficient microbatch budget
\begin{equation}
\boxed{\displaystyle
T=\widetilde O\!\left(
\max\left\{
\frac{L(H+M)}{\mu^2\varepsilon},\quad
\frac{L\rho^2\sigma^2}{\mu^4\varepsilon^3}
\right\}\right).}
\label{eq:complexity}
\end{equation}
\end{theorem}

The \hyperref[app:parameters-proof]{proof in Appendix~\ref*{app:parameters}}
applies the general finite-horizon bound of
\hyperref[thm:stagewise-general]{Theorem~\ref*{thm:stagewise-general}
(Appendix~\ref*{app:stagewise-general})}
to both momentum variants and gives the explicit budgets. Interpolating
the stage updates lets us analyze descent on a common microbatch clock.
We bound the gradient-tracking error using the actual reads and transfer
the resulting loss bound to the returned weights.

\paragraph{PipeDream and PipeTempo.}
Setting $m_s=1$ and $\delta_s=S-s$ recovers ordered, weight-stashed
PipeDream with SCG and $\alpha_s=\alpha$.
For $S\ge2$, PipeDream
has $(M,H)=(1,S-1)$ and PipeTempo has $(M,H)=(S-1,2S-3)$.
Thus their schedule terms $H+M$ are $S$ and $3S-4$, respectively.
For either fixed choice of momentum, the two schedules have the
same stochastic term under common valid problem constants.
Both have $M=1$ and $H=0$ for a single stage. For fixed
geometry and $\sigma>0$, the matched prescription retains the
$\widetilde O(\varepsilon^{-3})$ order of synchronous SCG~\citep{bst}.

Section~\ref{app:stagewise-parameters} compares four EMA prescriptions
and their dependence on $M$. Section~\ref{app:nesterov} gives the
corresponding Nesterov analysis for both shared-momentum profiles.
Appendix~\ref{app:toy-experiments} tests the four EMA prescriptions on
a coupled problem with a verified read-based KL condition.

\BeforeBeginEnvironment{wraptable}{\Needspace{18\baselineskip}}
\section{Experiments}\label{sec:experiments}

\subsection{Setup and baselines}\label{sec:setup}

We pretrain SmolLM2 models \citep{allal2025smollm2} with 135M and 360M
parameters on FineWeb-Edu \citep{penedo2024fineweb} at a context length of
1024. While our theory analyzes SCG, our experiments follow
\citet{zmushko2026onestep} and use Muon with Nesterov momentum
\citep{jordan2024muon}, which they found robust to 1-step gradient delay.
For PipeTempo, we use stage learning rates $\gamma_s=\gamma\sqrt{m_s}$
and a momentum coefficient shared across stages within each run.
This configuration performed slightly better than that of
Corollary~\ref{thm:main} (Appendix~\ref{app:stagewise-profiles}), and
Sections~\ref{app:stagewise-parameters} and~\ref{app:nesterov} extend
the analysis to it.
The main setting trains the 135M model at the Chinchilla budget of
20 tokens per parameter \citep{hoffmann2022training-chinchilla};
the 360M model at the same ratio and the 135M model at $5\times$ the
budget separate the effects of model size and token budget.
For each setting, we locate the optimal synchronous batch $B^\star$
and compare methods on a grid from $2B^\star$ to $8B^\star$.
For $S$ stages processing microbatches of $b$ sequences,
we define the concurrent batch size as $B=Sb$: the aggregate batch across
stages when all are active. At the same concurrent batch size,
synchronous training combines $B$ sequences into one optimizer update,
whereas PipeTempo's stage $s$ updates on $m_sb=m_sB/S$ sequences
(Figure~\ref{fig:batch-teaser}).
We use $S\in\{8,16\}$ stages of contiguous layers;
$S=16$ matches the pipeline depth used by DeepSeek-V3
\citep{deepseekai2025deepseekv3technicalreport}.
For the loss comparisons we emulate stage delays with optimizer-step
hooks in data-parallel training, and for timing and memory measurements
we use a distributed Megatron-LM pipeline.
We sweep the base learning rate on a $\sqrt2$-spaced ladder and report the best final evaluation loss.
Appendix~\ref{app:experiments} gives the full recipe and per-method momentum.

\textbf{Baselines.}
We compare against synchronous training and the 2 asynchronous schedules
that bracket PipeTempo: PipeDream-2BW \citep{narayanan2021memory}, which
accumulates a common window of $S$ microbatches at every stage, and
PipeDream \citep{narayanan2019pipedream}, which updates after every
microbatch and keeps $\delta_s+1$ weight versions at stage $s$.
Both are
run with the update-level Error Feedback correction of
\citet{zmushko2026onestep}, which improved both schedules in that work;
we write PipeDream-2BW+EF and PipeDream+EF. Both
\citet{ajanthan2025nesterov} and \citet{zmushko2026onestep} identify the
momentum coefficient as the hyperparameter that matters most under
gradient delay, so we tune it on a grid for every baseline
(Appendix~\ref{app:momentum-tuning}).
Appendix~\ref{app:baselines} discusses other candidate baselines and
tests PipeDream with delay-aware stage learning rates.

\subsection[PipeTempo at large concurrent batch sizes]{PipeTempo at large concurrent batch sizes}\label{sec:main-result}

\begin{figure}[t]
\centering
\includegraphics[width=\linewidth]{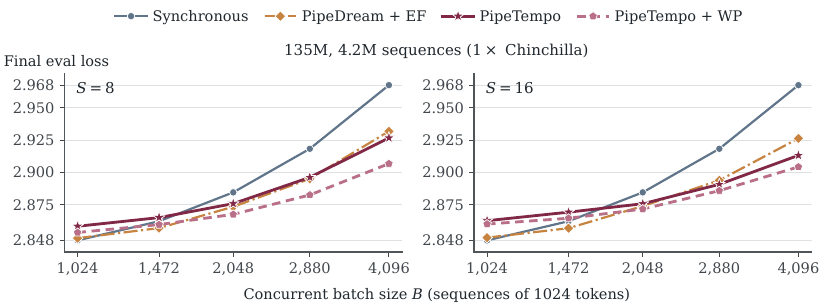}
\caption{Final evaluation loss against the concurrent batch size $B$ for the 135M
model at the Chinchilla budget, $S=8$ (left) and $S=16$ (right). For each sweep, we report the best
final evaluation loss over the learning-rate ladder.
The same comparison for the 2 other settings is in
Figure~\ref{fig:main-all} (Appendix~\ref{app:full-results}).}
\label{fig:main}
\end{figure}

\textbf{Weight prediction.}
Besides plain PipeTempo we evaluate it with the weight-prediction
heuristic of SAPipe \citep{chen2022sapipe}. Let $G_s^k$ be the gradient
that stage $s$ accumulates over its window $k$ and $u_s$ its optimizer
step, with optimizer state omitted from the notation. Consider a stage
with 1-step delay: at weights $x_s^k$, the latest available gradient
is $G_s^{k-1}$, while $G_s^k$ has not yet arrived. The stage first takes
the real update $x_s^{k+1}=x_s^k-\gamma_s\,u_s(G_s^{k-1})$.
The idea is to predict where the weights would be without the 1-step
lag. Since $G_s^k$ is still unavailable, we reuse $G_s^{k-1}$ for
1 additional, temporary optimizer step,
$\tilde x_s^{k+2}=x_s^{k+1}-\gamma_s\,u_s(G_s^{k-1})$.
We compute the next gradient at these predicted weights, then discard
$\tilde x_s^{k+2}$ and continue the actual trajectory from $x_s^{k+1}$.
The optimizer state is also restored to its value after the real update,
so the prediction does not add a persistent optimizer step.
For a common 1-step
delay this is closely related to the Error Feedback correction of
\citet{zmushko2026onestep}, which applies the same idea at the level of
updates. In PipeTempo we apply weight prediction only to later stages,
which have shorter accumulation intervals. Applying it to early stages
can instead make training worse; Section~\ref{sec:zero-delay} examines
this choice through stage-subset ablations.

\textbf{Results.}
Figure~\ref{fig:main} shows the comparison for the 135M model, and
Figure~\ref{fig:main-all} (Appendix~\ref{app:full-results}) for all 3 settings. Plain PipeTempo reaches
lower loss than synchronous training from about $4B^\star$ upward in
every setting and at both depths, with the gap growing as the batch
increases. PipeDream+EF, the strongest asynchronous baseline, is level
with plain PipeTempo up to $4B^\star$ and slightly ahead on the 360M
model, but falls behind from $5.6B^\star$, with a clear gap at $8B^\star$.
Weight prediction further lowers PipeTempo's loss at the largest batches
in every setting; it helps throughout the grid at $S=8$, while its effect
is smaller at $S=16$ and limited to the largest batches on the 360M model.
Increasing depth from $S=8$ to $S=16$ leaves PipeTempo's loss at
$8B^\star$ essentially unchanged, with an improvement for the 135M model
at the Chinchilla budget.

Note that at $2B^\star$ both variants are still behind synchronous
training, slightly at $S=8$ and more clearly at $S=16$. This is expected:
PipeTempo was never meant to compete there. Near $B^\star$ the
synchronous baseline has nothing to lose from its batch, while the
asynchronous schedule still pays for staleness; moreover, its per-stage
batches are up to $S$ times smaller than $B$, so at $S=16$ and the
smallest batch of the grid the last stage updates on microbatches
$8\times$ smaller than the synchronous optimum, which hurts in its own right.

\begin{figure}[t]
\centering
\includegraphics[width=0.78\linewidth]{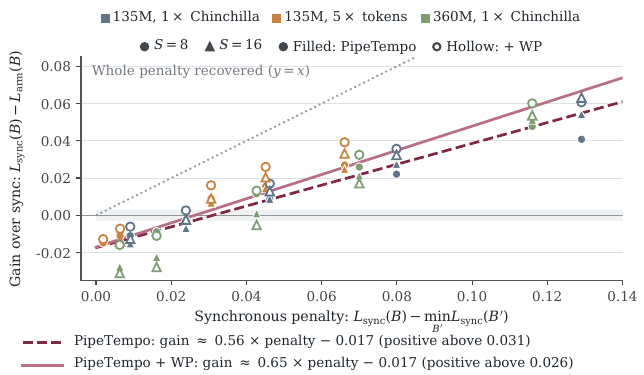}
\caption{Gain over synchronous training at the same concurrent batch size $B$,
$L_{\mathrm{sync}}(B)-L(B)$, against the penalty synchronous training
pays for that batch, $L_{\mathrm{sync}}(B)-\min_{B'}L_{\mathrm{sync}}(B')$.
1 point per cell of Figure~\ref{fig:main-all}: all 3 settings and
both depths; filled markers are PipeTempo, hollow markers PipeTempo with
weight prediction. The diagonal would mean recovering the whole
penalty. The lines are least-squares fits.}
\label{fig:gain}
\end{figure}

Figure~\ref{fig:gain} summarizes the grid in one plot. For each
cell we plot the gain over synchronous training at the same concurrent batch size $B$
against the penalty that synchronous training pays for that batch
relative to its own best batch. The points of all 3 settings and
both depths lie close to 1 line: the gain of plain PipeTempo is
$\approx 0.56\times$ the synchronous penalty minus $0.017$, and that of
PipeTempo+WP is $\approx 0.65\times$ the penalty minus $0.017$. The
intercept is the fixed cost of the asynchronous schedule near $B^\star$;
the slope is the fraction of every additional nat of synchronous penalty
that the schedule gives back. The 2 lines cross 0 at a penalty of
$0.026$--$0.031$, which corresponds to about $3B^\star$ in every setting.
At $8B^\star$ PipeTempo recovers $41$--$44\%$ of the synchronous penalty
and PipeTempo+WP $49$--$59\%$; equivalently, PipeTempo+WP at $8B^\star$
reaches the loss synchronous training reaches at a $1.6$--$2.2\times$
smaller batch. These fractions do not decrease with the length of
training (the $5\times$ setting has $2.5\times$ more optimizer steps at the
same $B/B^\star$), so we state the result in fractions rather than in
absolute loss.

\subsection{Zero-delay reference}\label{sec:zero-delay}

\begin{figure}[htbp]
\centering
\includegraphics[width=\linewidth]{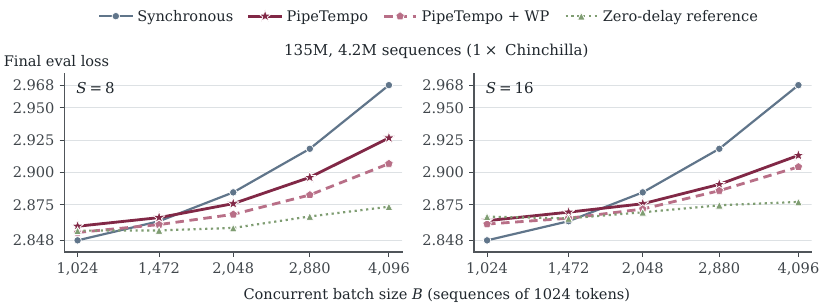}
\caption{PipeTempo, PipeTempo with weight prediction, and the zero-delay
reference against synchronous training, 135M model at the Chinchilla
budget. The zero-delay reference keeps PipeTempo's accumulation
intervals and per-stage batches but applies each window without delay;
it is not executable in a pipeline. The setting with a $5\times$ token budget is in
Figure~\ref{fig:family-all} (Appendix~\ref{app:zero-delay-results}).}
\label{fig:family}
\end{figure}

To isolate the cost of staleness, we construct a reference that keeps
everything about PipeTempo except the delay. On a delayed stage,
PipeTempo is PipeDream-2BW with a window of $m_s$ microbatches: the stage
accumulates 1 window, then applies it while the next window is already
being computed, so each update is 1 window old. The synchronous
counterpart of PipeDream-2BW is ordinary synchronous training, which
applies each window as soon as it is complete. The \emph{zero-delay
reference} does the same at every stage of PipeTempo at once: stage $s$
still accumulates $m_s$ microbatches and updates $(S-1)/m_s$ times as
often as stage $1$, but at the end of window $k$ it applies the
gradient of window $k$ itself rather than that of window $k-1$.
For example, at stage $1$ in Figure~\ref{fig:pipeline-delay}(b),
it is as if the forward $F_{x^0}^{3}$ were computed after the backward
$B_{x^0}^{2}$ and the resulting weight update, using $x^1$---the same
weights that PipeTempo first uses in $F_{x^1}^{6}$.
The reference cannot be executed
by a pipeline, since a window's gradient is not available until the
window has finished; it is the loss PipeTempo would reach if the delay
were free.

\begin{wraptable}{r}{0.51\textwidth}
\centering
\caption{Weight prediction on selected stages, 135M model, $S=8$.
Best final evaluation loss over the learning-rate ladder;
$\Delta$ is relative to no WP. Stage 8 has no delay.}
\label{tab:wp-subsets}
\begin{tabular}{lrrrr}
\toprule
& \multicolumn{2}{c}{$B=2048$} & \multicolumn{2}{c}{$B=4096$} \\
\cmidrule(lr){2-3}\cmidrule(lr){4-5}
\shortstack[l]{Stages\\with WP} & Loss & $\Delta$ & Loss & $\Delta$ \\
\midrule
None & 2.876 & $0.000$ & 2.927 & $0.000$ \\
1 only & 2.889 & $+0.013$ & 2.952 & $+0.024$ \\
1--4 & 2.891 & $+0.015$ & 2.958 & $+0.031$ \\
4--7 & 2.868 & $-0.009$ & 2.907 & $-0.021$ \\
6--7 & 2.872 & $-0.005$ & 2.912 & $-0.015$ \\
1--7 & 2.885 & $+0.009$ & 2.940 & $+0.013$ \\
\bottomrule
\end{tabular}
\end{wraptable}

Figure~\ref{fig:family} places the reference next to PipeTempo and
PipeTempo+WP for the 135M model. Near $B^\star$ the reference and
PipeTempo coincide within noise: there the delay costs nothing. Above
that the reference is below both, and the gap between it and plain
PipeTempo, the price of the 1-window delay, grows with the batch.
At $8B^\star$ and $S=8$ weight prediction on the fast stages closes
about $1/3$ of the gap between PipeTempo and the reference, and the
remaining $2/3$ are larger than everything weight prediction gained.
This leaves room to reduce staleness costs, but raises a
question: why restrict weight prediction to the later stages?

\textbf{Where weight prediction helps.}\label{sec:staleness}
We initially applied weight prediction to all delayed stages, but this
made training worse: at $S=8$ and $B=4096$, the final loss increased
by $0.013$. To understand why, we tested prediction on different stage
subsets (Table~\ref{tab:wp-subsets}). Predicting on stages 1--4 increases
the loss by $0.031$, with stage 1 alone accounting for most of the harm.
In contrast, predicting on stages 4--7 reduces it by $0.021$.
The same pattern holds at $B=2048$, with smaller changes.
The $S=16$ sweep shows the same broad pattern
(Table~\ref{tab:wp-subsets-16} in Appendix~\ref{app:wp-subsets}).
For now, we therefore recommend applying WP only to the later half of the
delayed stages. Appendix~\ref{app:empirical-analysis} examines this effect
in more depth to understand why it arises, and reports our other attempts
to compensate for the delay, as a step towards understanding how much of
the remaining gap to the zero-delay reference can still be recovered.
\finishwrap

\subsection{Throughput and iso-time loss comparison}\label{sec:systems-result}
The comparisons above fix the number of training tokens. We now return to
the GPU-rich setting of Section~\ref{sec:introduction} and measure how
fast each schedule trains. The simplest way to emulate this setting is to
keep the pipeline depth $S$ fixed and increase the number of
data-parallel replicas $D$. As $D$ grows, the trade-off described in the
introduction can be seen in more detail. At a fixed microbatch size per
GPU, increasing $D$ leads either to (a) a larger synchronous bubble at a
fixed update batch size, and hence lower GPU utilization, or to (b) a
larger update batch size at a fixed bubble. Keeping both the update batch
size and the bubble fixed requires a smaller microbatch per GPU, which
also lowers utilization. Appendix~\ref{app:throughput-why} gives the
derivation and a more detailed discussion.

We measure the time per training sequence on H100 GPUs for a 1.09B model
with the transformer body of MobileLLM-1B \citep{liu2024mobilellm}, whose deep and
narrow architecture gives more flexibility in assigning layers to stages.
All schedules are implemented in Megatron-LM
\citep{narayanan2021efficient}; our main configuration has $D=4$ replicas
of $S=8$ stages (Appendix~\ref{app:throughput-setup}). We compare with
synchronous 1F1B and with the Zero Bubble schedule ZB1P
\citep{qi2024zerobubble}, which removes part of the bubble.
PipeDream-2BW serves as the reference point: it has no bubble and updates
as rarely as synchronous training, so the extra time of a synchronous
schedule relative to it is the cost of the bubble.

\begin{table}[t]
\centering\small
\begin{tabular}{@{}lrrrr@{}}
\toprule
 & $B=1024$ & 2048 & 4096 & 8192 \\
\midrule
PipeDream-2BW (ms/sequence) & 0.636 & 0.621 & 0.617 & 0.618 \\
\midrule
1F1B & $+$42\,\% & $+$25\,\% & $+$17\,\% & $+$9\,\% \\
ZB1P & $+$26\,\% & $+$13\,\% & $+$6\,\% & $+$2\,\% \\
PipeDream+EF & $+$12\,\% & $+$8\,\% & $+$4\,\% & $+$2\,\% \\
PipeTempo+EF & $+$2\,\% & $+$1\,\% & $+$1\,\% & 0\,\% \\
\midrule
Measured $T_{\mathrm{ZB1P}}/T_{\mathrm{PT+EF}}$ & 1.235 & 1.114 & 1.043 & 1.015 \\
\bottomrule
\end{tabular}

\caption{Time per sequence on the main configuration ($D=4$, $S=8$):
PipeDream-2BW time and the extra time of each method relative to it, with
microbatches tuned independently. The last row gives the measured
ZB1P/PipeTempo+EF time ratio.}
\label{tab:throughput-main}
\end{table}

Table~\ref{tab:throughput-main} shows the result. At $B=1024$ synchronous
1F1B needs 42\,\% more time per sequence than PipeDream-2BW,
and ZB1P 26\,\%; the overhead falls to 9\,\% and 2\,\% only at $B=8192$.
On this mesh a synchronous pipeline thus faces exactly the choice above:
too large a bubble at $B=1024$, or too large an update batch.

An asynchronous schedule has no bubble but pays a different cost: it
takes more optimizer steps for the same tokens, and a Muon step is not
free. Reported overheads of Muon are 1--3\,\% of forward--backward time
\citep{liu2025muonscalable}, but for one update per large batch, whereas
PipeTempo's late stages update after every microbatch. We therefore also
time PipeTempo, here with EF on its late stages (PipeTempo+EF), which
avoids the temporary optimizer step of WP and gives similar loss
(Appendix~\ref{app:throughput-ef-wp}). It stays within 2\,\% of
PipeDream-2BW at every batch size. We note that 2\,\% is not a universal
estimate for PipeTempo: the overhead can be larger for other model
architectures, other assignments of layers to stages, and other GPU
meshes (Appendix~\ref{app:throughput-main}). We regard the partition and
the update schedule as a matter of co-design. However, across all tested
32- and 64-GPU meshes, PipeTempo+EF is 1.06--1.49$\times$ faster than synchronous
1F1B and 1.02--1.32$\times$ faster than ZB1P.

\begin{table}[t]
\centering\small
\begin{tabular}{@{}lrrrr@{}}
\toprule
 & $B=1024$ & 2048 & 4096 & 8192 \\
\midrule
Budget ratio $r$ & 1.245 & 1.171 & 1.092 & 1.042 \\
\midrule
Synchronous & 2.435 & 2.438 & 2.452 & 2.511 \\
PipeTempo+EF & \textbf{2.429} & \textbf{2.426} & \textbf{2.439} & \textbf{2.477} \\
\midrule
Difference & $-0.006$ & $-0.012$ & $-0.013$ & $-0.034$ \\
\bottomrule
\end{tabular}

\caption{Final validation loss of the 1.09B model in the iso-time
comparison. PipeTempo+EF uses half the Chinchilla-optimal token count;
synchronous training uses $1/r$ of that count.}
\label{tab:throughput-isotime}
\end{table}

Finally, a faster schedule can process more tokens in the same training
time. We give PipeTempo+EF half of the Chinchilla-optimal token budget
for the same 1.09B model and synchronous training fewer tokens, in proportion
to an estimate $r$ of the time ratio between ZB1P and PipeTempo+EF on the
main configuration. PipeTempo+EF reaches lower loss at all four batch sizes
(Table~\ref{tab:throughput-isotime}).
Appendix~\ref{app:throughput-isotime} gives more details on the choice of
$r$ and its relation to the measured ratio in
Table~\ref{tab:throughput-main}. Appendix~\ref{app:throughput} also
reports peak memory, additional GPU meshes and layer partitions, and a more
detailed discussion of the systems aspects of this comparison.

\section{Conclusion}\label{sec:conclusion}
PipeTempo provides a schedule for asynchronous
pipeline training in GPU-rich settings, into which any stage-local optimizer can be plugged without modification. By adapting accumulation to each
stage's delay, it enables more frequent updates while limiting local
staleness to one update and retaining at most two weight versions per
stage.

We establish convergence within the SCG framework with momentum,
preserving synchronous SCG's leading stochastic rate under the stated
assumptions. Experiments with Muon demonstrate the benefits of this
schedule in language-model pretraining at large concurrent batch sizes and matched
token budgets; ablations with SOAP, AdamW and Adan show how this trade-off depends on the optimizer (Appendix~\ref{app:other-optimizers}). With selective weight prediction, PipeTempo recovers
roughly half the synchronous large-batch loss penalty. With EF, it runs
faster than both synchronous schedules on the tested 32- and 64-GPU meshes.
Extending the SCG convergence guarantee to Muon and other practical optimizers is a natural direction
for future work.

\clearpage
\subsection*{AI use statement}

We used generative AI tools under the authors' direction to revise and rewrite text based on author-provided drafts and instructions, locate additional relevant references, assist with experimental code, and prepare scientific figures and plots of experimental results. For the theoretical analysis, the authors provided proof strategies and detailed guidance, while AI tools assisted with developing, writing, and checking parts of the proofs. The authors reviewed the AI-assisted text, references, code, figures, and mathematical arguments and take full responsibility for the final manuscript and results.

\subsubsection*{Acknowledgments}

This work was funded by the Swiss National Science Foundation (SNSF) under
grant number \mbox{2000-1-240094}. This work was supported by the EPFL AI Center
\& Swiss AI Initiative Postdoctoral Fellowship Programme.
The computational results were obtained with support from three sources:
the Swiss AI Initiative, under project IDs 40 and ab017, through a
grant from the ETH Domain and computational resources provided by the
Swiss National Supercomputing Centre (CSCS) under the Alps
infrastructure; the Austrian Scientific Computing (ASC) infrastructure, under project
201209 (SPDY);
and the Scientific Service Units (SSU) of ISTA, through resources provided
by Scientific Computing (SciComp).

\bibliography{references,references_to_add}
\bibliographystyle{iclr2027_conference}

\clearpage
\appendix
\noindent\textbf{Guide to the appendix.}
Appendices~\ref{app:related-work} and~\ref{app:schedules} cover related
work and pipeline execution. Appendix~\ref{app:experiments} gives the
setup of the matched-token experiments and additional results.
Appendix~\ref{app:throughput} gives the throughput and memory
measurements, and Appendix~\ref{app:empirical-analysis} examines staleness
and its corrections. Appendices~\ref{app:theorem}
and~\ref{app:toy-experiments} give the convergence analysis and test its
parameter choices on a toy problem.

\section{Further related work}\label{app:related-work}
We expand the comparison in Section~\ref{sec:related-work} and
discuss further asynchronous data-parallel methods and pipeline schedules.

\paragraph{Scope of pipeline convergence analyses.}\label{rw:pipeline-theory}
PipeMare studies stability in scalar quadratic models
\citep{yang2019pipemare}, while \citet{ajanthan2025nesterov} analyze
fixed-delay Nesterov updates for a fixed convex objective. These analyses
do not jointly track the changing weights of coupled pipeline stages.
ADL provides full-network convergence guarantees for SGD with uniform
accumulation \citep{zhuang2021accumulated}. AMDP analyzes a one-step
delayed-gradient model and extends its SGD analysis to momentum and
adaptive preconditioning \citep{chen2026amdp}. PACI's formal guarantee
bounds forward/backward weight inconsistency rather than optimization
error \citep{elam2026breakingbubble}.
\citet{jung2026mitigating} give joint stationarity bounds for Adam-type
updates, including stage-dependent delays and a separate momentum
extension for uniform delay; gradients are evaluated at past full-model iterates.
\citet{ilin2026pp} allow mixed-version reads but fix the read before
uniformly sampling the stage and minibatch. Their convergence theorem
covers this randomized update model, rather than deterministic 1F1B.
Our analysis follows ordered pipeline execution with SCG and arbitrary
fixed accumulation intervals, which can differ across stages.

\paragraph{Asynchronous data-parallel optimization.}\label{rw:async-dp}
Workers in asynchronous data-parallel training compute gradients while
a shared model continues to change. HOGWILD! removes locking between
shared-memory updates \citep{recht2011hogwild}. Later work studies
convergence under gradient delays
\citep{koloskova2022sharper,mishchenko2022asynchronous}.
Ringmaster ASGD filters stale gradients to attain optimal time complexity
with homogeneous data \citep{maranjyan2025ringmaster}.
For heterogeneous data, Ringleader ASGD maintains a table of worker
gradients \citep{maranjyan2026ringleader}, and Rescaled ASGD uses
worker-specific stepsizes to compensate for unequal update frequencies
\citep{mahran2026rescaled}. \citet{maranjyan2025dissertation} develops
time-complexity analyses for both homogeneous and heterogeneous data.
Ringmaster LMO applies staleness filtering to LMO-based updates with
momentum \citep{sadiev2026ringmasterlmo}. In these methods, each worker
computes full-model gradients. In PipeTempo, stages compute gradients
for coupled parameter blocks at mixed-version reads and update at
different frequencies. We measure progress in processed microbatches.

\paragraph{Worker scheduling and delayed aggregation.}
ATA learns how to allocate tasks from observed worker runtimes
\citep{maranjyan2025ata}. MindFlayer SGD uses deadlines to collect
gradients under random worker runtimes \citep{maranjyan2025mindflayer}.
Rennala MVR combines asynchronous gradient collection with momentum-based
variance reduction \citep{tovmasyan2026rennala_mvr}. LOSCAR-SGD overlaps
local steps with sparse communication and corrects for delays when
merging the models \citep{maziane2026loscar}.

\paragraph{Pipeline scheduling and asynchronous updates.}\label{rw:schedules}
PipeDream combines updates during pipeline execution with weight
stashing \citep{narayanan2019pipedream}; PipeDream-2BW controls delay and
weight storage through accumulation, while PipeDream-Flush is synchronous
\citep{narayanan2021memory}. WPipe changes the partition and execution
order to combine fresh and one-step-delayed updates \citep{yang2022wpipe}.
Other schedules improve utilization by interleaving model chunks
\citep{narayanan2021efficient}, separating input- and parameter-gradient
computations \citep{qi2024zerobubble}, or overlapping bidirectional
pipelines and communication \citep{deepseekai2025deepseekv3technicalreport}.
The Ultra-Scale Playbook surveys their practical tradeoffs
\citep{ultrascale_playbook}. Cyclic Data Parallelism staggers microbatch
computations to smooth activation-memory usage and communication;
its CDP-v1 update recovers the PipeDream-2BW recursion in the pipeline
setting \citep{fournier2024cyclic}.
PipeTempo chooses stagewise update frequencies within ordered 1F1B
execution. Its storage guarantee concerns weight versions; activation
memory and optimizer state remain separate costs.

\section{Pipeline schedules and microbatch execution}
\label{app:schedules}
For the schedules in Section~\ref{sec:algorithm}, we show when a stage
updates, which weights it retains, and how to preserve its updates when
a logical microbatch is split into smaller pieces.

\subsection{Optimizer updates and weight versions}
\begin{figure}[H]
\centering
\includegraphics[width=\linewidth]{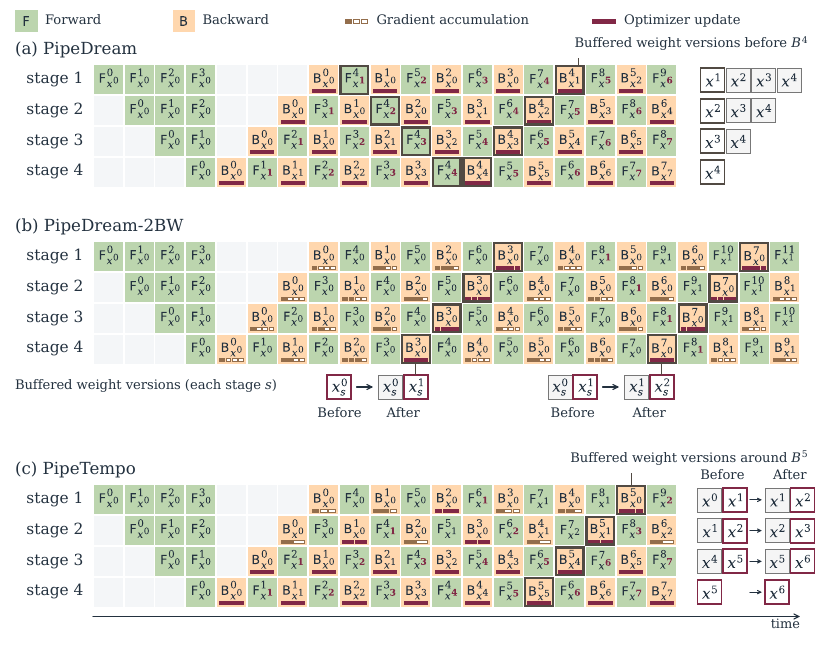}
\caption{Asynchronous pipeline schedules and optimizer updates for four stages.
All three methods have no steady-state bubbles,
assuming equal processing times across stages.\\
(a) PipeDream takes one optimizer step after every backward.
Earlier stages stash more weight versions. The boxes
show versions buffered before each stage's own $B^4$; the thick outline
marks its stashed read.\\
(b) PipeDream-2BW updates only after a common accumulation window.
Coordinated version selection limits storage
to two copies per stage. The before/after boxes
illustrate the transitions at each stage's own $B^3$ and $B^7$;
thick outlines mark the latest weights.\\
(c) PipeTempo retains at most two weight copies per stage.
Stage-specific accumulation permits more frequent
optimizer updates than PipeDream-2BW; the output stage needs only one copy.
The boxes show buffered versions immediately before
each stage's own $B^5$ and after its optimizer update; thick outlines mark
the latest weights.}
\label{fig:schedule-comparison}
\end{figure}

Figure~\ref{fig:schedule-comparison} compares PipeDream, PipeDream-2BW,
and PipeTempo; Figure~\ref{fig:pipeline-delay} compares PipeTempo with
synchronous 1F1B. The three asynchronous methods use
weight stashing: each forward's weights are retained for its matching
backward \citep{narayanan2019pipedream,narayanan2021memory}.

\clearpage

\paragraph{Weight storage.}
We use the stage ordering and delay $\delta_s=S-s$ from
Section~\ref{sec:algorithm}. The table counts the maximum number of complete
copies of stage $s$'s parameters, including the latest weights. Microbatches
using the same version share its storage; activations, optimizer state,
and temporary workspace are excluded.
\begin{center}
\begin{tabular}{lc}
\toprule
Schedule & Weight copies at stage $s$ \\
\midrule
Synchronous 1F1B & $1$ \\
PipeDream & $\delta_s+1=S-s+1$ \\
PipeDream-2BW & $2$ \\
PipeTempo & $2$ if $s<S$; $1$ if $s=S$ \\
\bottomrule
\end{tabular}
\end{center}
For a model with $P$ parameter bytes split equally across $S$ stages,
each copy occupies $P/S$ bytes.

\paragraph{(a) PipeDream.}
Each stage updates after every backward without draining the pipeline,
giving one local optimizer step per microbatch and no steady-state bubbles
in the balanced schedule. This frequent updating increases weight storage:
$\delta_s$ other backwards separate a forward from its backward at stage $s$
in steady state, so the latest weights advance by $\delta_s$ local
optimizer steps before the matching backward begins.
Weight stashing preserves the original version for that backward
\citep{narayanan2019pipedream}. Different unfinished microbatches require
different historical versions: up to $\delta_s$ old copies coexist with
the latest, giving
$\delta_s+1=S-s+1$ copies in total. The input stage therefore needs $S$
copies of its local parameter block, whereas the output stage needs only
one. For a fixed local block size, this gives linear growth in parameter
storage with pipeline depth.

\paragraph{(b) PipeDream-2BW.}
PipeDream-2BW also runs without steady-state bubbles, but each stage
averages a common window of $m\ge S$ gradients before an optimizer update.
It therefore takes one local step per $m$ microbatches, reducing update
frequency relative to PipeDream to retain only two weight copies.
Its coordinated version selection assigns zero-based microbatch
$t$ the following read at every stage \citep{narayanan2021memory}:
\[
y_s^t=x_s^{r(t)},\qquad
r(t)=\max\!\left\{\left\lfloor\frac{t}{m}\right\rfloor-1,0\right\}.
\]
Thus an entire window uses a common model version, with the first two
windows reading version 0. Creating a new version does not immediately
change forward reads: it is selected only in the prescribed later window.
After startup, the optimizer applies each window's averaged gradient to
weights one version newer than those used to compute it. The first update
creates a second version; at subsequent updates, the oldest version's last
backward has finished, so its buffer can hold the new version while the
other copy is retained. Even the output stage retains two versions: the
selection rule keeps some forwards on older weights after its local update.

\paragraph{(c) PipeTempo.}
PipeTempo also avoids steady-state bubbles and retains at most two weight
copies per stage, while replacing the common accumulation window with
$m_s=\max\{1,\delta_s\}$ at stage $s$. For $S\ge2$, every $m_s<S\le m$,
so every stage updates more frequently than in PipeDream-2BW at the same
microbatch budget. Later stages use smaller windows; the last two update
after every backward, as in PipeDream.
With latest-weight forward reads, a replaced version remains needed for
at most $\delta_s$ further backwards. The choice of $m_s$ ensures
that its last reader has finished by the next update, allowing its buffer
to hold the new version. This is the shortest fixed accumulation interval
that guarantees at most one extra weight buffer
(Proposition~\ref{prop:storage}). At the output stage, no reader of the
previous version remains, so the update can overwrite its single copy.
Unlike PipeDream-2BW, a microbatch may combine different version indices
across stages, and accumulation windows need not end at a common
microbatch index.

\subsection{Splitting microbatches into pieces}
\label{app:microbatch-split}
\begin{figure}[H]
\centering
\includegraphics[width=\linewidth]{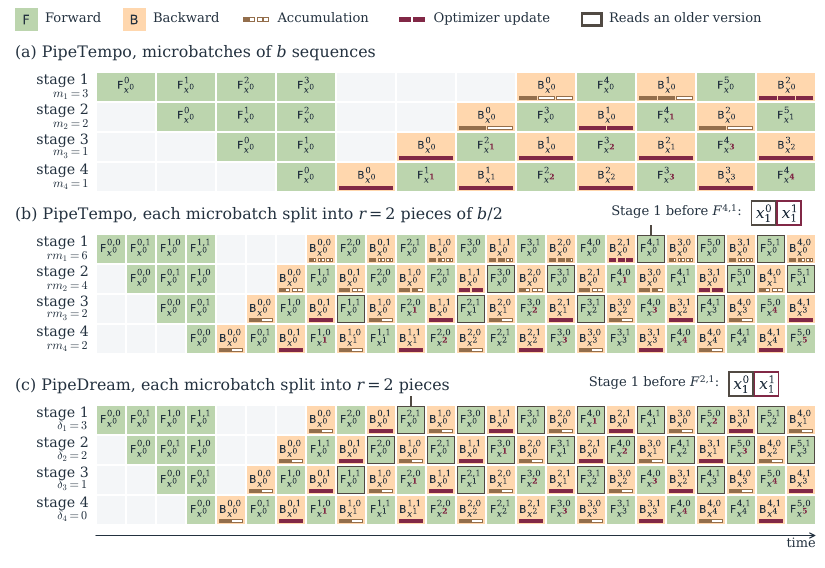}
\caption{Splitting each microbatch into $r=2$ pieces, for four stages.
Operation durations are drawn proportional to their number of sequences.\\
(a) PipeTempo as in Figure~\ref{fig:schedule-comparison}(c); each
operation processes a microbatch of $b$ sequences.\\
(b) The same algorithm on pieces $(t,0)$ and $(t,1)$ of $b/2$ sequences,
run in ordered 1F1B over pieces. Stage $s$ accumulates $rm_s$ pieces
(bar segments grouped by microbatch) and updates after the same
microbatches as in (a). Every piece reads the version that its microbatch
reads in (a). Outlined forwards read a version older than the stage's
latest weights; the boxes show stage 1's buffers before $F^{4,1}$, which
reads $x_1^0$ although $x_1^1$ exists.\\
(c) PipeDream with the same split: each stage updates once per microbatch,
after its last piece, and piece $(t,j)$ reads $x_s^{\max\{t-\delta_s,0\}}$,
as microbatch $t$ does in Figure~\ref{fig:schedule-comparison}(a).}
\label{fig:microbatch-split}
\end{figure}

In Section~\ref{sec:algorithm} the microbatch plays two roles. It is the
unit of the algorithm: stage $s$ updates on $m_s$ microbatches, and
\eqref{eq:reads} selects one weight version per microbatch. It is also
the unit of execution: stage $s$ stashes the activations of up to
$\delta_s+1$ microbatches, and every forward and backward processes one
microbatch. This section shows that the two roles can be separated.
A microbatch of $b$ sequences can be executed as $r$ pieces of $b/r$
sequences each, in the ordinary 1F1B order, without changing the iterates
of PipeTempo; the same holds for PipeDream.
Figure~\ref{fig:microbatch-split} shows the schedules for $S=4$ and $r=2$.

\paragraph{Rule.}
Let $r$ divide $b$, and split microbatch $\xi_t$ into pieces
$\xi_{t,0},\ldots,\xi_{t,r-1}$ of $b/r$ sequences. Pieces are ordered by
$t'=rt+j$, and each stage runs the ordered 1F1B schedule over pieces, so
stage $s$ holds at most $\delta_s+1$ pieces between their forward and
backward. Stage $s$ then follows three rules.
\begin{itemize}
\item \emph{Window.} It accumulates $rm_s$ pieces, the same $m_sb$
sequences as before, and updates after the backward of piece $(t,r-1)$
whenever $m_s$ divides $t+1$.
\item \emph{Version.} The forward of piece $(t,j)$ reads
$y_s^t=x_s^{v_s(t)}$ from \eqref{eq:reads}, i.e., the version of its
microbatch, not the latest local weights. The backward of the piece uses
the same stashed version.
\item \emph{Average.} Each piece gradient enters the accumulator with
weight $1/(rm_s)$. Hyperparameters defined through $m_s$, such as
$\gamma_s=\gamma\sqrt{m_s}$, keep their values.
\end{itemize}

\paragraph{Equivalence.}
All pieces of microbatch $t$ are evaluated at the same point $y^t$ at
every stage. With equal piece sizes (equally many loss tokens in every
piece, as with packed sequences) and $f$ the mean loss over sequences,
$\frac1r\sum_{j}\nabla_s f(y^t;\xi_{t,j})=g_s^t$, so each window's
average equals $\bar g_s^k$ in \eqref{eq:window-average}, and the
optimizer receives the same inputs. In exact arithmetic the split
therefore produces the same iterates $x_s^k$ as PipeTempo with
microbatches of $b$ sequences. The selected versions also exist in time:
before the forward of piece $t'=rt+j$, stage $s$ has completed
$\max\{t'-\delta_s,0\}\ge r\max\{t-\delta_s,0\}$ piece backwards and
hence at least
$\lfloor\max\{t-\delta_s,0\}/m_s\rfloor=v_s(t)$ updates, so no forward
waits. Since fewer sequences are in flight, the latest weights can be
newer than $v_s(t)$. The split therefore has to select versions by
microbatch index, as PipeDream-2BW does; without the split this index is
that of the latest weights.
In our Megatron-LM implementation, on small configurations
($S=4$ with $r\in\{2,3,4\}$; $S=8$ with $r\in\{2,4\}$; one replica), every
weight version read by a later microbatch matches, bit for bit, a
reference that computes each microbatch's gradient in $r$ passes at the
same weights, when both add the piece gradients in the same order;
otherwise they differ only by floating-point summation order.

\paragraph{Weight storage.}
Version $k$ of stage $s$ is created after $rkm_s$ piece backwards. Its
last reader is microbatch $(k+1)m_s+\delta_s-1$, whose last piece
finishes after $r((k+1)m_s+\delta_s)$ piece backwards. Each version thus
lives for $r(m_s+\delta_s)$ piece backwards while a new one appears every
$rm_s$. Freeing buffers before coincident updates, as in
Proposition~\ref{prop:storage}, leaves at most
$1+\lceil\delta_s/m_s\rceil$ versions: two for $s<S$ and one for $s=S$,
as without the split. The output stage needs no held-back version,
because $v_S(t)=t$ is its latest version until the update after the last
piece of microbatch $t$. Optimizer state and gradient accumulators are
unchanged; the activations in flight shrink from $\delta_s+1$
microbatches to $\delta_s+1$ pieces, i.e., by the factor $r$.

\paragraph{PipeDream.}
The same construction applies with $m_s=1$. Each stage takes one
optimizer step after the $r$ piece backwards of every microbatch, and
piece $(t,j)$ reads $x_s^{\max\{t-\delta_s,0\}}$, the version microbatch
$t$ reads in PipeDream. Stage $s$ still needs $\delta_s+1$ weight copies:
the versions between the one read by the oldest piece in flight and the
latest have been created and are still to be read by later pieces.

In ordinary PipeDream, a forward uses the latest available master weights.
With splitting, this rule can change the algorithm. For example, take
$S=4$ and $r=2$ as in Figure~\ref{fig:microbatch-split}(c). On stage~1,
both pieces of microbatch $t=2$ must read $x_1^0$, as the unsplit
microbatch does. Between $F^{2,0}$ and $F^{2,1}$, however, the backward of
piece $(0,1)$ completes an update, creating $x_1^1$. The implementation
therefore points the second forward to the retained $x_1^0$ buffer,
while subsequent optimizer updates continue from the current master
weights $x_1^1$. This preserves the original algorithm: both piece
gradients are evaluated at the same weights and average to the original
microbatch gradient. Reading $x_1^1$ for the second piece would instead
mix gradients evaluated at different points.

\paragraph{PipeDream-2BW.}
No new rule is needed: its update batch of $m\ge S$
microbatches is already chosen separately from the microbatch size, and
splitting each microbatch into $r$ pieces gives PipeDream-2BW with window
$rm$ over pieces, since
\[
\max\!\left\{\left\lfloor\frac{t'}{rm}\right\rfloor-1,0\right\}
=\max\!\left\{\left\lfloor\frac{\lfloor t'/r\rfloor}{m}\right\rfloor-1,0\right\}.
\]

\paragraph{When it helps.}
In PipeTempo and PipeDream, the microbatch size $b$ fixes three
quantities that one would like to choose separately: the update batch of
the late stages ($m_s=1$ for $s\ge S-1$), and with it the concurrent batch
size $B=Sb$; the activation memory, since the first stage stashes $S$
microbatches; and the size of each operation, which determines hardware
efficiency. The split keeps the first and sets the other two by the
piece size $b/r$. Large concurrent batches can then run without
activation recomputation, and PipeTempo can be compared with synchronous
1F1B at the same microbatch size, whose first stage also stashes $S$
microbatches. The throughput measurements in
Appendix~\ref{app:throughput} (MobileLLM-1B with 54 layers, 4 data-parallel
replicas of 8 stages, H100) use the split whenever the microbatch exceeds
32 sequences per replica: microbatches of 64, 128 and 256 sequences run as
2, 4 and 8 pieces of 32. Without the split, microbatches of 64 sequences
fit only with selective and those of 128 and 256 only with full
activation recomputation. With pieces of 32, the peak memory on the first
stage was 77.6\,GiB for each microbatch size, against 76.9\,GiB for
synchronous 1F1B with microbatches of 32.

\paragraph{Cost.}
Per microbatch, the split performs $r$ times as many point-to-point
transfers, each $r$ times smaller, and $r$ forwards and backwards of
$1/r$ the size; the number of optimizer steps and the weight buffers are
unchanged. In our implementation, every correction available without the
split, Error Feedback and weight prediction, is also available with it;
the split is not implemented for PipeDream-2BW, which does not need it.

\section{Matched-token experiments: setup and additional results}\label{app:experiments}\label{app:additional-optimization}
For the experiments in Sections~\ref{sec:setup} and~\ref{sec:main-result}, we give the
training budgets and optimizer settings, show how we chose the momentum
coefficients and stage learning rates, and report the comparison for all
settings and for other optimizers.

\subsection{Setup}\label{app:experiment-setup}
\paragraph{Training budgets and batch sizes.}

The three settings are: the 135M model at approximately 20 non-padding
tokens per parameter (4.2M sequences), the 360M model at the same ratio
(11.3M sequences), and the 135M model at five times the budget (21M
sequences).
The synchronous optimum $B^\star$ is about 512 sequences for the 135M
model at the Chinchilla budget and 1024 sequences for the two other
settings; the batch grids are $B\in\{1024,1472,2048,2880,4096\}$ and
$B\in\{2048,2880,4096,5760,8192\}$ sequences respectively.

As in \citet{zmushko2026onestep}, sequences are padded to a context
length of 1024, while their average non-padding length is approximately
700 tokens. Multiplying the sequence count by 1024 therefore counts
padding. The Chinchilla multipliers above refer to approximate non-padding
token budgets. Within each setting, all methods process the same number
of sequences.

\paragraph{Optimizer settings.}
The main comparisons use Muon with Nesterov momentum for matrix parameters and
AdamW ($\beta_1=0.9$, $\beta_2=0.999$) for embeddings and normalization
parameters, weight decay $0.1$, gradient clipping at $1.0$, a cosine
learning-rate schedule decaying to $0.1$ of the peak, and a warmup of
10\% of the token budget. We report final validation loss for a single
seed; the variation across seeds is of the order of $0.001$--$0.002$.
We sweep base learning rates on a $\sqrt2$-spaced grid.

Synchronous training uses $\mu=0.95$, and
$0.9$ at the largest batches where it is better. For PipeDream the optimal
momentum is set by the microbatch: we sweep it per cell and find
$\mu=0.95$ at a microbatch of 1024 sequences rising to $0.995$ at 128,
with a steep penalty for overshooting. In our preliminary experiments
Error Feedback did not move the optimum, so PipeDream+EF uses the
momentum tuned without it. PipeTempo uses a common momentum coefficient
across stages within each run (Appendix~\ref{app:momentum-tuning}) and
stage learning rates $\gamma_s=\gamma\sqrt{m_s}$
(Appendix~\ref{app:stagewise-profiles}).
In the main comparisons, WP uses stages 4--7 for $S=8$ and 8--15 for
$S=16$, except for the 135M Chinchilla runs at $B\in\{1024,2048,4096\}$,
which use stages 9--15. Table~\ref{tab:wp-subsets} and
Appendix~\ref{app:wp-subsets} compare the stage subsets at the two depths.

\subsection{Hyperparameter choices}\label{app:hyperparameters}
\begin{figure}[!htbp]
\centering
\includegraphics[width=\linewidth]{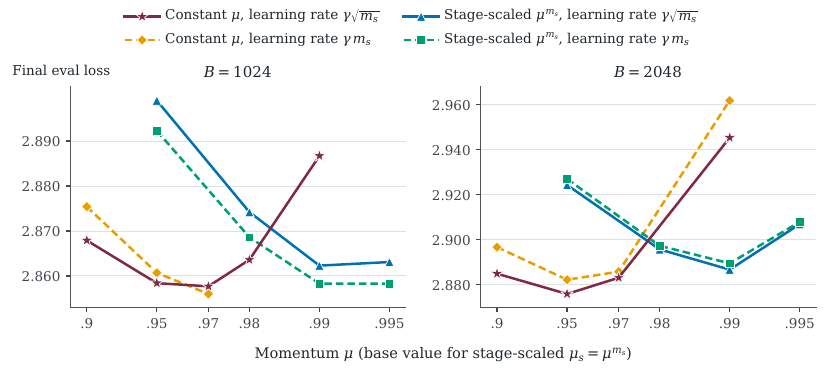}
\caption{Stagewise learning-rate and momentum configurations for PipeTempo
at $S=8$: constant momentum $\mu$ or stage-scaled momentum $\mu_s=\mu^{m_s}$
(as in Corollary~\ref{thm:main}; the $x$-value is then the base $\mu$), each
with square-root ($\gamma_s=\gamma\sqrt{m_s}$) or linear
($\gamma_s=\gamma\,m_s$) learning-rate scaling. 135M model at the
Chinchilla budget (4.2M sequences), Muon with Nesterov momentum, concurrent
batch sizes $B=Sb\in\{1024,2048\}$.}
\label{fig:momentum-profile}
\end{figure}

\begin{figure}[!htbp]
\centering
\includegraphics[width=\linewidth]{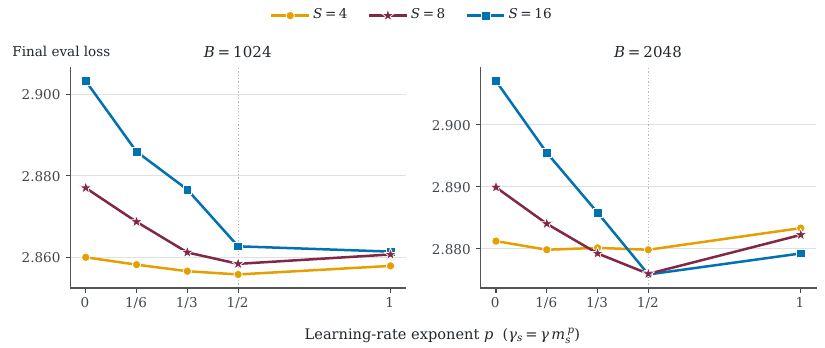}
\caption{Stage learning-rate exponent for PipeTempo with constant momentum
$\mu=0.95$: stage learning rates $\gamma_s=\gamma\,m_s^{p}$ with
$m_s=\max\{1,S-s\}$, for $S\in\{4,8,16\}$. $p=1/2$ is the configuration
used in our experiments; $p=1$ is the linear scaling of
Corollary~\ref{thm:main}. Same model, budget, and optimizer as
Figure~\ref{fig:momentum-profile}.}
\label{fig:lr-exponent}
\end{figure}

\paragraph{Stagewise learning rates and momentum.}
\label{app:stagewise-profiles}
Our experiments scale stage learning rates as $\gamma_s=\gamma\sqrt{m_s}$
and use a momentum coefficient shared across stages, whereas
Corollary~\ref{thm:main} uses linear scaling $\gamma_s=m_s\gamma$ with
stage-scaled momentum $\alpha_s=1-(1-\alpha)^{m_s}$. In the figures below,
$\mu_s=\mu^{m_s}$ denotes the corresponding momentum retention.
Sections~\ref{app:stagewise-parameters} and~\ref{app:nesterov} analyze the
experimental learning-rate and momentum choices within SCG.
Figure~\ref{fig:momentum-profile} compares the four combinations of
square-root or linear learning-rate scaling with constant or stage-scaled
momentum for the 135M model at the Chinchilla budget.
At $B=1024$ the best losses for the experimental configuration
and the parameter choice of the corollary are similar. At $B=2048$ square-root scaling with constant momentum
gives lower loss. Figure~\ref{fig:lr-exponent} varies the learning-rate
exponent $p$ in $\gamma_s=\gamma\,m_s^{p}$ with constant momentum.

\begin{figure}[H]
\centering
\includegraphics[width=.94\linewidth]{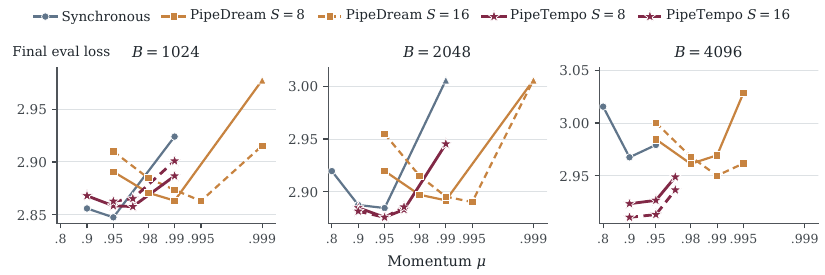}
\caption{Momentum tuning for the 135M model at the Chinchilla budget:
synchronous training, PipeDream without Error Feedback, and PipeTempo
at $S=8,16$. PipeTempo uses constant $\mu$ and stage learning rates
$\gamma\sqrt{m_s}$.
Each point is the best final loss over a learning-rate grid.
Triangles mark losses above the plotted range.}
\label{fig:momentum-tuning}
\end{figure}

\paragraph{Momentum tuning.}\label{app:momentum-tuning}
Following \citet{ajanthan2025nesterov,zmushko2026onestep}, we
tune momentum for each method, sweeping the learning rate
for each momentum value. Figure~\ref{fig:momentum-tuning} shows the
sensitivity of synchronous training, PipeDream, and PipeTempo to $\mu$
at different batch sizes.

\subsection{Results for all settings and pipeline depths}\label{app:full-results}
\begin{figure}[!htbp]
\centering
\includegraphics[width=.84\linewidth]{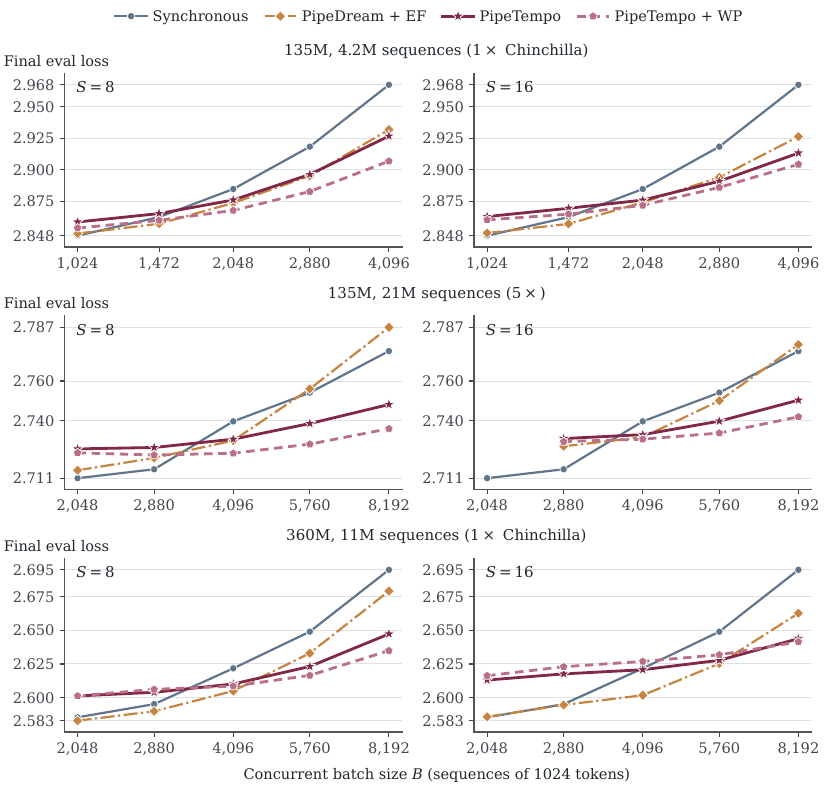}
\caption{Final evaluation loss against concurrent batch size $B$ for
all three settings (rows) and both pipeline depths (columns).
Missing points denote diverged or unrun configurations.}
\label{fig:main-all}
\end{figure}

Figure~\ref{fig:main-all} extends Figure~\ref{fig:main} to the 360M
model and the longer 135M run, at both pipeline depths.

\subsection{Other optimizers}
\label{app:other-optimizers}
\begin{figure}[!htbp]
\centering
\includegraphics[width=.84\linewidth]{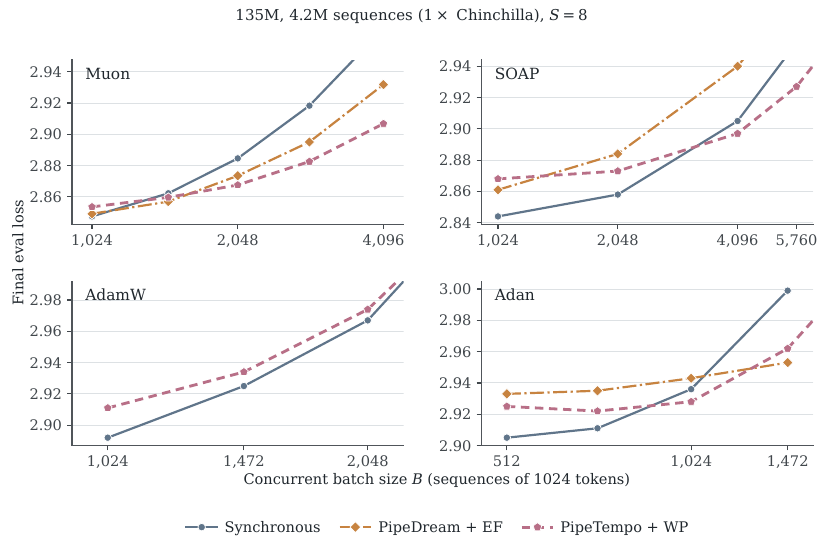}
\caption{Final evaluation loss versus batch size for the 135M model at the
Chinchilla budget, $S=8$: synchronous training, PipeDream+EF and
PipeTempo+WP (weight prediction on stages 4--7, as in Table~\ref{tab:wp-subsets}).
Hyperparameters are selected separately per optimizer and method. Axis ranges
differ between panels: each shows losses within 0.10 of its minimum and
batch sizes at which at least one method lies in that range.}
\label{fig:other-optimizers}
\end{figure}

We compare the optimizers on the 135M model at the Chinchilla budget with
$S=8$ (Figure~\ref{fig:other-optimizers}). AdamW
\citep{loshchilov2017decoupled} is a standard baseline; SOAP
\citep{vyas2024soap} and Adan \citep{xie2024adan} broaden the comparison
to other optimizer families and showed good tolerance of one-step
gradient delay in \citet{zmushko2026onestep}. We tune the learning rate
and momentum parameters separately for each optimizer and method.

SOAP and Adan broadly share the trend seen with Muon: PipeTempo improves
relative to synchronous training as the batch grows and eventually
overtakes it. With SOAP, however, this advantage appears only after a
larger deterioration from the best small-batch performance than with
Muon. Synchronous SOAP tolerates larger batches well, so the regime in
which PipeTempo becomes useful is reached later. PipeDream+EF remains
worse than synchronous SOAP throughout the tested batch-size range.

AdamW is the least favourable case. PipeTempo+WP overtakes synchronous
training only at $B=4096$, where both losses are already well above the
range shown in the figure. This is consistent with the poor delay
tolerance of AdamW observed by \citet{zmushko2026onestep}.

\subsection{Discussion of baselines}\label{app:baselines}
Section~\ref{sec:setup} uses PipeDream and PipeDream-2BW with Error
Feedback as the asynchronous baselines. Several other methods address
gradient delay in pipeline training. We briefly discuss them here and
explain why we expect the present comparisons to be representative of
them.

\citet{ajanthan2025nesterov} run PipeDream with NAdam
\citep{dozat2016incorporating-nadam} and a retuned $\beta_1$. Muon already
uses Nesterov momentum, we tune its momentum coefficient for every
baseline (Appendix~\ref{app:momentum-tuning}), and Error Feedback further
improves PipeDream with Muon \citep{zmushko2026onestep}. PipeDream+EF
therefore covers this configuration.

PipeMare \citep{yang2019pipemare} avoids weight stashing to save memory.
SpecTrain, XPipe, and PipeOptim
\citep{spectrain,guan2019xpipe,guan2025pipeoptim} use weight prediction,
which is closely related to Error Feedback, but do not guarantee exact
forward--backward consistency. We therefore use PipeDream+EF, which
combines delay correction with weight stashing and keeps matching forward
and backward weights.

PipeMare also reduces the learning rate of the more delayed stages, and
\citet{ajanthan2025nesterov} report a benefit of this discount for
PipeDream. We test such delay-aware learning rates for PipeDream, with and without
Error Feedback, below.

\paragraph{Delay-aware learning rates for PipeDream.}\label{app:delay-aware-lr}
Table~\ref{tab:delay-aware-lr} compares PipeTempo with PipeDream whose
stages with larger delay use smaller learning rates while the update
frequency is unchanged. Stage $s$ uses $\gamma\,d_s^{-1/2}$,
$\gamma\,d_s^{-1}$, or the annealed discount $\gamma\,d_s^{-\rho_t}$ with
$\rho_t=\max\{0,1-t/K\}$ and $d_s=\max\{\delta_s,1\}$.
The annealed profile follows PipeMare \citep{yang2019pipemare};
\citet[Figure~4a]{ajanthan2025nesterov} report lower PipeDream training
loss on WikiText with this discount. We tune the base learning rate
$\gamma$ for every cell and use the other settings of PipeDream in
Section~\ref{sec:experiments}.

The square-root profile is motivated by PipeTempo's accumulation rule:
a stage with window $m_s=d_s$ takes a $\sqrt{d_s}$ larger step but updates
$d_s$ times less often, giving a nominal step size per processed microbatch
of $\gamma\sqrt{d_s}/d_s=\gamma d_s^{-1/2}$. Applying this discount to
PipeDream tests whether smaller steps on stale stages can recover the
benefit of accumulation while keeping the original update frequency.

\begin{table}[!htbp]
\centering
\small
\setlength{\tabcolsep}{5pt}
\begin{tabular}{@{}llrrrrr@{}}
\toprule
 & & \multicolumn{3}{c}{$S=8$} & \multicolumn{2}{c}{$S=16$} \\
\cmidrule(lr){3-5}\cmidrule(l){6-7}
Method & Stage LR & $B=1024$ & 2048 & 4096 & 2048 & 4096 \\
\midrule
PipeDream & Const. (main setting) & 2.862 & 2.892 & 2.962 & 2.889 & 2.951 \\
\cmidrule(l){2-7}
 & $\gamma\,d_s^{-1/2}$ & 2.862 & 2.886 & 2.949 & 2.882 & 2.933 \\
 & $\gamma\,d_s^{-1}$ & 2.880 & 2.894 & 2.941 & 2.907 & 2.941 \\
 & $\gamma\,d_s^{-\rho_t}$ & 2.881 & 2.906 & 2.968 & 2.912 & 2.966 \\
\midrule
PipeDream+EF & Const. (main setting) & \textbf{2.847} & 2.873 & 2.932 & 2.873 & 2.926 \\
\cmidrule(l){2-7}
 & $\gamma\,d_s^{-1/2}$ & 2.857 & 2.879 & 2.936 & 2.878 & 2.927 \\
 & $\gamma\,d_s^{-1}$ & 2.884 & 2.896 & 2.947 & 2.908 & 2.949 \\
 & $\gamma\,d_s^{-\rho_t}$ & 2.876 & 2.899 & 2.956 & 2.903 & 2.950 \\
\midrule
PipeTempo & $\gamma\sqrt{m_s}$ & 2.858 & 2.876 & 2.927 & 2.876 & 2.913 \\
PipeTempo+WP & $\gamma\sqrt{m_s}$ & 2.854 & \textbf{2.868} & \textbf{2.907} & \textbf{2.872} & \textbf{2.904} \\
\bottomrule
\end{tabular}
\caption{Final validation loss of PipeDream with delay-aware stage learning
rates, 135M model at the Chinchilla budget, best base learning rate per
cell, single seed. Bold marks the lowest loss in each column.
\emph{Const.} denotes the stage-independent learning-rate profile used in
the other PipeDream comparisons. For the annealed discount, we show the
better of $K=N$ and $K=0.12N$, where $N$ is the number of updates.
The latter matches the fraction used by \citet{ajanthan2025nesterov}:
6,000 discounting iterations out of 50,000 training iterations.
The PipeTempo rows are those of Section~\ref{sec:experiments}.}
\label{tab:delay-aware-lr}
\end{table}

For plain PipeDream, the best fixed delay-aware profile improves loss at
the larger batches, but remains worse than using EF with constant learning
rates. The annealed profile does not help in this setting.
Once EF is enabled, none of the three profiles improves on constant learning
rates. PipeTempo+WP achieves lower loss than every delay-aware PipeDream
variant, with or without EF, across the five tested configurations.
Thus changing the accumulation intervals provides a benefit that these
learning-rate adjustments do not recover.

\clearpage
\providecommand{\tpv}[1]{\ifcsname tpv:#1\endcsname\csname tpv:#1\endcsname\else\textbf{??}\fi}
\expandafter\def\csname tpv:D1S4/pp2bw/over_pt/1024\endcsname{0.97}
\expandafter\def\csname tpv:D1S4/pp2bw/over_pt/2048\endcsname{0.99}
\expandafter\def\csname tpv:D1S4/pp2bw/over_pt/4096\endcsname{0.99}
\expandafter\def\csname tpv:D1S4/pp2bw/over_pt/8192\endcsname{1.00}
\expandafter\def\csname tpv:D1S4/sync/over_pt/1024\endcsname{1.05}
\expandafter\def\csname tpv:D1S4/sync/over_pt/2048\endcsname{1.03}
\expandafter\def\csname tpv:D1S4/sync/over_pt/4096\endcsname{1.02}
\expandafter\def\csname tpv:D1S4/sync/over_pt/8192\endcsname{1.01}
\expandafter\def\csname tpv:D1S8/pp2bw/over_pt/1024\endcsname{0.99}
\expandafter\def\csname tpv:D1S8/pp2bw/over_pt/2048\endcsname{0.99}
\expandafter\def\csname tpv:D1S8/pp2bw/over_pt/4096\endcsname{0.98}
\expandafter\def\csname tpv:D1S8/pp2bw/over_pt/8192\endcsname{1.01}
\expandafter\def\csname tpv:D1S8/sync/over_pt/1024\endcsname{1.12}
\expandafter\def\csname tpv:D1S8/sync/over_pt/2048\endcsname{1.08}
\expandafter\def\csname tpv:D1S8/sync/over_pt/4096\endcsname{1.02}
\expandafter\def\csname tpv:D1S8/sync/over_pt/8192\endcsname{1.03}
\expandafter\def\csname tpv:D2S4/pp2bw/over_pt/1024\endcsname{0.96}
\expandafter\def\csname tpv:D2S4/pp2bw/over_pt/2048\endcsname{0.98}
\expandafter\def\csname tpv:D2S4/pp2bw/over_pt/4096\endcsname{0.99}
\expandafter\def\csname tpv:D2S4/pp2bw/over_pt/8192\endcsname{0.99}
\expandafter\def\csname tpv:D2S4/sync/over_pt/1024\endcsname{1.09}
\expandafter\def\csname tpv:D2S4/sync/over_pt/2048\endcsname{1.06}
\expandafter\def\csname tpv:D2S4/sync/over_pt/4096\endcsname{1.03}
\expandafter\def\csname tpv:D2S4/sync/over_pt/8192\endcsname{1.02}
\expandafter\def\csname tpv:D2S8/pp2bw/over_pt/1024\endcsname{0.97}
\expandafter\def\csname tpv:D2S8/pp2bw/over_pt/2048\endcsname{0.99}
\expandafter\def\csname tpv:D2S8/pp2bw/over_pt/4096\endcsname{0.99}
\expandafter\def\csname tpv:D2S8/pp2bw/over_pt/8192\endcsname{0.98}
\expandafter\def\csname tpv:D2S8/sync/over_pt/1024\endcsname{1.21}
\expandafter\def\csname tpv:D2S8/sync/over_pt/2048\endcsname{1.14}
\expandafter\def\csname tpv:D2S8/sync/over_pt/4096\endcsname{1.08}
\expandafter\def\csname tpv:D2S8/sync/over_pt/8192\endcsname{1.02}
\expandafter\def\csname tpv:D4S4/pp2bw/over_pt/1024\endcsname{0.95}
\expandafter\def\csname tpv:D4S4/pp2bw/over_pt/2048\endcsname{0.97}
\expandafter\def\csname tpv:D4S4/pp2bw/over_pt/4096\endcsname{0.99}
\expandafter\def\csname tpv:D4S4/pp2bw/over_pt/8192\endcsname{0.99}
\expandafter\def\csname tpv:D4S4/sync/over_pt/1024\endcsname{1.16}
\expandafter\def\csname tpv:D4S4/sync/over_pt/2048\endcsname{1.12}
\expandafter\def\csname tpv:D4S4/sync/over_pt/4096\endcsname{1.07}
\expandafter\def\csname tpv:D4S4/sync/over_pt/8192\endcsname{1.03}
\expandafter\def\csname tpv:D4S8/pd_ef/over_pt/1024\endcsname{1.10}
\expandafter\def\csname tpv:D4S8/pd_ef/over_pt/2048\endcsname{1.06}
\expandafter\def\csname tpv:D4S8/pd_ef/over_pt/4096\endcsname{1.03}
\expandafter\def\csname tpv:D4S8/pd_ef/over_pt/8192\endcsname{1.02}
\expandafter\def\csname tpv:D4S8/pp2bw/over_pt/1024\endcsname{0.98}
\expandafter\def\csname tpv:D4S8/pp2bw/over_pt/2048\endcsname{0.99}
\expandafter\def\csname tpv:D4S8/pp2bw/over_pt/4096\endcsname{0.99}
\expandafter\def\csname tpv:D4S8/pp2bw/over_pt/8192\endcsname{1.00}
\expandafter\def\csname tpv:D4S8/pt_wp/over_pt/1024\endcsname{1.01}
\expandafter\def\csname tpv:D4S8/pt_wp/over_pt/2048\endcsname{1.00}
\expandafter\def\csname tpv:D4S8/pt_wp/over_pt/4096\endcsname{1.00}
\expandafter\def\csname tpv:D4S8/pt_wp/over_pt/8192\endcsname{1.00}
\expandafter\def\csname tpv:D4S8/sync/over_pt/1024\endcsname{1.39}
\expandafter\def\csname tpv:D4S8/sync/over_pt/2048\endcsname{1.23}
\expandafter\def\csname tpv:D4S8/sync/over_pt/4096\endcsname{1.15}
\expandafter\def\csname tpv:D4S8/sync/over_pt/8192\endcsname{1.08}
\expandafter\def\csname tpv:D4S8/zb_impl/over_pt/1024\endcsname{1.23}
\expandafter\def\csname tpv:D4S8/zb_impl/over_pt/2048\endcsname{1.11}
\expandafter\def\csname tpv:D4S8/zb_impl/over_pt/4096\endcsname{1.04}
\expandafter\def\csname tpv:D4S8/zb_impl/over_pt/8192\endcsname{1.02}
\expandafter\def\csname tpv:D8S4/pp2bw/over_pt/1024\endcsname{0.91}
\expandafter\def\csname tpv:D8S4/pp2bw/over_pt/2048\endcsname{0.94}
\expandafter\def\csname tpv:D8S4/pp2bw/over_pt/4096\endcsname{0.97}
\expandafter\def\csname tpv:D8S4/pp2bw/over_pt/8192\endcsname{0.98}
\expandafter\def\csname tpv:D8S4/pt_wp/over_pt/1024\endcsname{1.04}
\expandafter\def\csname tpv:D8S4/pt_wp/over_pt/2048\endcsname{1.03}
\expandafter\def\csname tpv:D8S4/pt_wp/over_pt/4096\endcsname{1.02}
\expandafter\def\csname tpv:D8S4/pt_wp/over_pt/8192\endcsname{1.01}
\expandafter\def\csname tpv:D8S4/sync/over_pt/1024\endcsname{1.28}
\expandafter\def\csname tpv:D8S4/sync/over_pt/2048\endcsname{1.15}
\expandafter\def\csname tpv:D8S4/sync/over_pt/4096\endcsname{1.13}
\expandafter\def\csname tpv:D8S4/sync/over_pt/8192\endcsname{1.06}
\expandafter\def\csname tpv:D8S4/zb_impl/over_pt/1024\endcsname{1.12}
\expandafter\def\csname tpv:D8S4/zb_impl/over_pt/2048\endcsname{1.07}
\expandafter\def\csname tpv:D8S4/zb_impl/over_pt/4096\endcsname{1.03}
\expandafter\def\csname tpv:D8S4/zb_impl/over_pt/8192\endcsname{1.02}
\expandafter\def\csname tpv:D8S8/pd_ef/over_pt/1024\endcsname{1.15}
\expandafter\def\csname tpv:D8S8/pd_ef/over_pt/2048\endcsname{1.11}
\expandafter\def\csname tpv:D8S8/pd_ef/over_pt/4096\endcsname{1.06}
\expandafter\def\csname tpv:D8S8/pd_ef/over_pt/8192\endcsname{1.03}
\expandafter\def\csname tpv:D8S8/pp2bw/over_pt/1024\endcsname{0.90}
\expandafter\def\csname tpv:D8S8/pp2bw/over_pt/2048\endcsname{0.96}
\expandafter\def\csname tpv:D8S8/pp2bw/over_pt/4096\endcsname{0.98}
\expandafter\def\csname tpv:D8S8/pp2bw/over_pt/8192\endcsname{0.99}
\expandafter\def\csname tpv:D8S8/pt_wp/over_pt/1024\endcsname{1.06}
\expandafter\def\csname tpv:D8S8/pt_wp/over_pt/2048\endcsname{1.01}
\expandafter\def\csname tpv:D8S8/pt_wp/over_pt/4096\endcsname{1.00}
\expandafter\def\csname tpv:D8S8/pt_wp/over_pt/8192\endcsname{1.00}
\expandafter\def\csname tpv:D8S8/sync/over_pt/1024\endcsname{1.49}
\expandafter\def\csname tpv:D8S8/sync/over_pt/2048\endcsname{1.38}
\expandafter\def\csname tpv:D8S8/sync/over_pt/4096\endcsname{1.25}
\expandafter\def\csname tpv:D8S8/sync/over_pt/8192\endcsname{1.15}
\expandafter\def\csname tpv:D8S8/zb_impl/over_pt/1024\endcsname{1.32}
\expandafter\def\csname tpv:D8S8/zb_impl/over_pt/2048\endcsname{1.22}
\expandafter\def\csname tpv:D8S8/zb_impl/over_pt/4096\endcsname{1.10}
\expandafter\def\csname tpv:D8S8/zb_impl/over_pt/8192\endcsname{1.04}
\expandafter\def\csname tpv:balanced/over2bw\endcsname{$+$9\,\%}
\expandafter\def\csname tpv:main/over2bw\endcsname{$+$2\,\%}

\setcounter{topnumber}{4}\setcounter{bottomnumber}{2}\setcounter{totalnumber}{6}
\renewcommand{\topfraction}{0.9}\renewcommand{\bottomfraction}{0.6}
\renewcommand{\textfraction}{0.07}\renewcommand{\floatpagefraction}{0.85}
\section{Throughput, memory and iso-time loss comparison}
\label{app:throughput}
In this section we extend the results presented in
Section~\ref{sec:systems-result} and study the throughput and memory costs
of PipeTempo using a common implementation in NVIDIA Megatron-LM
\citep{narayanan2021efficient}.
We compare it with Megatron's synchronous 1F1B schedule, Zero Bubble
\citep{qi2024zerobubble}, PipeDream \citep{narayanan2019pipedream} and
PipeDream-2BW \citep{narayanan2021memory} on up to 64 H100 GPUs. The
measurements explain how the cost of frequent optimizer steps depends on
the model partition and parallel configuration. We then use the resulting
time ratios to compare training quality at a fixed time budget.

\subsection[Motivation and regime]{Motivation and regime}
\label{app:throughput-why}
The main comparison in Section~\ref{sec:experiments} uses matched token
budgets to isolate the optimization effect of replacing large synchronous
updates with smaller, delayed updates. In a pipeline setting, this
protocol is expected to be conservative for PipeTempo when optimizer-step
overhead is small: avoiding flushes removes the steady-state pipeline
bubble, while PipeTempo takes fewer optimizer steps than PipeDream.
Whether these scheduling advantages translate into a wall-clock benefit
also depends on the optimizer cost. Even a schedule without a pipeline
bubble can be slowed down by its optimizer steps.
This distinction is also visible in the AMDP evaluation:
PipeDream has lower throughput than PipeDream-2BW even though both avoid
steady-state pipeline bubbles \citep[Table~3]{chen2026amdp}.

This cost deserves particular attention with Muon. An AdamW update is
elementwise and takes $O(N)$ arithmetic operations for $N$ parameters
\citep{ren2021zerooffload}, whereas Muon uses matrix operations in its
Newton--Schulz orthogonalization. If a momentum matrix is sharded across
devices, Muon may also require additional communication to assemble its
shards on the device performing this computation. Large-scale training reports put
Muon's overhead at 1--3\,\% of forward--backward time
\citep{liu2025muonscalable} or below 1\,\% of a training step
\citep{poolside2026laguna}. These estimates, however, concern one update
per large batch. PipeTempo's late stages, and every stage of PipeDream,
update after each logical microbatch, up to $m$ times as often as a
synchronous pipeline accumulating $m$ microbatches. With a sharded
data-parallel optimizer, each update also requires gradient reduction
and parameter gathering. A small cost paid once per large batch might
not remain small when paid at this frequency.

\label{app:throughput-regime}
To study the GPU-rich regime of Section~\ref{sec:introduction}, one of the
simplest ways to increase the available hardware is to keep the pipeline
depth $S$ fixed and increase the number of data-parallel replicas $D$.
At a fixed global update batch, each replica then has fewer microbatches
to process between pipeline flushes. This makes the synchronous bubble
more expensive relative to useful computation. We examine this scaling
by varying $D$ at two pipeline depths.

PipeDream-2BW provides a useful reference for this comparison: it avoids
the steady-state bubble while updating as rarely as the synchronous
baseline. To make the trade-off explicit, let $B$ be the global
synchronous update batch in sequences and $b$ the synchronous microbatch
per replica, so that each replica accumulates $m=B/(Db)$ microbatches.
We match $B$ to PipeTempo's logical concurrent batch $DSu$, where $u$ is
its logical microbatch size, extending the convention of
Section~\ref{sec:setup} to $D$ replicas.\footnote{The simultaneously
executed batch need not equal $B$. When $m>S$, a synchronous pipeline
processes only $DSb<B$ sequences at once. Microbatch splitting
(Appendix~\ref{app:microbatch-split}) likewise reduces the execution
granularity without changing PipeTempo's update batches.}
For balanced stages, $m\ge S$, and negligible optimizer and communication
costs, both schedules require the same useful computation,
$T_{\mathrm{work}}=m(T_F+T_B)$. The synchronous schedule additionally
pays for its bubble, whereas PipeDream-2BW avoids this cost in steady
state. Using the bubble times in
\citet[Table~2]{deepseekai2025deepseekv3technicalreport}, we obtain
\[
\frac{T_{\mathrm{sync}}}{T_{\mathrm{2BW}}}
\approx \frac{T_{\mathrm{work}}+T_{\mathrm{bubble}}}{T_{\mathrm{work}}}
=1+c\frac{S-1}{m}=1+c\beta,
\qquad \beta=\frac{S-1}{m}=\frac{(S-1)Db}{B}.
\]
Here $T_{\mathrm{bubble}}=c(S-1)(T_F+T_B)$, with $c=1$ for 1F1B and
$c=(T_F+T_B-2T_W)/(T_F+T_B)\approx0.6$ for ZB1P.
The quantities $T_F$, $T_B$ and $T_W$ are the times required for a forward
pass, a full backward pass and the weight-gradient part of the backward
pass, respectively, for one microbatch on one stage.

The expression for $\beta$ illustrates the tension in our motivation.
As $D$ grows, keeping the bubble small requires increasing the update
batch $B$, shrinking the microbatch $b$, or using fewer GPUs. The first
option can hurt optimization quality, while the second can reduce
hardware efficiency. Our measurements examine this trade-off together
with the optimizer costs that the idealized bubble formula omits.

\subsection[Setup and measurement]{Setup and measurement}
\label{app:throughput-setup}
\paragraph{Model and parallelism.}
We use a 1.09B model with the transformer body of MobileLLM-1B
\citep{liu2024mobilellm}: 54 layers, hidden
size 1280, SwiGLU FFN 3584, 20 attention heads with 5 key--value groups,
RoPE, RMSNorm, untied embeddings, vocabulary 49152, and sequence length
1024, in bf16. This is also the largest model in our quality comparisons.
The original MobileLLM-1B has 1.0B parameters because it
uses a 32k vocabulary with shared input and output embeddings.
The deep, narrow architecture gives us more flexibility in assigning work
to eight stages than a shallow model with, for example, 16 layers. In
particular, the output head adds substantial computation to the last stage,
so an equal allocation of transformer layers need not balance the stages.
We use partitions $8,8,8,7,7,7,7,2$ for $S=8$ and $15,15,15,9$ for $S=4$,
placing the embedding on the first stage and the head on the last.

A mesh $D\times S$ uses $DS$ H100 GPUs, four per node. With $D>1$, the
optimizer state is sharded using ZeRO-1 \citep{rajbhandari2020zero}.
The data-parallel replicas of a stage share one node for $D\le4$ and
span two nodes for $D=8$. All methods use the same hardware and memory
limit. Within this limit, we tune the microbatch size independently for
each method and batch $B$ to maximize throughput, allowing their actual
memory usage to differ.
For synchronous training, we also test Megatron's
communication-overlap flags. The best configurations turn out to use
either 16 or 32 sequences per microbatch.

For PipeTempo and PipeDream, the logical microbatch is $u=B/(DS)$.
As $B$ grows, executing this microbatch in a single forward and backward
pass would require too much activation memory. We instead divide it into
smaller pieces, usually 32 sequences, using the construction in
Appendix~\ref{app:microbatch-split}. This changes the execution granularity
while preserving the update rule. We also test overlapping the optimizer
step with point-to-point transfers between neighbouring pipeline stages
and retain the faster setting.

\paragraph{Shared implementation.}
Our implementation uses Megatron-LM core\_v0.20.0 with Transformer Engine.
We apply two changes to the shared model and optimizer code for every
method. First, we reduce the memory needed by the output layer: we
evaluate cross-entropy in chunks of 8192 tokens and recompute the logits
in backward. Second, we remove a redundant tensor-parallel all-gather and
copy from Muon's Newton--Schulz iterations when the tensor-parallel group
has size one.

The asynchronous schedules reuse this model and optimizer code, replacing
Megatron's training loop with a no-flush engine that maintains the
required weight versions. Unless stated otherwise, they use EF. PipeTempo applies the correction to stages 4--7 for $S=8$
and stages 2--3 for $S=4$, matching the stages where WP is used in the main experiments.

\label{app:throughput-details}
\paragraph{Zero Bubble and timing.}
Our ZB1P baseline implements the ZB-H1 pass ordering of
\citet{qi2024zerobubble} using Transformer Engine's delayed
weight-gradient computation. This lets deferred weight gradients run
while point-to-point communication between pipeline stages is in flight.
The output-head weight gradient remains in the ordinary backward pass.

For all methods, we report median steady-state wall-clock times after
warm-up and pipeline fill, normalized by the number of global sequences
processed. When a configuration is measured in multiple runs,
we aggregate those runs before selecting the best configuration. We report peak memory as the maximum
allocated memory on any GPU. Gradient clipping is enabled in the quality
runs and disabled for timing; a synchronous check found a timing
difference of less than 0.2\,\%.

\subsection[Throughput and the cost of frequent optimizer steps]{Throughput and the cost of frequent optimizer steps}
\label{app:throughput-main}
We use EF for PipeTempo in the throughput and equal-time quality
comparisons to avoid the additional optimizer computation of WP while
retaining a correction for stale gradients. Replacing WP with EF in
five 135M configurations from Figure~\ref{fig:main} gives similar quality
(Appendix~\ref{app:throughput-ef-wp}).
This makes EF a useful choice for studying the systems cost of the
method; below we also measure when replacing it with WP affects throughput.

\begin{figure}[!tbp]
\centering
\includegraphics[width=\linewidth]{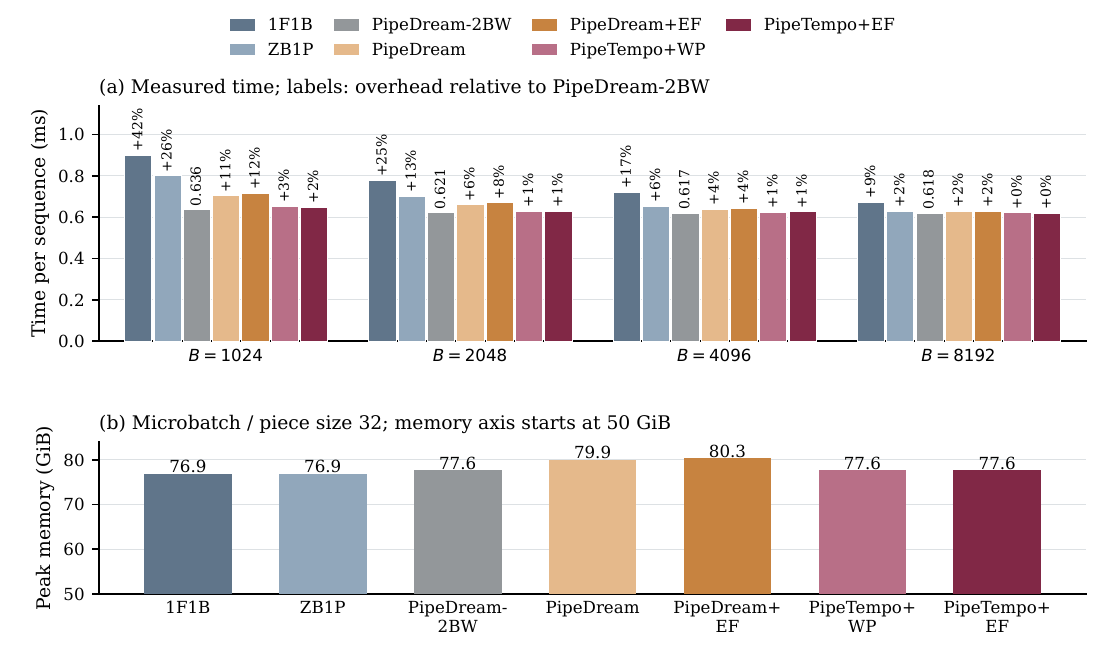}
\caption{Measured time and memory on $4\times8$. Top: the best tested
configuration of each method at each $B$; labels give extra time relative
to PipeDream-2BW, whose labels give ms/sequence. Bottom: peak memory at
microbatch or piece size 32, taking the maximum over the four batches.
The memory axis starts at 50\,GiB.}
\label{fig:throughput-54}
\end{figure}

We first examine the main $4\times8$ mesh, which uses 32 GPUs.
Table~\ref{tab:throughput-main} reports time relative to PipeDream-2BW,
and Figure~\ref{fig:throughput-54} includes the additional algorithm
variants. PipeTempo+EF stays within 2\,\% of PipeDream-2BW at all four
batch sizes. At $B=1024$, the corresponding overheads are 42\,\% for
synchronous 1F1B, 26\,\% for ZB1P and 12\,\% for PipeDream+EF.

The synchronous overhead decreases as $B$ grows and the pipeline bubble
is amortized over more work. Microbatch tuning reflects the same
trade-off: both 1F1B and ZB1P prefer 16 sequences at $B\le4096$, accepting
some loss of compute efficiency to reduce the bubble, and switch to 32
at $B=8192$. PipeDream's overhead also decreases with $B$, but for a
different reason: larger logical microbatches amortize its fixed
per-update cost. PipeTempo's small overhead even at the smallest batch
requires a closer look at where the optimizer work occurs.

\label{app:throughput-cheap}
\paragraph{Why PipeTempo's frequent optimizer steps add little time here.}
A pipeline runs at the speed of its slowest stage, so an optimizer step
adds wall-clock time only to the extent that it extends this critical
path. In our partition, stage~7 holds seven transformer layers, while
stage~1 holds eight layers and the embedding. Stage~7 therefore finishes
its forward and backward work earlier. Much of its optimizer step fits
into the time it would otherwise spend waiting, even though this stage
updates after every logical microbatch. PipeTempo updates the heavier
early stages less frequently. PipeDream instead updates them after every
microbatch as well, exposing the optimizer cost on stages that have
little idle time.

This effect becomes more favourable at larger $B$. A logical microbatch
then comprises several execution pieces
(Appendix~\ref{app:microbatch-split}), so the same optimizer step is paid
once over several forward and backward passes. ZeRO-1 further reduces
its cost by distributing Muon's Newton--Schulz work among data-parallel
replicas. In a representative stage, a sharded Muon step takes about
14\,ms, compared with 29\,ms without sharding, within a pipeline cycle
of approximately 85\,ms. An unsharded AdamW step also takes about
14\,ms. Thus the cost of frequent updates depends both on how the
optimizer is distributed and on how much of its work delays the pipeline.

\label{app:throughput-codesign}
\paragraph{Co-design of the partition and update schedule.}
Using otherwise idle time for optimizer work is a form of co-design:
the partition, parallelism and update schedule jointly determine how
well the GPUs are used. A partition balanced for forward and backward
computation alone can leave less room for frequent optimizer steps and
therefore expose a larger overhead.

To illustrate this dependence, we modify the 54-layer model used in the
preceding measurements: removing one transformer layer from each of the
first three stages and from the last stage gives a 50-layer model with
partition $7,7,7,7,7,7,7,1$. This reduces the compute imbalance while
leaving stage~7's work and update frequency unchanged.
That stage has less idle time available for its optimizer step, and
PipeTempo's overhead relative to PipeDream-2BW at $B=1024$ rises to about
9\,\%, compared with 2\,\% on the main model.

The assignment of layers also matters at a fixed model size.
Moving one layer from stage~3 to stage~7 gives partition
$8,8,\mathbf{7},7,7,7,\mathbf{8},2$ and increases PipeTempo's time by
6.9\,\%. Moving a layer from stage~7 to stage~4 instead gives
$8,8,8,\mathbf{8},7,7,\mathbf{6},2$ and changes time by only $+0.6$\,\%:
the bottleneck shifts to the output stage. Table~\ref{tab:throughput-sensitivity}
compares these partitions with changes to optimizer sharding, correction
choice and microbatch splitting. Each row reports
the relative change in PipeTempo's time under one change of setting,
making the sizes of these effects directly comparable.

\begin{table}[!tbp]
\centering\small
\setlength{\tabcolsep}{5pt}
\begin{tabular}{@{}lrrr@{}}
\toprule
One change to PipeTempo & $D\times S$ & $B$ & Change in time \\
\midrule
DDP instead of ZeRO-1 (Muon) & $4\times8$ & 1024 & $+$12.2\,\% \\
AdamW instead of Muon (both DDP) & $4\times8$ & 1024 & $-$12.1\,\% \\
WP instead of EF & $4\times8$ & 1024 & $+$0.6\,\% \\
WP instead of EF & $8\times8$ & 1024 & $+$5.9\,\% \\
Full recomputation instead of splitting & $4\times8$ & 4096 & $+$24.3\,\% \\
Partition $8,8,8,8,7,7,6,2$ & $4\times8$ & 1024 & $+$0.6\,\% \\
Partition $8,8,7,7,7,7,8,2$ & $4\times8$ & 1024 & $+$6.9\,\% \\
\bottomrule
\end{tabular}

\caption{Sensitivity of PipeTempo's time per sequence. Each row changes
one setting relative to its own reference, keeping the model, mesh and
batch fixed. Positive values mean slower. The default is Muon, ZeRO-1,
EF, and partition $8,8,8,7,7,7,7,2$; the AdamW row uses DDP for both
optimizers. These paired ablations are separate from the main timing grid.}
\label{tab:throughput-sensitivity}
\end{table}

The benefit of using EF rather than WP also depends on the configuration.
WP requires an additional temporary optimizer update. At $B=1024$, this
adds less than 1\,\% to PipeTempo's time on $4\times8$, but about 6\,\% on
$8\times8$; the difference becomes smaller at larger batches. Thus a
correction with similar quality can still change the measured overhead
when its extra work falls on the pipeline's critical path.

\paragraph{Dependence on the GPU mesh.}
Changing the GPU mesh affects both the synchronous bubble and the
communication needed for frequent updates.
Table~\ref{tab:throughput-all} reports absolute times and overheads
across all tested meshes. At $B=1024$, PipeTempo's speedup over 1F1B
increases from \tpv{D1S4/sync/over_pt/1024}$\times$ on four GPUs to
\tpv{D8S8/sync/over_pt/1024}$\times$ on 64 GPUs. With few GPUs, the
synchronous bubble is small and there is little to gain by removing it.
Larger meshes make avoiding that bubble more valuable, as suggested by
the expression for $\beta$.

The same increase in hardware can make optimizer communication more
expensive. On $8\times8$, the data-parallel replicas of a stage span two
nodes. PipeTempo is still faster than 1F1B and ZB1P, but at $B=1024$ it
is 11\,\% slower than PipeDream-2BW. Larger data-parallel groups may
expose still more of the frequent gradient reductions and parameter
gathers.

\paragraph{Conclusion.}
In the regime targeted by the paper, frequent optimizer steps need not
be the limiting cost: on our main mesh, PipeTempo runs within 2\,\% of
PipeDream-2BW. Across the tested 32- and 64-GPU meshes, it is
1.06--1.49$\times$ faster than synchronous 1F1B and 1.02--1.32$\times$
faster than ZB1P, with the largest gains at small update batches and
many GPUs. These results are specific to the tested configurations,
rather than a claim that either implementation is optimally tuned.
Nevertheless, Megatron's synchronous schedule, with its microbatch
size and communication-overlap settings tuned for throughput, provides
a strong practical reference. The partition and optimizer ablations
show why the cost of more frequent updates must be assessed jointly
with the architecture and GPU mesh.

\begin{table}[!tbp]
\centering\scriptsize
\setlength{\tabcolsep}{4.5pt}
\begin{tabular}{@{}llrrrr@{}}
\toprule
Mesh $D\times S$ & Method & $B=1024$ & 2048 & 4096 & 8192 \\
\midrule
$1\times4$ & 1F1B & 4.635 (+8\%) & 4.437 (+4\%) & 4.379 (+2\%) & 4.347 (+2\%) \\
 & PipeDream-2BW & 4.283 & 4.279 & 4.280 & 4.282 \\
 & PipeTempo+EF & 4.411 (+3\%) & 4.324 (+1\%) & 4.306 (+1\%) & 4.297 (0\%) \\
\addlinespace[4pt]
$1\times8$ & 1F1B & 2.740 (+14\%) & 2.600 (+9\%) & 2.521 (+4\%) & 2.495 (+2\%) \\
 & PipeDream-2BW & 2.411 & 2.391 & 2.419 & 2.443 \\
 & PipeTempo+EF & 2.446 (+1\%) & 2.412 (+1\%) & 2.477 (+2\%) & 2.422 (-1\%) \\
\addlinespace[4pt]
$2\times4$ & 1F1B & 2.497 (+13\%) & 2.378 (+8\%) & 2.282 (+4\%) & 2.248 (+2\%) \\
 & PipeDream-2BW & 2.209 & 2.202 & 2.195 & 2.195 \\
 & PipeTempo+EF & 2.299 (+4\%) & 2.242 (+2\%) & 2.210 (+1\%) & 2.209 (+1\%) \\
\addlinespace[4pt]
$2\times8$ & 1F1B & 1.533 (+24\%) & 1.397 (+15\%) & 1.322 (+9\%) & 1.287 (+4\%) \\
 & PipeDream-2BW & 1.232 & 1.219 & 1.218 & 1.232 \\
 & PipeTempo+EF & 1.266 (+3\%) & 1.230 (+1\%) & 1.224 (+1\%) & 1.258 (+2\%) \\
\addlinespace[4pt]
$4\times4$ & 1F1B & 1.372 (+22\%) & 1.276 (+15\%) & 1.195 (+8\%) & 1.149 (+4\%) \\
 & PipeDream-2BW & 1.121 & 1.109 & 1.106 & 1.104 \\
 & PipeTempo+EF & 1.184 (+6\%) & 1.142 (+3\%) & 1.122 (+1\%) & 1.113 (+1\%) \\
\addlinespace[4pt]
$4\times8$ & 1F1B & 0.901 (+42\%) & 0.777 (+25\%) & 0.722 (+17\%) & 0.672 (+9\%) \\
 & ZB1P & 0.800 (+26\%) & 0.702 (+13\%) & 0.653 (+6\%) & 0.629 (+2\%) \\
 & PipeDream-2BW & 0.636 & 0.621 & 0.617 & 0.618 \\
 & PipeTempo+EF & 0.648 (+2\%) & 0.630 (+1\%) & 0.626 (+1\%) & 0.620 (0\%) \\
\addlinespace[4pt]
$8\times4$ & 1F1B & 0.832 (+40\%) & 0.691 (+23\%) & 0.650 (+17\%) & 0.599 (+8\%) \\
 & ZB1P & 0.728 (+23\%) & 0.644 (+14\%) & 0.595 (+7\%) & 0.576 (+4\%) \\
 & PipeDream-2BW & 0.593 & 0.564 & 0.556 & 0.553 \\
 & PipeTempo+EF & 0.651 (+10\%) & 0.601 (+6\%) & 0.576 (+3\%) & 0.564 (+2\%) \\
\addlinespace[4pt]
$8\times8$ & 1F1B & 0.586 (+65\%) & 0.456 (+43\%) & 0.404 (+28\%) & 0.364 (+16\%) \\
 & ZB1P & 0.518 (+46\%) & 0.404 (+27\%) & 0.354 (+12\%) & 0.330 (+6\%) \\
 & PipeDream-2BW & 0.355 & 0.318 & 0.315 & 0.312 \\
 & PipeTempo+EF & 0.393 (+11\%) & 0.331 (+4\%) & 0.322 (+2\%) & 0.317 (+1\%) \\
\bottomrule
\end{tabular}

\caption{Full throughput grid for the 54-layer model. Each cell gives
ms/sequence and, in parentheses, extra time relative to PipeDream-2BW
on that mesh and batch. Each method uses its best tested microbatch.
ZB1P is measured on the three largest meshes.
PipeDream-2BW uses microbatch 16 on
$8\times4$ and $8\times8$ at $B=1024$; elsewhere it uses 32.
A missing row means that the method was not measured on that mesh.}
\label{tab:throughput-all}
\end{table}

\subsection{Memory}
\label{app:throughput-memory}
To compare memory at the same execution granularity, we fix the
microbatch or piece size to 32 sequences on $4\times8$.
With the splitting rule in Appendix~\ref{app:microbatch-split}, logical
microbatches of 64, 128 and 256 sequences run as 2, 4 and 8 pieces of 32.
Without the split, microbatches of 64 sequences fit only with selective
and those of 128 and 256 only with full activation recomputation. With
pieces of 32, the first stage reaches PipeTempo+EF's peak of 77.6\,GiB at
each split size. Peak memory is 76.9\,GiB for synchronous 1F1B,
77.6\,GiB for PipeDream-2BW and 80.3\,GiB for PipeDream+EF
(Figure~\ref{fig:throughput-54}, lower panel).

Activations dominate the peak in this setting. The additional memory
primarily comes from the copies of the \emph{compute weights}, the bf16
parameters used in forward and backward. The fp32 master weights and
optimizer state are sharded by ZeRO-1 and are not duplicated.

PipeTempo keeps at most two compute-weight versions per stage.
This amount of parameter storage is already practical
at large scale: DualPipe, used to train DeepSeek-V3, also keeps two
copies of the model parameters
\citep[Section~3.2.1 and Table~2]{deepseekai2025deepseekv3technicalreport}. PipeDream instead
keeps up to $S$ versions on the first stage. Although the resulting
difference is modest for our 1.09B model, the additional storage grows
with the number of parameters per stage, and PipeDream's version count
also grows with pipeline depth.

For example, using the parallel layout reported for
DeepSeek-V3 \citep[Section~3.2]{deepseekai2025deepseekv3technicalreport},
one additional bf16 weight copy requires approximately 3.4\,GB per GPU.
PipeDream's additional versions would require about 26\,GB per GPU on
average and up to about 51\,GB at the input end of either pipeline
direction---the first or last physical stage.
These weight-storage
estimates illustrate why keeping the version count fixed matters as
the model and pipeline grow.

\subsection{Iso-time loss comparison}
\label{app:throughput-isotime}
The throughput measurements let us ask whether the optimization gains
also translate into better quality at a fixed time budget. We evaluate
the loss reached within such a budget rather than the time needed to
reach a target loss. With a decaying learning-rate schedule, an
intermediate checkpoint is not equivalent to a shorter run with its
own schedule \citep{hoffmann2022training-chinchilla,hagele2024scaling}.
Fixing the budget lets each run use the appropriate schedule without
having to predict its time to a target loss in advance.

We train the same 1.09B model on FineWeb-Edu with Muon. PipeTempo+EF
receives half of the Chinchilla-optimal token budget, and synchronous
training receives $1/r$ as many tokens, where $r$ estimates the ratio
$T_{\mathrm{ZB1P}}/T_{\mathrm{PipeTempo+EF}}$ on $4\times8$.
We use one seed and select the better of two learning rates for each
method and batch, except PipeTempo at $B=8192$, for which one rate was run.

\paragraph{Timing ZB1P.}
We set the token budgets using a timing-model estimate of ZB1P based on
the pipeline-bubble formulas in Table~2 of the
DeepSeek-V3 report \citep{deepseekai2025deepseekv3technicalreport}.
The timing model estimates ZB1P's time by subtracting the removable
weight-gradient bubble from 1F1B:
$T_{\mathrm{ZB1P}}\approx T_{\mathrm{1F1B}}-(1-\kappa)(c_b-c_0)$.
Here $c_b$ is the intercept of step time versus microbatch count, $c_0$
is its non-bubble component, and
$\kappa=(T_F+T_B-2T_W)/(T_F+T_B)$ is estimated from single-stage profiling.

For $B=1024,2048,4096,8192$, the budgets use
$r=1.245,1.171,1.092,1.042$, respectively. The measured ZB1P
implementation is faster than estimated; Table~\ref{tab:throughput-main}
reports the measured ratios.
We assess the effect of this difference by recomputing the token
budgets from the measured ratios. Synchronous training would then
receive roughly 2--5\,\% more tokens at $B\ge2048$. Extrapolating the
observed loss-versus-token slopes suggests that this would reduce its
loss by at most 0.004, leaving every comparison in
Table~\ref{tab:throughput-isotime} in PipeTempo's favour. This is an
estimated sensitivity correction, not a rerun at the adjusted budgets.

\paragraph{Results.}
PipeTempo+EF reaches lower loss at all four budgets, with the largest
gap at the largest batch, consistent with the main matched-token
experiments. The conversion from tokens to time nevertheless depends
on the mesh: the time ratios approach one with fewer GPUs and grow
with more GPUs. Matched-token and fixed-time comparisons therefore
answer complementary questions. The former isolates optimization
quality; the latter tests whether the gains survive the systems costs
of a concrete training configuration.

\clearpage
\section{Additional analysis of staleness costs and corrections in PipeTempo}
\label{app:empirical-analysis}
We extend the zero-delay comparison in Section~\ref{sec:zero-delay} to a
longer training budget and examine how stage position, update frequency
and the choice of correction affect the cost of stale gradients.

\subsection{Zero-delay reference at both budgets}\label{app:zero-delay-results}
\begin{figure}[!htbp]
\centering
\includegraphics[width=.91\linewidth]{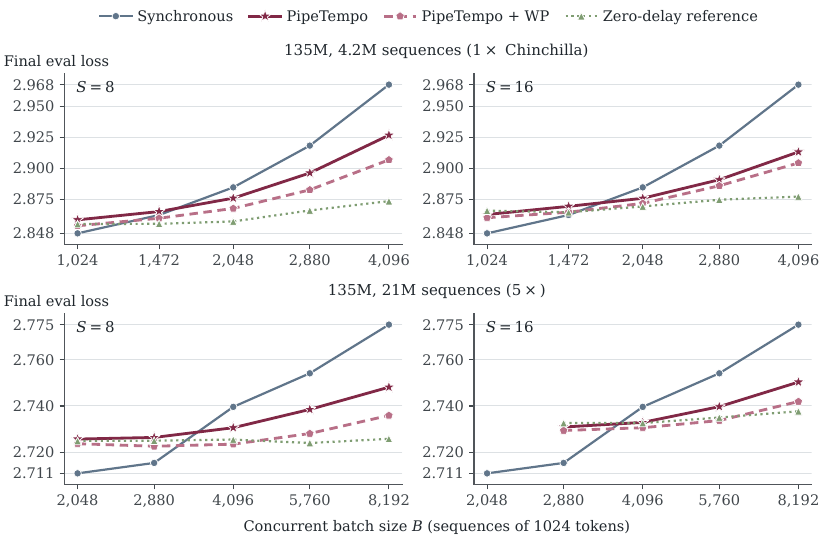}
\caption{PipeTempo, PipeTempo with weight prediction, and the zero-delay
reference against synchronous training for the 135M model at the
Chinchilla budget (top) and at five times the budget (bottom).}
\label{fig:family-all}
\end{figure}

Figure~\ref{fig:family-all} compares PipeTempo with its zero-delay
reference at both 135M training budgets. The reference keeps each
stage's update batch and frequency fixed, as in Figure~\ref{fig:family}.

\subsection{Weight prediction on selected stages at \texorpdfstring{$S=16$}{S=16}}\label{app:wp-subsets}
Table~\ref{tab:wp-subsets-16} reports all tested suffixes of delayed
stages in the 135M ablation at $B=4096$. Predicting on all stages
increases loss, while excluding early stages recovers the benefit.
The lowest measured loss is obtained with WP on stages 9--15, though
several nearby subsets are within the run-to-run variation.

\begin{table}[!htbp]
\centering\small
\caption{Stage-subset ablation at $S=16$, $B=4096$, 135M model,
same budget and optimizer as Table~\ref{tab:wp-subsets}.
Each row reports the best final loss over the learning-rate ladder;
$\Delta$ is relative to no WP and uses unrounded losses. Stage 16 has no delay.}
\label{tab:wp-subsets-16}
\begin{tabular}{lrr}
\toprule
Stages with WP & Loss & $\Delta$ \\
\midrule
None & 2.913 & $0.000$ \\
1--15 (all delayed) & 2.929 & $+0.016$ \\
3--15 & 2.912 & $-0.002$ \\
5--15 & 2.906 & $-0.007$ \\
7--15 & 2.905 & $-0.009$ \\
9--15 & 2.904 & $-0.009$ \\
11--15 & 2.906 & $-0.007$ \\
13--15 & 2.910 & $-0.003$ \\
15 only & 2.914 & $+0.001$ \\
\bottomrule
\end{tabular}
\end{table}

\subsection{Weight and gradient errors by stage}
To see why prediction can hurt, we return to $S=8$.
We compare stale and predicted weights with a local zero-delay reference
along a plain PipeTempo trajectory. Using the notation of
Section~\ref{sec:algorithm}, let $\mathcal W$ be a sampled window of
$m_s$ microbatches during which stage $s$ reads $x_s^k$.
Its exact next weights are $x_s^{k+1}$, and WP predicts
$\tilde x_s^{k+1}$. For each microbatch $\xi_t$ in this window, we
replace only stage $s$'s weights with a candidate $z$ and recompute
\[
\bar g_{s,\mathcal W}(z)=\frac{1}{m_s}\sum_{t\in\mathcal W}
\nabla_s f(y_1^t,\ldots,y_{s-1}^t,z,y_{s+1}^t,\ldots,y_S^t;\xi_t).
\]
Every other stage keeps its original read $y_j^t$ from the same
PipeTempo trajectory, including when $z=x_s^{k+1}$.
These reads may vary across microbatches, but are identical across the
stale, predicted, and reference evaluations of a given microbatch.
We do not advance the other stages to their next weights or rerun
training along a new trajectory.

We measure the relative gradient error and the remaining weight error:
\[
E_g(z)=\frac{\lVert\bar g_{s,\mathcal W}(z)-\bar g_{s,\mathcal W}(x_s^{k+1})\rVert_2}
{\lVert\bar g_{s,\mathcal W}(x_s^{k+1})\rVert_2},
\qquad
R_x=\frac{\lVert\tilde x_s^{k+1}-x_s^{k+1}\rVert_2}
{\lVert x_s^k-x_s^{k+1}\rVert_2}.
\]
Here $E_{\mathrm{plain}}=E_g(x_s^k)$ and
$E_{\mathrm{WP}}=E_g(\tilde x_s^{k+1})$; $R_x<1$ means that the
prediction is closer to the next weights than the stale point is.

Table~\ref{tab:wp-gradient-error} shows median $R_x<1$ at every stage.
Yet at stages 1--2, the remaining weight errors are $0.922$ and $0.863$
of the stale distances, while WP increases gradient error by
$18$--$21\%$. Closer weights and worse gradients occur together in
14 of 18 sampled windows at stage 1 and 15 of 18 at stage 2.
Thus, predicting a closer point does not necessarily produce a more
accurate gradient.
The stale gradient error itself falls from $0.467$ at stage 1 to
$0.046$ at stage 7, a roughly $10\times$ difference. WP reduces gradient
error by $47$--$66\%$ at stages 5--7, where it is already smaller,
while leaving the larger errors at early stages unresolved.

\begin{table}[!htbp]
\centering
\caption{Weight and gradient errors against the local reference, 135M
model, $S=8$, $B=4096$, base learning rate $5.66\times10^{-3}$,
$\mu=0.95$. Entries are medians over 17--18 sampled windows per stage
after the first $25\%$ of training. The last column is the median of
per-window ratios. Stage 8 has no delay.}
\label{tab:wp-gradient-error}
\begin{tabular}{rrrrrr}
\toprule
Stage $s$ & Window $m_s$ & $R_x$ & $E_{\mathrm{plain}}$ & $E_{\mathrm{WP}}$
& $E_{\mathrm{WP}}/E_{\mathrm{plain}}$ \\
\midrule
1 & 7 & 0.922 & 0.467 & 0.593 & 1.18 \\
2 & 6 & 0.863 & 0.264 & 0.328 & 1.21 \\
3 & 5 & 0.832 & 0.221 & 0.210 & 0.83 \\
4 & 4 & 0.808 & 0.181 & 0.148 & 0.85 \\
5 & 3 & 0.797 & 0.128 & 0.065 & 0.53 \\
6 & 2 & 0.784 & 0.087 & 0.030 & 0.38 \\
7 & 1 & 0.768 & 0.046 & 0.015 & 0.34 \\
\bottomrule
\end{tabular}
\end{table}

\subsection{Mirrored accumulation schedule}\label{app:mirrored-schedule}
In the standard PipeTempo schedule, early stages have long accumulation
windows and update less often, while later stages have short windows
and update more often. The WP subset ablation therefore leaves 2
properties linked: a stage's position in the network and its update
frequency. To examine their roles, we construct a mirrored schedule
that assigns short windows to early stages and long windows to later
stages. The model's layers remain in their original order and keep the
same stage assignments.

Specifically, we replace the decoder stages' delay assignment
$\delta_s=S-s$ with $\delta_s=s-1$ and set
$m_s=\max(\delta_s,1)$. For $S=8$, the original accumulation windows
$(7,6,5,4,3,2,1,1)$ become $(1,1,2,3,4,5,6,7)$.
A stage with window $m_s$ updates once every $m_s$ microbatches, using
the gradient accumulated over its previous window, so its local delay
remains 1 update. The exception is stage 1, which now has no delay and
uses the current microbatch's gradient. The final normalization and the
shared embedding/output weights also remain without delay, as in the
original setup. We retain the learning-rate rule $\gamma\sqrt{m_s}$,
using the mirrored windows. This is a diagnostic assignment of delays
and update intervals; it does not correspond to the standard 1F1B
execution order.

We compare the mirrored schedule without WP to 2 variants: WP on
early stages 2--4, whose windows contain 1--3 microbatches, and WP on
later stages 5--8, whose windows contain 4--7 microbatches.
Here, ``slow'' and ``fast'' refer to the frequency of optimizer updates.
The prediction rule is unchanged, and stage 1 needs no prediction
because it has no delay. Table~\ref{tab:mirror-wp} compares these
variants at each of 2 common base learning rates.

In both the original and mirrored schedules, applying WP to
slow-updating stages with long accumulation windows worsens training,
while applying it to fast-updating stages with short windows improves
training. In the mirrored schedule, WP on the slow stages increases
loss by $0.016$--$0.018$, while WP on the fast stages reduces it by
$0.013$--$0.014$. These results suggest that slow-updating stages may
need a different approach to handling staleness.

\begin{table}[!htbp]
\centering
\caption{Weight prediction in the mirrored schedule, 135M model,
$S=8$, $B=4096$, Chinchilla budget, $\mu=0.95$.
Each entry is a single run; $\Delta$ is relative to no WP at the same
base learning rate.}
\label{tab:mirror-wp}
\begin{tabular}{lrrrr}
\toprule
& \multicolumn{2}{c}{$\gamma=5.66\times10^{-3}$}
& \multicolumn{2}{c}{$\gamma=8\times10^{-3}$} \\
\cmidrule(lr){2-3}\cmidrule(lr){4-5}
Stages with WP & Loss & $\Delta$ & Loss & $\Delta$ \\
\midrule
None & 2.881 & $0.000$ & 2.882 & $0.000$ \\
2--4 (fast, $m_s=1$--$3$) & \textbf{2.867} & $-0.014$ & \textbf{2.868} & $-0.013$ \\
5--8 (slow, $m_s=4$--$7$) & 2.896 & $+0.016$ & 2.900 & $+0.018$ \\
\bottomrule
\end{tabular}
\end{table}

\subsection{Error Feedback versus weight prediction}
\label{app:throughput-ef-wp}
To assess the quality effect of using EF in the systems
study, we replace WP with EF in five 135M PipeTempo configurations from
Figure~\ref{fig:main}, using $S=8$ stages. Both corrections are applied
to stages 4--7, with the same token budgets and optimizer
hyperparameters. Table~\ref{tab:throughput-ef-wp} reports the final
validation losses.

\begin{table}[!htbp]
\centering\small
{
\begin{tabular}{@{}lrrrrr@{}}
\toprule
 & $B=1024$ & 1472 & 2048 & 2880 & 4096 \\
\midrule
PipeTempo+WP & 2.854 & 2.860 & 2.868 & 2.883 & 2.907 \\
PipeTempo+EF & 2.855 & 2.860 & 2.869 & 2.885 & 2.913 \\
EF minus WP & $+0.001$ & $+0.001$ & $+0.001$ & $+0.002$ & $+0.006$ \\
\bottomrule
\end{tabular}

}
\caption{Final validation loss for PipeTempo with WP and EF
on the 135M model, at matched token budgets. Positive differences mean
higher loss with EF. Differences use unrounded losses.}
\label{tab:throughput-ef-wp}
\end{table}

EF gives similar quality to WP: the loss differences
are below 0.003 at the four smaller batches and 0.006 at $B=4096$.

\subsection{Weighted gradient accumulation}\label{app:accumulation-weights}
Later microbatches in an accumulation window are computed using more
recent weights at other stages, suggesting that their gradients might
be more important and should receive greater weight. We test this idea
by replacing uniform averaging with weighted accumulation. For a window
of $m_s>1$ microbatches, linear weights increase from oldest to newest as
$w_i\propto r+(1-r)(i-1)/(m_s-1)$, where $r$ is the ratio of the oldest
to the newest weight and $\sum_i w_i=1$. Thus, $r=1$ gives uniform
averaging, while smaller $r$ puts more weight on recent gradients.
We also test geometric weights $w_i\propto\rho^{m_s-i}$ with
$\rho=0.5$, and the linear $r=0$ weights in reverse order, favoring
older gradients. Windows of 1 microbatch are unchanged.

Table~\ref{tab:weighted-accumulation} shows no improvement over uniform
averaging among the tested configurations. Mild linear reweighting has
little effect, while stronger reweighting increases the final loss at
both batch sizes. Reversing the strongest linear weighting is less
harmful, but still worse than uniform averaging. 
\begin{table}[!htbp]
\centering
\caption{Weighted accumulation in PipeTempo, 135M model, $S=8$,
Chinchilla budget, $\mu=0.95$, without weight prediction.
Each loss is the best over 4 learning rates, with the stage learning-rate
scaling $\gamma\sqrt{m_s}$ unchanged; $\Delta$ is relative to uniform
averaging.}
\label{tab:weighted-accumulation}
\begin{tabular}{lrrrr}
\toprule
& \multicolumn{2}{c}{$B=2048$} & \multicolumn{2}{c}{$B=4096$} \\
\cmidrule(lr){2-3}\cmidrule(lr){4-5}
Weighting & Loss & $\Delta$ & Loss & $\Delta$ \\
\midrule
Uniform & \textbf{2.876} & $0.000$ & \textbf{2.927} & $0.000$ \\
Linear, $r=0.75$ & 2.878 & $+0.002$ & 2.929 & $+0.002$ \\
Linear, $r=0.5$ & 2.880 & $+0.005$ & 2.932 & $+0.006$ \\
Linear, $r=0.25$ & 2.890 & $+0.014$ & 2.947 & $+0.021$ \\
Linear, $r=0$ & 2.982 & $+0.107$ & 3.097 & $+0.170$ \\
Geometric, $\rho=0.5$ & 3.178 & $+0.302$ & 3.134 & $+0.207$ \\
Reversed linear, $r=0$ & 2.916 & $+0.040$ & 2.967 & $+0.041$ \\
\bottomrule
\end{tabular}
\end{table}

\clearpage
\section{Convergence analysis}\label{app:theorem}\label{sec:proof}
Section~\ref{app:stagewise-general} bounds the returned model's loss for
weighted gradients from completed windows. Section~\ref{app:ema-coefficients}
derives the EMA and Nesterov weights and their tracking bounds.
Section~\ref{app:parameters} proves Theorem~\ref{thm:matched-scaling}, and
Sections~\ref{app:stagewise-parameters} and~\ref{app:nesterov} treat the
remaining learning-rate and momentum profiles.

\subsection{Finite-horizon loss bound}\label{app:stagewise-general}\label{app:general-proof}
The initial model $x^0$ is fixed. Each LMO uses a fixed measurable
choice of minimizer, with $\lmo_s(0)=0$. The stochastic-gradient map
$(x,\xi)\mapsto\nabla f(x;\xi)$ is jointly measurable. Matrix inner
products are Frobenius inner products. The physical schedule has
$\delta_s=S-s$. The bounds use only the causal read rule~\eqref{eq:reads}
and apply to any fixed nonnegative integer delays with those reads.

For each complete stage window, extend its endpoint weights by
\[
z_s^{km_s+r}=\left(1-\frac r{m_s}\right)x_s^k
 +\frac r{m_s}x_s^{k+1},\qquad 0\le r\le m_s
\]
on integer indices. The full vector $z^t$ is defined through $K_T$, and each block path
through its own last complete window. This interpolation plays the
role of virtual iterates in asynchronous optimization
\citep{mania2017perturbed,Stich2019TheEF,mishchenko2022asynchronous}.
The algorithm returns the weights $x_s^{\lfloor T/m_s\rfloor}$.

After completing window $k$ at stage $s$, allow the input to the LMO
to be a weighted sum of observed gradients.
\begin{equation}
u_s^{k+1}=\sum_{j=0}^{m_s(k+1)-1}c_{s,k,j}g_s^j,\qquad
x_s^{k+1}=(1-\gamma_s)x_s^k+\gamma_s\eta\lmo_s(u_s^{k+1}).
\label{eq:weighted-direction}
\end{equation}
For each stage and window, the coefficients are deterministic and
nonnegative, with total mass at most one. Ordinary EMA and Nesterov
momentum give two choices of these coefficients
(Section~\ref{app:ema-coefficients}).
Write $\underline\gamma=\min_s\gamma_s/m_s$ and
$\overline\gamma=\max_s\gamma_s/m_s$.

For $0\le t<K_T$, write $k_s=\lfloor t/m_s\rfloor$ and
$n_s(t)=m_s(k_s+1)\le T$. Set $c_{s,j}=c_{s,k_s,j}$ for
$0\le j<n_s(t)$ and $c_{s,j}=0$ otherwise.
Let
\[
b_{s,t}=1-\sum_{j=0}^{T-1}c_{s,j},\qquad
p_t=\max_s\frac{\gamma_s}{m_s}b_{s,t},\qquad
w_{t,j}=\max_s\frac{\gamma_s}{m_s}c_{s,j}.
\]
The missing mass $b_{s,t}$ captures the effect of starting with zero
momentum for the two updates considered here.
Define the deterministic tracking error bound
\begin{equation}
\begin{aligned}
\mathcal E_t={}&p_t\norm{\nabla F(x^0)}_*
 +2L\eta\overline\gamma
 \left[tp_t+\sum_{j=0}^{T-1}(H+|j-t|)w_{t,j}\right]\\
&+\rho\sigma\left(\sum_{j=0}^{T-1}w_{t,j}^2\right)^{1/2}.
\end{aligned}
\label{eq:stagewise-tracking}
\end{equation}

\begin{theorem}[Finite-horizon loss bound]\label{thm:stagewise-general}
Suppose Assumptions~\ref{ass:smooth}--\ref{ass:noise} hold for the
updates~\eqref{eq:weighted-direction}, with fixed $\eta,\gamma_s>0$ and
a fixed measurable choice of minimizer for each stage LMO.
Assume $T\ge M$, $\norm{x^0}\le\eta/2$, $T\overline\gamma\le\tfrac12$,
and $0<\mu\eta\underline\gamma\le4$.
Let $\Delta_t=\E[F(z^t)-F_*]$ and
\[
c=\frac{\mu\eta\underline\gamma}{4(1+2\mu\eta\overline\gamma H)}.
\]
The tracking term $\mathcal E_t$ in~\eqref{eq:stagewise-tracking}
bounds the effects of initialization, gradient drift, and sampling noise.
For $0\le t<K_T$,
\begin{equation}
\Delta_{t+1}\le(1-c)\Delta_t
+L\eta^2\left(2\overline\gamma^2+\tfrac12\underline\gamma\overline\gamma H\right)
+2\eta\mathcal E_t .
\label{eq:finite-recurrence}
\end{equation}
Let $\mathcal B_z$ be the unrolling of this recurrence
in~\eqref{eq:stagewise-finite-bound}. The final published weights
$x^{\mathrm{out}}=(x_s^{\lfloor T/m_s\rfloor})_s$ satisfy
\begin{equation}
\E[F(x^{\mathrm{out}})-F_*]
\le\left(\sqrt{\mathcal B_z}+\sqrt{2L}\,\eta\overline\gamma(M-1)\right)^2 .
\label{eq:stagewise-output}
\end{equation}
\end{theorem}

\paragraph{The product norm and its dual.}\label{app:geometry}
The blockwise dual-norm inequality gives
$\langle h,u\rangle\le\sum_s\norm{h_s}_{s,*}$ whenever
$\max_s\norm{u_s}_s\le1$. Conversely, choose a maximizing unit-ball
vector in each block, which exists by finite-dimensional compactness.
Their tuple attains this upper bound, proving
\[
\norm{h}_*=\sum_s\norm{h_s}_{s,*},\qquad
\norm{h}_2^2=\sum_s\langle h_s,h_s\rangle.
\]
The second identity comes from the fixed product inner product and will
be used for temporal noise cancellation. For Euclidean or Frobenius block
norms, Cauchy--Schwarz gives $\norm{h}_*\le\sqrt S\norm{h}_2$;
for other fixed block norms, finite-dimensional norm equivalence supplies
$\rho$. Only $\norm{h}_*\le\rho\norm{h}_2$ is used below.

\paragraph{Containment and movement.}
The descent argument needs a margin between the iterates and the
boundary of the norm ball, so that the oracle direction can overcome
weight decay. The following lemma establishes this margin and bounds
how far the model can move while a gradient is delayed.
\begin{lemma}[Containment and movement]\label{lem:movement}
Suppose $T\ge M$, $\gamma_s>0$,
$T\overline{\gamma}\le1/2$, and
$\norm{x^0}\le\eta/2$. Every available stage publication satisfies
\[
\eta-\norm{x_s^k}_s\ge\frac\eta4,\qquad km_s\le T.
\]
For $0\le t<K_T$ and $k_s=\lfloor t/m_s\rfloor$,
\[
z_s^{t+1}-z_s^t
=\frac{\gamma_s}{m_s}
 \bigl(\eta\lmo_s(u_s^{k_s+1})-x_s^{k_s}\bigr).
\]
Consequently, for every admitted sample index $0\le j<T$,
\begin{equation}
\begin{aligned}
\norm{z^{t+1}-z^t}&\le2\eta\overline\gamma,
&\norm{z^t-x^0}&\le2\eta\overline\gamma t,\\
\norm{y^j-z^t}&\le2\eta\overline\gamma(H+|j-t|).
\end{aligned}
\label{ema:movement-read}
\end{equation}
All stashed and interpolated models have norm at most $3\eta/4$.
\end{lemma}
\phantomsection\label{proof:movement}
\begin{proof}
All statements hold pathwise. The horizon condition gives
$0<\gamma_s\le m_s/(2T)\le1/2$, so each weight update is a convex
combination of its predecessor and a point of norm at most $\eta$.
Consequently,
\[
\eta-\norm{x_s^k}_s
\ge(1-\gamma_s)^k(\eta-\norm{x_s^0}_s)
\ge\frac\eta2(1-k\gamma_s)\ge\frac\eta4.
\]
Here the second inequality is Bernoulli's inequality, and the last uses
$k\gamma_s\le T\overline{\gamma}\le1/2$.
Stashed blocks are stored weight versions, while interpolated blocks
are convex combinations of consecutive versions; hence both have norm
at most $3\eta/4$.

By linear interpolation, the two indices $t,t+1$ lie in the same
closed stage window $[k_sm_s,(k_s+1)m_s]$, including when $t+1$ is its
right endpoint. Both endpoints exist because $t<K_T$. Subtracting the
two interpolation values gives
$(z_s^{t+1}-z_s^t)=(x_s^{k_s+1}-x_s^{k_s})/m_s$; the weight update then
gives the displayed increment. This calculation holds for every integer
increment along each stage's interpolation. Each block increment has norm at most
$2\eta\gamma_s/m_s$, proving the first bound
in~\eqref{ema:movement-read}. Summation from $z^0=x^0$ gives the bound on
$\norm{z^t-x^0}$.

For an arbitrary read $j$, its version
$v_s(j)=\lfloor\max\{j-\delta_s,0\}/m_s\rfloor$ satisfies
\[
y_s^j=z_s^{m_sv_s(j)},\qquad
0\le j-m_sv_s(j)\le\delta_s+m_s-1\le H.
\]
The bound follows directly from the floor when $j\ge\delta_s$, and
from $v_s(j)=0$ otherwise. Both $m_sv_s(j)$ and $t$ belong to the
available block interval $[0,m_s\lfloor T/m_s\rfloor]$.
Telescoping the block increments across all intervening windows yields
\[
\norm{y_s^j-z_s^t}_s
\le\frac{2\eta\gamma_s}{m_s}|m_sv_s(j)-t|
\le\frac{2\eta\gamma_s}{m_s}(H+|j-t|).
\]
Taking the maximum over stages proves the read bound
in~\eqref{ema:movement-read}. This uses each block's available path;
it does not require a full vector $z^j$ when $j>K_T$.
\end{proof}

\paragraph{From the proof trajectory to the returned model.}
The stages finish their last complete windows at different microbatch
counts. Bounding the loss difference between these final weights and
the common interpolation endpoint gives a guarantee for the model
actually returned.
\begin{lemma}[Final-model transfer]\label{lem:final-transfer}
Under Assumption~\ref{ass:smooth} and the hypotheses of
Lemma~\ref{lem:movement}, suppose $F_*:=\inf_{x\in\mathcal X}F(x)>-\infty$.
Define
\[
q_s=m_s\lfloor T/m_s\rfloor,\qquad
x_s^{\mathrm{out}}=x_s^{\lfloor T/m_s\rfloor}=z_s^{q_s},\qquad
D=2\eta\overline\gamma(M-1).
\]
Then $\norm{x^{\mathrm{out}}-z^{K_T}}\le D$ pathwise. For every
deterministic $\mathcal B\ge0$ such that
$\E[F(z^{K_T})-F_*]\le\mathcal B$,
\[
\E[F(x^{\mathrm{out}})-F_*]
\le\left(\sqrt{\mathcal B}+\sqrt{L/2}\,D\right)^2.
\]
No KL assumption at either endpoint is needed.
\end{lemma}
\begin{proof}
Each block interpolation is defined through its own $q_s$, even when
$q_s>K_T$. The proof of Lemma~\ref{lem:movement} bounds every increment
on that individual block path by $2\eta\gamma_s/m_s$.
Since $T-M+1\le K_T\le q_s\le T$, telescoping gives, pathwise,
\[
\norm{x_s^{\mathrm{out}}-z_s^{K_T}}_s
\le\frac{2\eta\gamma_s}{m_s}(q_s-K_T),\qquad
\norm{x^{\mathrm{out}}-z^{K_T}}\le D.
\]
Write $G(x)=F(x)-F_*\ge0$. Global smoothness and the finite global
infimum imply
\[
\norm{\nabla F(x)}_*^2\le2LG(x)\qquad\text{for every }x.
\]
Indeed, choose a maximizer over the unit ball for the dual pairing and apply the
smoothness upper bound in its negative direction with step
$\norm{\nabla F(x)}_*/L$; comparison with $F_*$ gives the inequality.
Applying smoothness again, now from $z^{K_T}$ to $x^{\mathrm{out}}$, yields
\[
G(x^{\mathrm{out}})\le G(z^{K_T})
 +\sqrt{2LG(z^{K_T})}\,D+\frac L2D^2.
\]
Take expectations and use Jensen's inequality for the square root to
obtain the stated transfer bound.
\end{proof}

\subsubsection{Gradient tracking}\label{app:general}
\begin{lemma}[Gradient tracking under fixed weights]\label{lem:weighted-tracking}
Under the hypotheses of Theorem~\ref{thm:stagewise-general}, for $0\le t<K_T$,
\[
\E{\sum_s\frac{\gamma_s}{m_s}
\norm{u_s^{k_s+1}-\nabla_s F(z^t)}_{s,*}}\le \mathcal E_t.
\]
\end{lemma}

\begin{proof}
Let $\mathcal F_j=\sigma(\xi_0,\ldots,\xi_{j-1})$.
The weight version $x_s^{v_s(j)}$ used by the read depends on gradients
with indices at most $m_sv_s(j)-1\le j-1$.
By induction on the sample index and measurability of the oracle,
$y^j$ is $\mathcal F_j$-measurable. Joint measurability permits substitution of
this random read: conditional integration first bounds the nonnegative
squared error, ensuring integrability for the signed mean identity.
Independence of the fresh sample and Assumption~\ref{ass:noise} give
\[
\epsilon^j:=\nabla f(y^j;\xi_j)-\nabla F(y^j),\qquad
\E[\epsilon^j\mid\mathcal F_j]=0,\qquad
\E[\norm{\epsilon^j}_2^2\mid\mathcal F_j]\le\sigma^2.
\]
The noise is $\mathcal F_{j+1}$-measurable and square-integrable.
We use these conditional identities at $y^j$ only. An interior interpolation
point $z^t$ can depend on later samples.

\paragraph{Bias and drift.}
Expand the direction~\eqref{eq:weighted-direction} and center each
gradient at its read. For $h_s=\nabla_sF(z^t)$,
\begin{align*}
u_s^{k_s+1}-h_s
={}&-b_{s,t}\nabla_sF(x^0)
 +b_{s,t}\bigl(\nabla_sF(x^0)-h_s\bigr)\\
 &+\sum_{j=0}^{T-1}c_{s,j}\bigl(\nabla_sF(y^j)-h_s\bigr)
 +\sum_{j=0}^{T-1}c_{s,j}\epsilon_s^j.
\end{align*}
Weight each block by $\gamma_s/m_s$ and sum its dual norm.
The first term contributes at most $p_t\norm{\nabla F(x^0)}_*$.
By smoothness and~\eqref{ema:movement-read}, the second contributes at
most $2L\eta\overline\gamma tp_t$.
For each $j$, sum over stages before applying smoothness. The resulting
bound on the third term is
\[
\sum_{j=0}^{T-1}w_{t,j}\norm{\nabla F(y^j)-\nabla F(z^t)}_*
\le2L\eta\overline\gamma\sum_{j=0}^{T-1}(H+|j-t|)w_{t,j}.
\]
This bound covers reads on both sides of $t$.

\paragraph{Sampling noise.}
For $i<j$, $\epsilon^i$ is $\mathcal F_j$-measurable, so the
conditional mean identity gives
$\E[\langle\epsilon_s^i,\epsilon_s^j\rangle]=0$. Square integrability
justifies taking this expectation. Since the coefficients are fixed,
\[
\begin{aligned}
\E{\norm{\left(\sum_{j=0}^{T-1}\frac{\gamma_s}{m_s}
 c_{s,j}\epsilon_s^j\right)_{s=1}^S}_2^2}
&=\sum_{j=0}^{T-1}\sum_s
 \left(\frac{\gamma_s}{m_s}c_{s,j}\right)^2
 \E[\norm{\epsilon_s^j}_2^2]\\
&\le\sigma^2\sum_{j=0}^{T-1}w_{t,j}^2.
\end{aligned}
\]
The squared product norm sums block squares, so the noise within a
microbatch can be correlated across stages. Norm comparison and
Cauchy--Schwarz give the last term of~\eqref{eq:stagewise-tracking}.
Adding the bias, drift, and noise terms proves the lemma.
\end{proof}
\subsubsection{Descent and conclusion of the proof}
\phantomsection\label{app:theorem-proof}
\begin{proofof}{Theorem}{thm:stagewise-general}
Fix $0\le t<K_T$ and write $k_s=\lfloor t/m_s\rfloor$.

\paragraph{Pathwise descent.}
Optimality of the block LMO and the dual-norm inequality give, for any
block covectors $h_s,d$,
\[
\begin{aligned}
\langle h_s,\lmo_s(d)\rangle
&\le\langle d,\lmo_s(h_s)\rangle+\norm{h_s-d}_{s,*}\\
&\le-\norm{h_s}_{s,*}+2\norm{d-h_s}_{s,*}.
\end{aligned}
\]
The identity $\langle h_s,\lmo_s(h_s)\rangle=-\norm{h_s}_{s,*}$
uses symmetry of the unit ball; the inequality also covers zero inputs.
With $h_s=\nabla_sF(z^t)$,
the LMO inequality and the interior margin in Lemma~\ref{lem:movement}
imply
\[
\begin{aligned}
\langle h_s,\eta\lmo_s(u_s^{k_s+1})-x_s^{k_s}\rangle
&\le-(\eta-\norm{x_s^{k_s}}_s)\norm{h_s}_{s,*}
 +2\eta\norm{u_s^{k_s+1}-h_s}_{s,*}\\
&\le-\frac\eta4\norm{h_s}_{s,*}
 +2\eta\norm{u_s^{k_s+1}-h_s}_{s,*}.
\end{aligned}
\]
The weight-decay term uses the actual weights $x_s^{k_s}$ appearing
in the increment from Lemma~\ref{lem:movement}. Multiplying by $\gamma_s/m_s$, summing over
stages, and using the product dual norm bounds the linear descent term.
Assumption~\ref{ass:smooth} also gives the usual upper model
\[
F(x+v)\le F(x)+\langle\nabla F(x),v\rangle+\frac L2\norm{v}^2,
\]
by integrating $\langle\nabla F(x+uv)-\nabla F(x),v\rangle$ over
$0\le u\le1$. Applying this upper model with
$v=z^{t+1}-z^t$ and using~\eqref{ema:movement-read} yields
\[
\begin{aligned}
F(z^{t+1})-F_*
\le{}&F(z^t)-F_*
 -\frac\eta4\underline{\gamma}\norm{\nabla F(z^t)}_*\\
&+2\eta\sum_s\frac{\gamma_s}{m_s}
 \norm{u_s^{k_s+1}-\nabla_sF(z^t)}_{s,*}
 +2L\eta^2\overline{\gamma}^2.
\end{aligned}
\]
This inequality is pathwise, so dependence between $z^t$ and its
endpoint update directions causes no difficulty.

\paragraph{Transferring the KL inequality from the gradient reads.}
Assumption~\ref{ass:kl} is imposed at $y^t$, where the stochastic
gradient is evaluated. The descent inequality instead involves $z^t$.
We relate these points using their deterministic distance bound
\[
D=2\eta\overline\gamma H,\qquad \norm{y^t-z^t}\le D.
\]
Smoothness, the triangle inequality, and the read-based KL condition give
\[
\E[\norm{\nabla F(z^t)}_*]
\ge\E[\norm{\nabla F(y^t)}_*]-LD
\ge\mu\E[F(y^t)-F_*]-LD.
\]
The lower smoothness bound from $z^t$ to $y^t$ also gives
\[
\E[F(y^t)-F_*]
\ge\E[F(z^t)-F_*]-D\E[\norm{\nabla F(z^t)}_*]-\frac L2D^2.
\]
Substituting and rearranging yields
\[
\begin{aligned}
\E[\norm{\nabla F(z^t)}_*]
&\ge\frac{\mu}{1+\mu D}\E[F(z^t)-F_*]
 -LD\frac{1+\mu D/2}{1+\mu D}\\
&\ge\frac{\mu}{1+2\mu\eta\overline\gamma H}\E[F(z^t)-F_*]
 -2L\eta\overline\gamma H.
\end{aligned}
\]
All expectations are unconditional, and $D$ is deterministic.
No independence between the read and the interpolation is needed.

\paragraph{Expected loss and the returned model.}
Containment gives a deterministic compact ball on which $F$ and its
gradient are bounded. The conditional second-moment bound makes the
finite sums in the update integrable. Taking expectations in the
pathwise descent inequality, we use the read-based KL bound and
Lemma~\ref{lem:weighted-tracking}. With the theorem's contraction $c$, the
transfer of KL adds $L\eta^2\underline\gamma\overline\gamma H/2$ to
the smoothness remainder $2L\eta^2\overline\gamma^2$, giving
\eqref{eq:finite-recurrence}. Because $0<c\le1$, iteration yields
\begin{equation}
\begin{aligned}
\mathcal B_z={}&(1-c)^{K_T}\bigl(F(x^0)-F_*\bigr)\\
&+\sum_{t=0}^{K_T-1}(1-c)^{K_T-1-t}
\left[L\eta^2\left(2\overline\gamma^2
+\tfrac12\underline\gamma\overline\gamma H\right)+2\eta\mathcal E_t\right],
\end{aligned}
\label{eq:stagewise-finite-bound}
\end{equation}
with $\Delta_{K_T}\le\mathcal B_z$. Use $0^0=1$ in finite geometric
sums when $c=1$. Applying Lemma~\ref{lem:final-transfer} with this
$\mathcal B_z$ gives~\eqref{eq:stagewise-output}.
\end{proofof}

\subsection{EMA and Nesterov gradient weights}\label{app:ema-coefficients}
\subsubsection{Weights for both momentum updates}
Unrolling the window EMA of Algorithm~\ref{alg:pipeline} from
$d_s^0=0$ gives
\[
\begin{aligned}
d_s^{k_s+1}
 &=\alpha_s\sum_{\ell=0}^{k_s}(1-\alpha_s)^{k_s-\ell}\bar g_s^\ell
 =\sum_{j=0}^{T-1}c_{s,j}g_s^j,\\
c_{s,j}
 &=\begin{cases}
 (\alpha_s/m_s)(1-\alpha_s)^{k_s-\lfloor j/m_s\rfloor},
 &0\le j<n_s(t),\\
 0,&n_s(t)\le j<T.
 \end{cases}
\end{aligned}
\]
The total mass is $1-(1-\alpha_s)^{k_s+1}$.
Use $0^0=1$ when $\alpha_s=1$, which assigns weight $1/m_s$ to
each gradient of the current window and zero weight to prior windows.
For either momentum choice in Section~\ref{sec:results}, mixing this
buffer with the current window gives
\begin{equation}
\begin{aligned}
c^{(\omega)}_{s,j}
&=(1-\omega\alpha_s)c_{s,j}
 +\frac{\omega\alpha_s}{m_s}\mathbf 1_{\{k_sm_s\le j<n_s(t)\}},\\
b^{(\omega)}_{s,t}
&=(1-\omega\alpha_s)(1-\alpha_s)^{k_s+1}.
\end{aligned}
\label{eq:momentum-coefficients}
\end{equation}
The missing mass $b^{(\omega)}_{s,t}$ equals $1-\sum_j c^{(\omega)}_{s,j}$:
the current window contributes mass $\omega\alpha_s$, and the EMA
contributes its original mass scaled by $1-\omega\alpha_s$.
All coefficients are deterministic, nonnegative, and supported on the
completed windows $0\le j<n_s(t)$. The total mass is at most one, so
Theorem~\ref{thm:stagewise-general} applies to either choice with any fixed
$\alpha_s\in(0,1]$. When $\alpha_s=1$, both give the current window average.
For $\omega=1$ we write $\widetilde c_{s,j}=c^{(1)}_{s,j}$ and use
$\widetilde{\mathcal E}_t$ for the resulting tracking bound.

The same Nesterov combination appears before Muon's matrix
orthogonalization~\citep{jordan2024muon}. Writing the buffer as
$d_s^k/\alpha_s$ makes its current-gradient coefficient one. The
Nesterov input in Section~\ref{sec:results} is $\alpha_s$ times
$\bar g_s^k+(1-\alpha_s)d_s^{k+1}/\alpha_s$ in that convention.
Positive rescaling leaves the set of LMO minimizers unchanged.
A scale-consistent choice gives identical directions under these buffer
conventions. Our proof uses the normalized input and a fixed measurable
choice of minimizer.

\subsubsection{Tracking with stage-scaled momentum}
\begin{lemma}[Tracking with stage-scaled EMA]\label{lem:tracking}
Use $\omega=0$ and $\alpha_s=1-(1-\alpha)^{m_s}$ with
$0<\alpha\le1/(4M)$.
Under the hypotheses of Lemma~\ref{lem:weighted-tracking}, the
tracking bound~\eqref{eq:stagewise-tracking} satisfies
\[
\begin{aligned}
\mathcal E_t\le\overline\gamma\Big[
 &(1-\alpha)^{t+1}\norm{\nabla F(x^0)}_*
 +6L\eta\overline\gamma\left(H+\frac1\alpha\right)\\
 &+\sqrt2\rho\sigma\sqrt\alpha\Big].
\end{aligned}
\]
\end{lemma}

\phantomsection\label{proof:tracking}
\begin{proof}
Write $q=1-\alpha$. The EMA coefficients have
geometric factor $q^{m_s(k_s-\lfloor j/m_s\rfloor)}$, with missing
mass $q^{n_s(t)}$. Since $n_s(t)\ge t+1$, we have
$p_t\le\overline\gamma q^{t+1}$.
We next bound these coefficients uniformly over stages. Bernoulli's
inequality and $\alpha M\le1/4$ give $q^M\ge3/4$.
The geometric identity gives
$\alpha_s/m_s=\alpha(1+q+\cdots+q^{m_s-1})/m_s\le\alpha$.
For $j\le t$, writing $t$ and $j$ as multiples of $m_s$ plus their
remainders shows
\[
m_s(k_s-\lfloor j/m_s\rfloor)\ge t-j-(m_s-1).
\]
Combining this with $q^{-(m_s-1)}\le4/3$ gives the first bound below.
For $j>t$ with positive weight, $j$ is in the same window as $t$,
so $\lfloor j/m_s\rfloor=k_s$ and $j\le t+M-1$. Thus
\[
\max_s c_{s,j}\le
\begin{cases}
\dfrac{4\alpha}{3}q^{t-j},&0\le j\le t,\\[2pt]
\alpha,&t<j\le t+M-1,\\
0,&j>t+M-1.
\end{cases}
\]
Numerical sums may be extended beyond $T-1$ using these upper bounds;
this introduces no additional samples.

The geometric series for total mass, age, and squared coefficients
now give
\begin{equation}
\begin{aligned}
\sum_{j=0}^{T-1}\max_s c_{s,j}
&\le\frac43+\alpha(M-1)<3,\\
\sum_{j=0}^{T-1}|j-t|\max_s c_{s,j}
&\le\frac{4q}{3\alpha}+\frac{\alpha M(M-1)}2<\frac2\alpha,\\
\sum_{j=0}^{T-1}(\max_s c_{s,j})^2
&\le\frac{16\alpha}{9(2-\alpha)}+\alpha^2(M-1)<2\alpha.
\end{aligned}\label{ema:later-sums}
\end{equation}
Here we used $\sum_{r\ge0}q^r=1/\alpha$,
$\sum_{r\ge0}rq^r=q/\alpha^2$, and
$\sum_{r\ge0}q^{2r}=1/[\alpha(2-\alpha)]$.
The future contributions in the three lines are at most
$1/4$, $1/(32\alpha)$, and $\alpha/4$, respectively;
also $2-\alpha\ge7/4$. These facts justify the final numerical bounds.

The gradient drift associated with the missing mass obeys
\begin{equation}
q^{t+1}\norm{\nabla F(x^0)-\nabla F(z^t)}_*
\le2L\eta\overline\gamma t q^{t+1}
\le\frac{L\eta\overline\gamma}{\alpha}.
\label{ema:initial-drift}
\end{equation}
For the last inequality, $tq^{t+1}\le1/(2\alpha)$: for $t\ge1$,
pairing $q^i$ and $q^{2t-1-i}$ gives
$2tq^t\le\sum_{i=0}^{2t-1}q^i\le1/\alpha$;
for $t=0$ the inequality is immediate.
Since $w_{t,j}\le\overline\gamma\max_s c_{s,j}$, substituting
\eqref{ema:later-sums} and~\eqref{ema:initial-drift} into
\eqref{eq:stagewise-tracking} proves the lemma.
In particular, the drift coefficient for $1/\alpha$ is at most
$5L\eta\overline\gamma$ inside the brackets, which we bound by
$6L\eta\overline\gamma$.
\end{proof}

\begin{lemma}[Tracking with stage-scaled Nesterov momentum]
\label{lem:nesterov-scaled-tracking}
Under the hypotheses of Lemma~\ref{lem:weighted-tracking}, use $\omega=1$,
$\gamma_s=m_s\gamma$, and $\alpha_s=1-(1-\alpha)^{m_s}$ with
$0<\alpha\le 1/(4M)$.
Writing $h=\eta\gamma$, the tracking term satisfies
\[
\widetilde{\mathcal E}_t\le\gamma\Bigl[
 (1-\alpha)^{t+1}\norm{\nabla F(x^0)}_*
 +6Lh(H+1/\alpha)+\sqrt5\rho\sigma\sqrt\alpha\Bigr].
\]
\end{lemma}

\begin{proof}
Fix $t<K_T$ and set $C_j=\max_s c_{s,j}$ and
$D_j=\max_s (\alpha_s/m_s)\mathbf 1_{\{k_sm_s\le j<n_s(t)\}}$.
Equation~\eqref{eq:momentum-coefficients} gives
$\max_s c^{(1)}_{s,j}\le C_j+D_j$.
All sums are over $0\le j<T$. Since $\alpha_s/m_s\le\alpha$,
$D_j\le\alpha\mathbf 1_{\{|j-t|\le M-1\}}$.
The geometric estimates before~\eqref{ema:later-sums} yield
\[
\begin{aligned}
\sum_j(C_j+D_j)&\le\frac43+3\alpha M\le\frac{25}{12}<3,\\
\sum_j|j-t|(C_j+D_j)
&\le\frac4{3\alpha}+\frac32\alpha M(M-1),\\
\sum_j(C_j+D_j)^2
&\le\frac{32\alpha}{9(2-\alpha)}+\alpha^2(6M-4)
 \le\frac{445}{126}\alpha<5\alpha.
\end{aligned}
\]
The second line, together with $\alpha M\le1/4$, is at most
$137/(96\alpha)$. The squared bound uses
$(C_j+D_j)^2\le2C_j^2+2D_j^2$, $\alpha\le1/4$, and
$\alpha M\le1/4$.

\paragraph{Initialization, drift, and noise.}
The Nesterov missing mass is no larger than the EMA missing mass:
it is at most $(1-\alpha)^{t+1}$ and satisfies
$t(1-\alpha)^{t+1}\le1/(2\alpha)$. Adding this initialization-drift
age to the age bound above gives $185/(96\alpha)<3/\alpha$.
Substituting the coefficient bounds and missing mass into the
tracking expression proves the claim.
\end{proof}

\paragraph{Unrolling the EMA bound.}
Substituting Lemma~\ref{lem:tracking} into~\eqref{eq:finite-recurrence}
and using $\underline\gamma\le\overline\gamma$ gives
\[
\begin{aligned}
\E[F(z^{t+1})-F_*]\le{}&(1-c)\E[F(z^t)-F_*]\\
&+L\eta^2\overline\gamma^2
 \left(2+\frac{25}{2}H+\frac{12}\alpha\right)
 +2\sqrt2\eta\overline\gamma\rho\sigma\sqrt\alpha\\
&+2\eta\overline\gamma\norm{\nabla F(x^0)}_*(1-\alpha)^{t+1}.
\end{aligned}
\]
The theorem's step conditions give $0<c\le1$, so the recurrence can
be iterated without reversing inequalities.
Starting from $z^0=x^0$, each constant forcing term is multiplied by
\[
\sum_{t=0}^{K_T-1}(1-c)^{K_T-1-t}=\frac{1-(1-c)^{K_T}}c.
\]
Keeping the initialization contribution inside its finite sum gives
\begin{equation}
\begin{aligned}
\E[F(z^{K_T})-F_*]\le{}&(1-c)^{K_T}\bigl(F(x^0)-F_*\bigr)\\
&+\frac{L\eta^2\overline\gamma^2}{c}
 \left(2+\frac{25}{2}H+\frac{12}\alpha\right)[1-(1-c)^{K_T}]\\
&+\frac{2\sqrt2\eta\overline\gamma\rho\sigma}{c}
 \sqrt\alpha[1-(1-c)^{K_T}]\\
&+2\eta\overline\gamma\norm{\nabla F(x^0)}_*
 \sum_{t=0}^{K_T-1}(1-c)^{K_T-1-t}(1-\alpha)^{t+1}.
\end{aligned}\label{eq:unrolled-bound}
\end{equation}
We use $0^0=1$ in finite sums, including when $1-c=0$.

For fixed coefficients, radius, horizon, and minimum effective step,
and common valid problem constants, lowering each $\gamma_s/m_s$ to
$\underline\gamma$ weakly decreases $p_t$, $w_{t,j}$, and
$\overline\gamma$. It weakly increases $c$ and decreases every
nonnegative forcing term in~\eqref{eq:finite-recurrence}. Induction
from the common initial gap shows that the finite-horizon certificate
and the final transfer term both weakly decrease. This bound comparison
motivates linear learning rates $\gamma_s=m_s\gamma$.

\Needspace{16\baselineskip}
\subsection{Matched rates and the microbatch budget}\label{app:parameters}
\begin{corollary}[Matched parameter choices for EMA and Nesterov]
\label{thm:main}
Fix $x^0$, $0<\varepsilon<F(x^0)-F_*$, and either choice of $\omega$.
Suppose Assumptions~\ref{ass:smooth}--\ref{ass:noise} hold for the prescribed
run. Choose
\begin{equation}
\eta\ge\max\left\{2\norm{x^0},\frac{16}{\mu}
 \log\frac{4(F(x^0)-F_*+4\norm{\nabla F(x^0)}_*/\mu)}{\varepsilon}\right\}.
\label{eq:radius}
\end{equation}
Let $\nu_0=\sqrt2$ and $\nu_1=\sqrt5$ for the two choices of $\omega$.
Use the parameters
\begin{equation}
\begin{gathered}
\gamma=\frac1{2T},\qquad \gamma_s=m_s\gamma,\qquad
\alpha_s=1-(1-\alpha)^{m_s},\\
\alpha^{-1}=\max\left\{4M,
 \frac{1024\nu_\omega^2\rho^2\sigma^2}{\mu^2\varepsilon^2}\right\}.
\end{gathered}
\label{eq:witness}
\end{equation}
When $\sigma=0$, this gives $\alpha=1/(4M)$.
Take the integer microbatch budget
\begin{equation}
T\ge\left\lceil\max\left\{2M,
 \frac{8L\eta}{\mu\varepsilon}\left(2+12H+\frac{12}\alpha\right)
 \right\}\right\rceil
\label{eq:budget}
\end{equation}
Then the returned model satisfies
\[
\E[F(x^{\mathrm{out}})-F_*]
<\left(\sqrt{4/5}+\frac1{384}\right)^2\varepsilon<\varepsilon.
\]
\end{corollary}

The gradient norm in~\eqref{eq:radius} can be bounded
by~\eqref{eq:initial-feasibility}, without an additional gradient query.

The initialization term contains the finite geometric convolution
\begin{equation}
\begin{aligned}
\sum_{t=0}^{K_T-1}(1-c)^{K_T-1-t}(1-\alpha)^{t+1}
=\begin{cases}
\displaystyle(1-\alpha)\frac{(1-c)^{K_T}-(1-\alpha)^{K_T}}
 {\alpha-c},&\alpha\ne c,\\[8pt]
\displaystyle(1-\alpha)K_T(1-c)^{K_T-1},&\alpha=c.
\end{cases}
\end{aligned}\label{eq:ema-loss-convolution}
\end{equation}
The first identity follows by telescoping after multiplication by its
denominator; in the second, every summand is equal. The convention
$0^0=1$ covers a zero contraction factor and $K_T=1$.

\phantomsection\label{app:parameters-proof}
\begin{proof}[Proof of Corollary~\ref{thm:main} and Theorem~\ref{thm:matched-scaling}]
The tracking bounds share the initialization and drift terms.
The noise coefficient is $\nu_\omega$. Lemma~\ref{lem:tracking} gives
$\nu_0=\sqrt2$ for EMA, and Lemma~\ref{lem:nesterov-scaled-tracking}
gives $\nu_1=\sqrt5$ for Nesterov. Under matched scaling, the
general recurrence~\eqref{eq:finite-recurrence} therefore unrolls as
in~\eqref{eq:unrolled-bound}, with $\nu_\omega$ in place of
$\sqrt2$ in the noise term. The steps below apply to either run
under its own expected KL condition at the gradient reads.

\paragraph{Feasibility.}
Since $y^0=x^0$ is deterministic, Assumption~\ref{ass:kl} gives
$\norm{\nabla F(x^0)}_*\ge\mu\bigl(F(x^0)-F_*\bigr)$.
The smoothness inequality used in Lemma~\ref{lem:final-transfer} then gives
\begin{equation}
\norm{\nabla F(x^0)}_*^2\le2L\bigl(F(x^0)-F_*\bigr),
\qquad \mu^2\varepsilon<\mu^2\bigl(F(x^0)-F_*\bigr)\le2L.
\label{eq:initial-feasibility}
\end{equation}
The selected parameters satisfy $0<\alpha\le1/(4M)$ and
$0<\alpha_s=1-(1-\alpha)^{m_s}<1$, together with
$\norm{x^0}\le\eta/2$ and $T\overline\gamma=T\gamma=1/2$.
Moreover,~\eqref{eq:budget} and~\eqref{eq:initial-feasibility} give
\[
\frac{\mu\eta\gamma}{\alpha}
=\frac{\mu\eta}{2\alpha T}
\le\frac{\mu^2\varepsilon}
 {16L\alpha(2+12H+12/\alpha)}
\le\frac{\mu^2\varepsilon}{192L}<\frac1{96}.
\]
Thus $0<\mu\eta\gamma\le\alpha\le1/4$, verifying the remaining
step condition of the theorem; also $c<\alpha/384$.

We next bound the loss of contraction from transferring KL to $z^t$.
Using $\gamma=1/(2T)$,~\eqref{eq:budget}, and
\eqref{eq:initial-feasibility} gives
\[
2\mu\eta\gamma H=\frac{\mu\eta H}{T}
\le\frac{\mu^2\varepsilon H}{8L(2+12H+12/\alpha)}
\le\frac1{48}.
\]
For $H=0$ the left side is zero. The same budget and the cap
$\alpha\le1/(4M)$ imply
\[
T\ge\frac{384L\eta M}{\mu\varepsilon}>192\mu\eta M.
\]
By~\eqref{eq:radius}, $\mu\eta\ge16\log4$, so in particular $T>4M$.
Since $T-K_T\le M-1$, this gives $K_T\ge3T/4$.
Consequently
\[
cK_T\ge\frac{\mu\eta}{8T(49/48)}\frac{3T}{4}
=\frac9{98}\mu\eta>\frac{\mu\eta}{16},\qquad
(1-c)^{K_T}\le e^{-cK_T}\le e^{-\mu\eta/16}.
\]
This establishes parameter feasibility before using the loss bound.

\paragraph{Retaining the initial momentum contraction.}
The coupling above implies $\alpha-c\ge\alpha/2>0$.
Hence~\eqref{eq:ema-loss-convolution} gives
\begin{align*}
&2\eta\gamma\norm{\nabla F(x^0)}_*
\sum_{t=0}^{K_T-1}(1-c)^{K_T-1-t}(1-\alpha)^{t+1}\\
&\qquad\le\frac{4\eta\gamma\norm{\nabla F(x^0)}_*}{\alpha}(1-c)^{K_T}
\le\frac{4\norm{\nabla F(x^0)}_*}{\mu}(1-c)^{K_T}.
\end{align*}
The last inequality uses $\mu\eta\gamma\le\alpha$.
Substitute this estimate into the unrolled bound for $\omega$, use
the exponential contraction bound, $\gamma=1/(2T)$, and
$1-(1-c)^{K_T}\le1$. We obtain
\[
\begin{aligned}
\E[F(z^{K_T})-F_*]\le{}&
\left(F(x^0)-F_*+\frac{4\norm{\nabla F(x^0)}_*}{\mu}\right)e^{-\mu\eta/16}\\
&+\frac{2L\eta}{\mu T}\left(1+\frac{\mu\eta H}{T}\right)
 \left(2+\frac{25}{2}H+\frac{12}\alpha\right)\\
&+\frac{8\nu_\omega\rho\sigma}{\mu}
 \left(1+\frac{\mu\eta H}{T}\right)\sqrt\alpha.
\end{aligned}
\]
The first term is at most $\varepsilon/4$ by~\eqref{eq:radius}.
For the second and third terms, use $1+\mu\eta H/T\le49/48$ and
\[
2+\frac{25}{2}H+\frac{12}\alpha
\le\frac{25}{24}\left(2+12H+\frac{12}\alpha\right).
\]
The cap in~\eqref{eq:witness} gives
$8\nu_\omega\rho\sigma\sqrt\alpha/\mu\le\varepsilon/4$.
Together with~\eqref{eq:budget}, this yields
\[
\E[F(z^{K_T})-F_*]
\le\frac\varepsilon4
 +\frac{49}{48}\frac{25}{24}\frac\varepsilon4
 +\frac{49}{48}\frac\varepsilon4
=\frac{3553}{4608}\varepsilon<\frac{4\varepsilon}{5}.
\]
The noise term vanishes when $\sigma=0$.

\paragraph{Accuracy of the returned weights.}
For the selected parameters, the distance in
Lemma~\ref{lem:final-transfer} is $D=\eta(M-1)/T$.
The bound $T\ge384L\eta M/(\mu\varepsilon)$ established above and
$\mu^2\varepsilon<2L$ from~\eqref{eq:initial-feasibility} imply
\[
\sqrt{L/2}\,D
\le\frac{\mu\varepsilon}{384\sqrt{2L}}
<\frac{\sqrt\varepsilon}{384}.
\]
Applying Lemma~\ref{lem:final-transfer} with $\mathcal B=4\varepsilon/5$ gives
\[
\E[F(x^{\mathrm{out}})-F_*]
<\left(\sqrt{4/5}+\frac1{384}\right)^2\varepsilon<\varepsilon.
\]
This proves the stated accuracy with the budget~\eqref{eq:budget}.

\paragraph{Expanding the iteration complexity.}
Choose $T$ equal to the ceiling in~\eqref{eq:budget}. Substituting
$\alpha^{-1}$ from~\eqref{eq:witness} yields
\[
T=O\!\left(\max\left\{
M,\quad
\frac{L\eta(H+M)}{\mu\varepsilon},\quad
\frac{L\eta\rho^2\sigma^2}{\mu^3\varepsilon^3}
\right\}\right).
\]
Let
\[
\ell_\varepsilon=
\log\frac{4(F(x^0)-F_*+4\norm{\nabla F(x^0)}_*/\mu)}{\varepsilon}
\]
be the logarithm in~\eqref{eq:radius}. If
$16\ell_\varepsilon/\mu\ge2\norm{x^0}$, choose
$\eta=16\ell_\varepsilon/\mu$. Substitution yields the explicit form
of~\eqref{eq:complexity}:
\[
T=O\!\left(\ell_\varepsilon\max\left\{
\frac{L(H+M)}{\mu^2\varepsilon},
\frac{L\rho^2\sigma^2}{\mu^4\varepsilon^3}\right\}\right).
\]
The baseline is absorbed because~\eqref{eq:initial-feasibility} gives
$L(H+M)/(\mu^2\varepsilon)>M/2$.
If $2\norm{x^0}$ dominates or a larger radius is chosen, use
the radius-dependent bound with that $\eta$. A common read-based KL
constant $\mu$ is required across any accuracy-dependent runs being compared.

For the stationary-noise allowance $(49/48)\varepsilon/4$ used above,
the two caps in~\eqref{eq:witness} are the constraints on $\alpha$.
The sufficient budget~\eqref{eq:budget} decreases with $\alpha$, so
choosing the largest permitted $\alpha$ minimizes it under these caps.
This does not assert global optimality of the allocation or the exact
finite bound.
\end{proof}

\subsection{Parameter choices for stagewise SCG}
\label{app:stagewise-parameters}

We specialize Theorem~\ref{thm:stagewise-general} to Algorithm~\ref{alg:pipeline}
with EMA momentum. Linear learning rates $\gamma_s=m_s\gamma$ give every
stage the same effective rate per microbatch. Square-root learning rates
$\gamma_s=\sqrt{m_s}\gamma$ give each stage the effective rate
$\gamma/\sqrt{m_s}$. We analyze both profiles with stage-scaled or shared
momentum. Table~\ref{tab:theory-profiles} summarizes their rates.

\begin{table}[tbp]
\centering\small
\begin{tabular}{@{}llcc@{}}
\toprule
Learning rates & Momentum & Schedule factor & Noise factor\\
\midrule
Linear & Stage-scaled & $H+M$ & $1$\\
Linear & Shared & $H(1+\log M)+M$ & $M$\\
Square-root & Stage-scaled & $M(H+M)$ & $M^2$\\
Square-root & Shared & $M(H+\sqrt M)$ & $M^{5/2}$\\
\bottomrule
\end{tabular}
\caption{Microbatch complexity for the four EMA prescriptions, up to
constants and logarithms. Take the maximum of the schedule factor times
$L/(\mu^2\varepsilon)$ and the noise factor times
$L\rho^2\sigma^2/(\mu^4\varepsilon^3)$.
The individual results specify the logarithms and radius conditions.}
\label{tab:theory-profiles}
\end{table}

\subsubsection{Stage-scaled momentum}
\label{app:stagewise-momentum}

The EMA case $\omega=0$ of Corollary~\ref{thm:main} gives the linear-rate prescription
$\gamma_s=m_s\gamma$ with stage-scaled momentum
$\alpha_s=1-(1-\alpha)^{m_s}$ and the explicit choices
in~\eqref{eq:radius}--\eqref{eq:budget}. The identity
$(1-\alpha_s)^{1/m_s}=1-\alpha$ expresses a common effective momentum
retention per microbatch, with one EMA update at the end of each window.

\begin{corollary}[Square-root learning rates with stage-scaled momentum]
\label{cor:toy-sqrt-scaled}\label{app:toy-sqrt-scaled}
Use Algorithm~\ref{alg:pipeline} with zero initial momentum. Write
$\Delta_0=F(x^0)-F_*$, $G_0=\norm{\nabla F(x^0)}_*$, and $\kappa=\sqrt M$.
For $0<\varepsilon<\Delta_0$, choose
\begin{equation}
\begin{aligned}
\eta&\ge\max\left\{2\norm{x^0},\,
 \frac{16\kappa}{\mu}
 \log\frac{4(\Delta_0+4G_0/\mu)}{\varepsilon}\right\},\\
\alpha&=\min\left\{\frac1{4M},\,
 \frac{\mu^2\varepsilon^2}{2048M\rho^2\sigma^2}\right\},\\
T&\ge\left\lceil\max\left\{2M,\,
 \frac{8\kappa L\eta}{\mu\varepsilon}
 \left(2+12H+\frac{12}{\alpha}\right)\right\}\right\rceil,\\
\gamma&=\frac1{2T},\qquad
 \gamma_s=\sqrt{m_s}\gamma,\qquad
 \alpha_s=1-(1-\alpha)^{m_s}.
\end{aligned}
\label{eq:toy-sqrt-scaled-prescription}
\end{equation}
The noise-dependent entry is $+\infty$ when $\sigma=0$.
If Assumptions~\ref{ass:smooth}--\ref{ass:noise} hold for this run,
including expected KL at the actual gradient reads, the returned weights
$x^{\mathrm{out}}=(x_s^{\lfloor T/m_s\rfloor})_s$ satisfy
\[
\E[F(x^{\mathrm{out}})-F_*]
 <\left(\sqrt{4/5}+\frac1{384}\right)^2\varepsilon<\varepsilon.
\]
When the logarithmic radius term dominates initialization, choosing the
smallest prescribed radius and integer horizon gives
\[
T=O\!\left(
 \max\left\{\frac{LM(H+M)}{\mu^2\varepsilon},\,
 \frac{LM^2\rho^2\sigma^2}{\mu^4\varepsilon^3}\right\}
 \log\frac{4(\Delta_0+4G_0/\mu)}{\varepsilon}\right).
\]
The complexity statement uses common valid problem constants across the
accuracy-dependent runs.
\end{corollary}

\begin{proof}
Here $\underline\gamma=\gamma/\kappa$ and
$\overline\gamma\le\gamma$. Lemma~\ref{lem:tracking} allows these rates.
Replacing $\overline\gamma$ by its upper bound in the descent recurrence
gives a conservative contraction
\[
 R=1+2\mu\eta\gamma H,\qquad
 c_0=\frac{\mu\eta\gamma}{4\kappa R}.
\]
Using $\mu^2\varepsilon<2L$ from~\eqref{eq:initial-feasibility}, the
prescribed budget gives $\mu\eta\gamma\le\alpha$, $R\le49/48$,
$T>4M$, and hence $K_T\ge3T/4$ and
$c_0K_T\ge\mu\eta/(16\kappa)$.
These inequalities also verify the step, containment, and contraction
conditions of Theorem~\ref{thm:stagewise-general}.

The initialization convolution must retain its decay. Since
$c_0\le\alpha/2$,~\eqref{eq:ema-loss-convolution} gives
\[
2\eta\gamma G_0\sum_{t=0}^{K_T-1}
 (1-c_0)^{K_T-1-t}(1-\alpha)^{t+1}
\le\frac{4G_0}{\mu}(1-c_0)^{K_T}.
\]
Consequently,~\eqref{eq:unrolled-bound} and Lemma~\ref{lem:tracking}
bound $\E[F(z^{K_T})-F_*]$ by
\begin{align*}
&\left(\Delta_0+\frac{4G_0}{\mu}\right)e^{-\mu\eta/(16\kappa)}\\
&\quad+\frac{4\kappa L\eta\gamma R}{\mu}
 \left(2+\frac{25}{2}H+\frac{12}{\alpha}\right)
 +\frac{8\sqrt2\kappa\rho\sigma R}{\mu}\sqrt\alpha.
\end{align*}
The radius bounds the first term by $\varepsilon/4$. The budget and
noise cap bound the other two terms by
$(49/48)(25/24)\varepsilon/4$ and $(49/48)\varepsilon/4$,
respectively, so their sum is at most
$3553\varepsilon/4608<4\varepsilon/5$.
Finally the budget implies
$T\ge384\kappa L\eta M/(\mu\varepsilon)$, giving
\[
 \sqrt{L/2}\,2\eta\overline\gamma(M-1)
 \le\sqrt{L/2}\frac{\eta(M-1)}{T}
 <\frac{\sqrt\varepsilon}{384\kappa}
 \le\frac{\sqrt\varepsilon}{384}.
\]
Lemma~\ref{lem:final-transfer}, applied to this refined interpolation
bound, proves the accuracy claim. Substituting
$1/\alpha=\max\{4M,2048M\rho^2\sigma^2/(\mu^2\varepsilon^2)\}$
into the budget proves the stated order.
\end{proof}

\subsubsection{Shared momentum}
\label{app:shared-momentum-tuning}

\paragraph{Choosing the momentum coefficient and effective step.}
The two shared-momentum bounds below have the form
\begin{equation}
\mathcal B_z=(1-c_0)^{K_T}\Delta_0
 +\frac{R\kappa}{\mu}\left[4Lh\left(A+\frac B\alpha\right)
       +C\rho\sigma\sqrt\alpha\right],
\label{eq:shared-tuning-form}
\end{equation}
where $\Delta_0=F(x^0)-F_*$, $h=\eta\gamma$, $R=1+2\mu hH$, and
$c_0=\mu h/(4\kappa R)$. Here $\kappa\ge1$, $A\ge25H/2$,
$B\ge13M/\kappa$, and $C>0$. The shared-momentum profiles in this section
and Section~\ref{app:nesterov} use:

\begin{center}
\begin{tabular}{@{}lccccc@{}}
\toprule
Learning rates & $\kappa$ & $A$ & $B$ & $C$ (EMA) & $C$ (Nesterov)\\
\midrule
Linear & $1$ & $2+(\tfrac{25}{2}+12\log M)H$ & $13M$ & $8\sqrt2$ & $8\sqrt5$\\
Square-root & $\sqrt M$ & $2+\tfrac{41}{2}H$ & $22\sqrt M$ & $16$ & $16$\\
\bottomrule
\end{tabular}
\end{center}

The transfer term in the final-weight bound is independent of $\alpha$,
so minimizing~\eqref{eq:shared-tuning-form} also minimizes the relaxed
final-weight bound. For fixed $h$, the derivative has the sign of
$-8LhB+C\rho\sigma\alpha^{3/2}$. When $\sigma>0$ it crosses zero once,
from negative to positive, giving the minimizer
$\min\{1/4,(8LhB/(C\rho\sigma))^{2/3}\}$ on $(0,1/4]$.
When $\sigma=0$, the bound decreases with $\alpha$ and is minimized at $1/4$.

For $0<\varepsilon<\Delta_0$, let $\ell=\log(4\Delta_0/\varepsilon)$.
To certify the optimized residual, compare it with its value at
\begin{equation}
\alpha_\varepsilon=\min\left\{\frac14,
 \frac{\mu^2\varepsilon^2}{16C^2\kappa^2\rho^2\sigma^2}\right\},\qquad
P=A+\frac B{\alpha_\varepsilon},
\label{eq:shared-tuning-comparison}
\end{equation}
taking $\alpha_\varepsilon=1/4$ when $\sigma=0$.
The run uses the minimizer at its chosen $h$.
Choose $T\ge2M$ and $T\ge128L\kappa^2\ell P/(\mu^2\varepsilon)$.
Then $K_T\ge T/2$ and, by $\mu^2\varepsilon<2L$ from
\eqref{eq:initial-feasibility}, $K_T>32\kappa^2\ell P$.
For $\theta=1-e^{-\ell/K_T}$ we have $0<\theta\le\ell/K_T$, so
\[
8\kappa H\theta\le\frac{H}{4\kappa P}\le\frac1{50},\qquad
h=\frac{4\kappa\theta}{\mu(1-8\kappa H\theta)}>0,\qquad
R=\frac1{1-8\kappa H\theta}\le\frac{50}{49}<\frac{49}{48}.
\]
The delay term vanishes for $H=0$. Since $P\ge52M/\kappa$,
$\mu h/\kappa=4\theta R<4$. Choosing
$\eta=\max\{2\norm{x^0},2Th\}$ and $\gamma=h/\eta$ gives
$\norm{x^0}\le\eta/2$ and $T\gamma\le1/2$.
The selected $h$ gives $c_0=\theta$, so the initial gap term is exactly
$\varepsilon/4$. Since $c_0$ increases with $h$, this is the smallest $h$
that makes that term at most $\varepsilon/4$.

At the comparison coefficient, $h\le4\kappa R\ell/(\mu K_T)$ gives
\[
\frac{4LhR\kappa}{\mu}P\le R^2\frac\varepsilon4,\qquad
\frac{C\rho\sigma R\kappa}{\mu}\sqrt{\alpha_\varepsilon}
\le R\frac\varepsilon4.
\]
The second term is zero when $\sigma=0$. The relaxed residual at the
minimizer is no larger. Together with the initial term, this gives
$\mathcal B_z\le7057\varepsilon/9216<4\varepsilon/5$.
The same horizon gives $h\le R\mu\varepsilon/(16L\kappa P)$, and for
$M>1$ the additional term for the final weights satisfies
\begin{equation}
\sqrt{L/2}\,2h(M-1)
\le\frac{R\mu\varepsilon(M-1)}{8\kappa\sqrt{2L}\,P}
<\frac{R(M-1)}{8\kappa P}\sqrt\varepsilon
\le\frac{49}{19968}\sqrt\varepsilon<\frac{\sqrt\varepsilon}{384}.
\label{eq:shared-tuning-transfer}
\end{equation}
The transfer term is zero for $M=1$.

\begin{corollary}[Linear learning rates with shared momentum]
\label{cor:stagewise-shared}
Use $\gamma_s=m_s\gamma$ under the hypotheses of
Theorem~\ref{thm:stagewise-general}.
Let $\alpha_s=\alpha$ for every stage, with $0<\alpha\le1/4$, and
write $h=\eta\gamma$. An explicit finite-horizon bound is
\begin{equation}
\begin{aligned}
\mathcal B_z={}&
 \left(1-\frac{\mu h}{4(1+2\mu hH)}\right)^{K_T}
 \bigl(F(x^0)-F_*\bigr)\\
&+\frac{4Lh(1+2\mu hH)}{\mu}
 \left(2+\left(\tfrac{25}{2}+12\log M\right)H
       +\frac{13M}{\alpha}\right)\\
&+\frac{8\sqrt2\rho\sigma(1+2\mu hH)}{\mu}\sqrt\alpha.
\end{aligned}
\label{eq:shared-relaxed-bound}
\end{equation}
It bounds $\E[F(z^{K_T})-F_*]$, and the returned-model bound is
\eqref{eq:stagewise-output} with this $\mathcal B_z$ and transfer
distance $2h(M-1)$. For fixed $h$, the exact minimizer of this relaxed
bound over $0<\alpha\le1/4$ is
\[
\widehat\alpha(h)=
\begin{cases}
\displaystyle\min\left\{\frac14,
 \left(\frac{13LhM}{\sqrt2\rho\sigma}\right)^{2/3}\right\},
 &\sigma>0,\\[2pt]
\displaystyle\frac14,&\sigma=0.
\end{cases}
\]

In particular, let $0<\varepsilon<F(x^0)-F_*$ and set
$\ell=\log\bigl(4(F(x^0)-F_*)/\varepsilon\bigr)$. Choose an integer
horizon satisfying
\[
\begin{aligned}
T&\ge2M,\\
T&\ge\frac{128L\ell}{\mu^2\varepsilon}
 \Biggl[2+\left(\tfrac{25}{2}+12\log M\right)H\\
&\hspace{26mm}
 +13M\max\left\{4,\frac{2048\rho^2\sigma^2}{\mu^2\varepsilon^2}\right\}
 \Biggr].
\end{aligned}
\]
Using its actual $K_T=\min_s m_s\lfloor T/m_s\rfloor$, choose
\begin{equation}
\boxed{\begin{gathered}
\theta=1-e^{-\ell/K_T},\qquad
h=\frac{4\theta}{\mu(1-8H\theta)},\qquad
\alpha_s=\widehat\alpha(h),\\
\eta=\max\{2\norm{x^0},\,2Th\},\qquad
\gamma=\frac h\eta,\qquad \gamma_s=m_s\gamma.
\end{gathered}}
\label{eq:shared-optimized-prescription}
\end{equation}
The denominator is positive and all step and containment conditions
hold. Provided the assumptions, including expected KL at the gradient
evaluation points with the stated $\mu$, hold for this run, its actual
returned weights satisfy
\[
\E[F(x^{\mathrm{out}})-F_*]
<\left(\sqrt{4/5}+\frac1{384}\right)^2\varepsilon<\varepsilon.
\]
Choosing the smallest integer satisfying these horizon bounds gives
\[
\begin{aligned}
T=O\!\Bigg(&\max\left\{
 \frac{L[H(1+\log M)+M]}{\mu^2\varepsilon},\quad
 \frac{LM\rho^2\sigma^2}{\mu^4\varepsilon^3}\right\}\\
&\quad\times\log\frac{4(F(x^0)-F_*)}{\varepsilon}\Bigg),
\end{aligned}
\]
with common valid problem constants across the accuracy-dependent runs.
Here the chosen radius enforces containment without requiring the
logarithmic entry in~\eqref{eq:radius} to dominate $2\norm{x^0}$.
\end{corollary}

\begin{proof}
For this proof only, write $q=1-\alpha\in[3/4,1)$,
$\lambda=-\log q\ge\alpha$, and $C_{t,j}=\max_s c_{s,j}$. We prove
\begin{equation}
\sum_j C_{t,j}\le2+\log M,\qquad
\sum_j|j-t|C_{t,j}\le\frac{2M}{\alpha},\qquad
\sum_j C_{t,j}^2\le2\alpha,
\label{eq:shared-kernel-sums}
\end{equation}
where sample sums run from $0$ to $T-1$. For $j\le t$, put $r=t-j$.
The floor difference is at least $r/m_s-1$, so
\[
C_{t,t-r}\le\frac\alpha q \phi(r),\qquad
\phi(x)=\sup_{1\le m\le M}\frac1m e^{-\lambda x/m}.
\]
The supremum over real $m$ bounds the discrete coefficients. Maximizing
in $m$ gives the decreasing envelope
\[
\phi(x)=\begin{cases}
e^{-\lambda x},&0\le\lambda x\le1,\\
(e\lambda x)^{-1},&1\le\lambda x\le M,\\
M^{-1}e^{-\lambda x/M},&\lambda x\ge M.
\end{cases}
\]
For $M=1$ the middle interval reduces to a point. For $j=t+r>t$,
a nonzero coefficient lies in the same window as $t$, hence
$m_s\ge r+1$ and
\[
C_{t,t+r}\le\frac{\alpha}{r+1}\quad(1\le r\le M-1),\qquad
C_{t,t+r}=0\quad(r\ge M).
\]
Thus future indices contribute at most $\alpha\log M$,
$\alpha(M-1)$, and $\alpha^2$ to the three sums, respectively, using
$\sum_{r=1}^{M-1}(r+1)^{-1}\le\log M$ and
$\sum_{r=1}^{M-1}(r+1)^{-2}\le1$.

The envelope bounds the discrete gradient weights at each age $r$.
Integrating it bounds their total mass, age-weighted mass, and sum of
squares. Its $1/x$ segment contributes a $\log M$ term:
\[
\begin{aligned}
\sum_{r\ge0}\phi(r)&\le1+\int_0^\infty \phi(x)\,dx
 =1+\frac{1+e^{-1}\log M}{\lambda},\\
\sum_{r\ge0}r\phi(r)&\le\int_0^\infty(x+1)\phi(x)\,dx
 =\frac{1+3e^{-1}(M-1)}{\lambda^2}
  +\frac{1+e^{-1}\log M}{\lambda},\\
\sum_{r\ge0}\phi(r)^2&\le1+\int_0^\infty \phi(x)^2\,dx
 =1+\frac{1+e^{-2}(1-M^{-1})}{2\lambda}.
\end{aligned}
\]
For the age sum, integrate $(x+1)\phi(x)\ge r\phi(r)$ over $[r-1,r]$
for each $r\ge1$. These are bounds on deterministic sums, with no change
to the discrete updates. Using $q\ge3/4$, $\lambda\ge\alpha$, and
$\alpha\le1/4$, the total mass is at most
\[
\frac\alpha q\left(1+\frac{1+e^{-1}\log M}{\lambda}\right)
 +\alpha\log M
\le\frac53+\left(\frac4{3e}+\frac14\right)\log M
\le2+\log M.
\]
For the age sum, use $1+3e^{-1}(M-1)\le9M/8$ and
$1+e^{-1}\log M\le M$ to obtain
\[
\frac\alpha q\left(
 \frac{1+3e^{-1}(M-1)}{\lambda^2}
 +\frac{1+e^{-1}\log M}{\lambda}\right)+\alpha(M-1)
\le\left(\frac32+\frac13+\frac1{16}\right)\frac M\alpha
<\frac{2M}{\alpha}.
\]
For the sum of squared coefficients, $e^{-2}\le1/4$ gives
\[
\left(\frac\alpha q\right)^2
 \left(1+\frac{1+e^{-2}(1-M^{-1})}{2\lambda}\right)+\alpha^2
\le\frac{16}{9}\alpha\left(\frac14+\frac58\right)+\frac\alpha4
=\frac{65}{36}\alpha<2\alpha.
\]
This proves~\eqref{eq:shared-kernel-sums} for every integer $M\ge1$.

\paragraph{Initialization bias and gradient drift.}
Put $\beta=1-(1-\alpha)^{1/M}$. The tangent bound gives
$\beta\ge\alpha/M$, and $k_s+1\ge(t+1)/m_s\ge(t+1)/M$ gives
\[
\max_s q^{k_s+1}\le q^{(t+1)/M}=(1-\beta)^{t+1}.
\]
As in~\eqref{ema:initial-drift},
$t(1-\beta)^{t+1}\le1/(2\beta)\le M/(2\alpha)$.
Now $w_{t,j}=\gamma C_{t,j}$ and
$p_t\le\gamma(1-\beta)^{t+1}$. Inserting these bounds and
\eqref{eq:shared-kernel-sums} into the general tracking expression gives
\[
\begin{aligned}
\mathcal E_t\le\gamma\Big[&(1-\beta)^{t+1}\norm{\nabla F(x^0)}_*\\
&+6L\eta\gamma\left(H(1+\log M)+\frac M\alpha\right)
 +\sqrt2\rho\sigma\sqrt\alpha\Big].
\end{aligned}
\]
Substitution into the general loss recurrence and a finite geometric
sum for its constant forcing give
\[
\begin{aligned}
\E[F(z^{K_T})-F_*]\le{}&(1-c)^{K_T}\bigl(F(x^0)-F_*\bigr)\\
&+\frac{L\eta^2\gamma^2}{c}
 \left(2+\left(\tfrac{25}{2}+12\log M\right)H
       +\frac{12M}{\alpha}\right)[1-(1-c)^{K_T}]\\
&+\frac{2\sqrt2\eta\gamma\rho\sigma}{c}
 \sqrt\alpha[1-(1-c)^{K_T}]\\
&+2\eta\gamma\norm{\nabla F(x^0)}_*
 \sum_{t=0}^{K_T-1}(1-c)^{K_T-1-t}(1-\alpha)^{(t+1)/M}.
\end{aligned}
\]

\paragraph{Absorbing the initial momentum error.}
At the deterministic initial read, expected KL and smoothness give
\[
\mu\bigl(F(x^0)-F_*\bigr)\le\norm{\nabla F(x^0)}_*,\qquad
\norm{\nabla F(x^0)}_*^2\le2L\bigl(F(x^0)-F_*\bigr).
\]
As in~\eqref{eq:initial-feasibility}, these imply
$\mu^2(F(x^0)-F_*)\le2L$ and
$\mu\norm{\nabla F(x^0)}_*\le2L$. For the second claim, if the
gradient norm is nonzero substitute the first inequality into the
second and divide by that norm; the zero case is immediate.

Using $\beta\ge\alpha/M$ and $0<c\le1$, the initialization
convolution in the preceding finite-horizon bound satisfies
\[
\begin{aligned}
&2h\norm{\nabla F(x^0)}_*
 \sum_{t=0}^{K_T-1}(1-c)^{K_T-1-t}(1-\beta)^{t+1}\\
&\qquad\le\frac{2h\norm{\nabla F(x^0)}_*}{\beta}
 \le\frac{4LhM}{\mu\alpha}
 \le\frac{4Lh(1+2\mu hH)}{\mu}\frac M\alpha.
\end{aligned}
\]
Dropping the factors $1-(1-c)^{K_T}\le1$ in the constant forcing
terms and inserting $c=\mu h/[4(1+2\mu hH)]$ proves
\eqref{eq:shared-relaxed-bound}. Thus the coefficient $13$ includes
the initialization contribution; this step is a relaxation of the
finite convolution, not an improvement of its constants.

\paragraph{Parameter choices and accuracy.}
Apply the shared tuning argument with
\[
\kappa=1,\qquad A=2+\left(\tfrac{25}{2}+12\log M\right)H,\qquad
B=13M,\qquad C=8\sqrt2.
\]
The minimizer yields $\widehat\alpha(h)$, and substituting these values into
\eqref{eq:shared-tuning-comparison} and the horizon gives the stated choices
and output accuracy. Expanding
$1/\alpha_\varepsilon=\max\{4,2048\rho^2\sigma^2/(\mu^2\varepsilon^2)\}$
in the horizon gives the complexity order. The baseline $2M$ and the
constant in $P$ are absorbed using $\mu^2\varepsilon<2L$, $\ell>\log4$, and
$H(1+\log M)+M\ge M\ge1$.
\end{proof}

\begin{corollary}[Square-root learning rates with shared momentum]
\label{cor:sqrt-shared}
Use
$\gamma_s=\gamma\sqrt{m_s}$, $\alpha_s=\alpha\in(0,1/4]$,
$\eta,\gamma>0$, and $h=\eta\gamma$. Suppose Assumptions~\ref{ass:smooth}--\ref{ass:noise}
hold for this run, and
\[
T\ge M,\qquad \norm{x^0}\le\eta/2,\qquad
T\gamma\le\tfrac12,\qquad 0<\frac{\mu h}{\sqrt M}\le4.
\]
An explicit relaxed bound for $\E[F(z^{K_T})-F_*]$ is
\begin{equation}
\begin{aligned}
\mathcal B_z={}&
 \left(1-\frac{\mu h}{4\sqrt M(1+2\mu hH)}\right)^{K_T}
 \bigl(F(x^0)-F_*\bigr)\\
&+\frac{4Lh(1+2\mu hH)\sqrt M}{\mu}
 \left(2+\frac{41}{2}H+\frac{22\sqrt M}{\alpha}\right)\\
&+\frac{16\rho\sigma(1+2\mu hH)\sqrt M}{\mu}\sqrt\alpha.
\end{aligned}
\label{eq:sqrt-shared-bound}
\end{equation}
The actual returned model satisfies
\[
\E[F(x^{\mathrm{out}})-F_*]
\le\left(\sqrt{\mathcal B_z}+\sqrt{L/2}\,2h(M-1)\right)^2.
\]
For fixed $h$, the exact minimizer of this relaxed bound over
$0<\alpha\le1/4$ is
\[
\widehat\alpha_{\sqrt{\cdot}}(h)=
\begin{cases}
\displaystyle\min\left\{\frac14,
 \left(\frac{11Lh\sqrt M}{\rho\sigma}\right)^{2/3}\right\},&\sigma>0,\\[2pt]
\displaystyle\frac14,&\sigma=0.
\end{cases}
\]

For $0<\varepsilon<F(x^0)-F_*$, let
$\ell=\log\bigl(4(F(x^0)-F_*)/\varepsilon\bigr)$ and choose an integer
horizon satisfying
\[
\begin{aligned}
T&\ge2M,\\
T&\ge\frac{128LM\ell}{\mu^2\varepsilon}
 \Biggl[2+\frac{41}{2}H\\
&\hspace{24mm}
 +22\sqrt M\max\left\{4,
 \frac{4096M\rho^2\sigma^2}{\mu^2\varepsilon^2}\right\}\Biggr].
\end{aligned}
\]
Using its actual $K_T$, take
\begin{equation}
\boxed{\begin{gathered}
\theta=1-e^{-\ell/K_T},\qquad
h=\frac{4\sqrt M\,\theta}{\mu(1-8\sqrt M H\theta)},\qquad
\alpha_s=\widehat\alpha_{\sqrt{\cdot}}(h),\\
\eta=\max\{2\norm{x^0},\,2Th\},\qquad
\gamma=\frac h\eta,\qquad \gamma_s=\gamma\sqrt{m_s}.
\end{gathered}}
\label{eq:sqrt-shared-prescription}
\end{equation}
The denominator is positive and all step and containment conditions
hold. Provided the assumptions, including expected KL with the stated
$\mu$, hold for this prescribed run, the actual output satisfies
\[
\E[F(x^{\mathrm{out}})-F_*]
<\left(\sqrt{4/5}+\frac1{384}\right)^2\varepsilon<\varepsilon.
\]
Choosing the smallest such integer horizon gives
\[
\begin{aligned}
T=O\!\Bigg(&\max\left\{
 \frac{LM(H+\sqrt M)}{\mu^2\varepsilon},\quad
 \frac{LM^{5/2}\rho^2\sigma^2}{\mu^4\varepsilon^3}\right\}\\
&\quad\times\log\frac{4(F(x^0)-F_*)}{\varepsilon}\Bigg),
\end{aligned}
\]
with common valid problem constants across the accuracy-dependent runs.
\end{corollary}

\begin{proof}
For this proof only, put $\kappa=\sqrt M$, $q=1-\alpha$, and
$\lambda=-\log q\ge\alpha$. The effective rates obey
$\underline\gamma=\gamma/\kappa$ and
$\overline\gamma\le\gamma$. Thus the stated conditions imply those of
Theorem~\ref{thm:stagewise-general}. Equality
$\overline\gamma=\gamma$ holds when some $m_s=1$, as in PipeTempo;
it is not required below.

\paragraph{Weighted gradient coefficients.}
At each $t<K_T$, define
\[
C_j=\max_s\frac{c_{s,j}}{\sqrt{m_s}},\qquad
\pi_t=\max_s\frac{q^{k_s+1}}{\sqrt{m_s}}.
\]
Then the coefficients in the general bound are
$w_{t,j}=\gamma C_j$ and the general missing-mass coefficient is
$\gamma \pi_t$. The factor $m_s^{-1/2}$ is retained before maximizing
across stages. For $j\le t$, write $r=t-j$. The floor-difference
estimate used in the proof of Corollary~\ref{cor:stagewise-shared} gives
\[
C_{t-r}\le\frac\alpha q \phi(r),\qquad
\phi(x)=\sup_{1\le m\le M}m^{-3/2}e^{-\lambda x/m}.
\]
For $j=t+r>t$, a nonzero coefficient requires $m_s\ge r+1$, so
\[
C_{t+r}\le\frac{\alpha}{(r+1)^{3/2}}
 \mathbf 1_{\{1\le r\le M-1\}}.
\]
Maximizing over real $m$ enlarges the discrete envelope and yields
\[
\phi(x)=
\begin{cases}
e^{-\lambda x},&0\le\lambda x\le3/2,\\
\left(\dfrac{3}{2e\lambda x}\right)^{3/2},
 &3/2\le\lambda x\le3M/2,\\
M^{-3/2}e^{-\lambda x/M},&\lambda x\ge3M/2.
\end{cases}
\]
The middle interval reduces to a point when $M=1$. Direct integration
of these three pieces gives
\[
\begin{aligned}
\int_0^\infty \phi(x)\,dx
 &=\frac{1+2e^{-3/2}(1-M^{-1/2})}{\lambda}
 \le\frac{3}{2\lambda},\\
\int_0^\infty x\phi(x)\,dx
 &=\frac{1+7e^{-3/2}(\kappa-1)}{\lambda^2}
 \le\frac{8\kappa}{5\lambda^2},\\
\int_0^\infty \phi(x)^2\,dx
 &=\frac{1+\tfrac12 e^{-3}(1-M^{-2})}{2\lambda}
 \le\frac{41}{80\lambda}.
\end{aligned}
\]
Here $2e^{-3/2}<1/2$, $7e^{-3/2}<8/5$, and $e^{-3}<1/20$.
Because $\phi$ is decreasing, its sum and sum of squares are at most
their respective integrals plus the value at zero. For the age sum, use
$\sum_{r\ge0}r\phi(r)\le\int_0^\infty(x+1)\phi(x)dx$, as in the proof of
Corollary~\ref{cor:stagewise-shared}.
Also
$\sum_{n=2}^M n^{-1/2}\le2\kappa$,
$\sum_{n=2}^{\infty}n^{-3/2}\le2$, and
$\sum_{n=2}^{\infty}n^{-3}\le1/2$.
Using $q\ge3/4$ and $\alpha\le1/4$ therefore gives
\[
\begin{aligned}
\sum_j C_j&\le\frac73+2\alpha\le\frac{17}{6},\\
\sum_j|j-t|C_j
 &\le\frac{32\kappa}{15\alpha}+2+2\alpha\kappa,\\
\sum_j C_j^2
 &\le\frac{16}{9}\alpha\left(\alpha+\frac{41}{80}\right)
       +\frac{\alpha^2}{2}
 \le\frac{533}{360}\alpha<4\alpha.
\end{aligned}
\]
All sums contain only admitted indices $0\le j<T$.

For each stage, with $\beta_s=1-q^{1/m_s}\ge\alpha/m_s$, the
geometric estimate from~\eqref{ema:initial-drift} gives
\[
t\pi_t\le\max_s\frac1{2\beta_s\sqrt{m_s}}
\le\frac{\kappa}{2\alpha}.
\]
Thus
\[
t\pi_t+\sum_j|j-t|C_j
\le\frac{391\kappa}{120\alpha}<\frac{5\kappa}{\alpha}.
\]
The general tracking expression, with $\overline\gamma\le\gamma$,
now gives
\[
\begin{aligned}
\mathcal E_t\le\gamma\Bigl[
 &\pi_t\norm{\nabla F(x^0)}_*\\
 &+10Lh\left(H+\frac\kappa\alpha\right)
 +2\rho\sigma\sqrt\alpha\Bigr].
\end{aligned}
\]

\paragraph{Initial momentum and the relaxed loss bound.}
We need a sum of the weighted missing mass, rather than its worst
stagewise geometric rate. Define
$\psi(x)=\sup_{1\le m\le M}m^{-1/2}e^{-\lambda x/m}$.
Since $k_s+1\ge t/m_s$, we have $\pi_t\le \psi(t)$. Maximizing and
integrating the three pieces, now with power $1/2$, gives
\[
\int_0^\infty \psi(x)\,dx
=\frac{1+2e^{-1/2}(\kappa-1)}{\lambda}
\le\frac{5\kappa}{4\lambda}.
\]
Consequently,
\[
\sum_{t=0}^{K_T-1}\pi_t
\le1+\int_0^\infty \psi(x)\,dx
\le\frac{3\kappa}{2\alpha}.
\]
The KL assumption at $y^0=x^0$ and smoothness imply
$\mu\norm{\nabla F(x^0)}_*\le2L$, as before.
The contraction $c$ in Theorem~\ref{thm:stagewise-general} is at least
\[
c_0=\frac{\mu h}{4\kappa(1+2\mu hH)}.
\]
It satisfies $0<c_0\le1$. Since expected loss gaps and all forcing
terms are nonnegative, we may replace the actual contraction by
$c_0$ and bound $\overline\gamma$ by $\gamma$ in the general recurrence.
Inserting the tracking estimate gives
\[
\begin{aligned}
\E[F(z^{t+1})-F_*]\le{}&(1-c_0)\E[F(z^t)-F_*]\\
&+Lh^2\left(2+\frac{41}{2}H+\frac{20\kappa}{\alpha}\right)
 +4h\rho\sigma\sqrt\alpha
 +2h\pi_t\norm{\nabla F(x^0)}_*.
\end{aligned}
\]
Put $R=1+2\mu hH$. Summing the constant forcing with factor at most
$1/c_0$ and bounding the initialization convolution by $\sum_t \pi_t$
gives
\[
\begin{aligned}
\E[F(z^{K_T})-F_*]\le{}&(1-c_0)^{K_T}\bigl(F(x^0)-F_*\bigr)\\
&+\frac{4LhR\kappa}{\mu}
 \left(2+\frac{41}{2}H+\frac{20\kappa}{\alpha}\right)
 +\frac{16\rho\sigma R\kappa}{\mu}\sqrt\alpha
 +\frac{6Lh\kappa}{\mu\alpha}.
\end{aligned}
\]
Since $R\ge1$ and $\kappa\ge1$, the last term is at most
$\frac{4LhR\kappa}{\mu}\frac{2\kappa}{\alpha}$.
This proves~\eqref{eq:sqrt-shared-bound}. The final-model transfer
uses $\overline\gamma\le\gamma$ and gives the stated output bound.

\paragraph{Parameter choices and accuracy.}
Apply the shared tuning argument with
\[
\kappa=\sqrt M,\qquad A=2+\tfrac{41}{2}H,\qquad B=22\kappa,\qquad C=16.
\]
The minimizer yields $\widehat\alpha_{\sqrt{\cdot}}(h)$, and the comparison
coefficient and horizon give the stated choices. In this case
$P\ge41H/2$ yields $8\kappa H\theta\le1/82$ and $R\le82/81$.
The bound $P\ge88\kappa$ sharpens the transfer estimate
\eqref{eq:shared-tuning-transfer} to $49\sqrt\varepsilon/33792$ for $M>1$.
Together with the relaxed loss bound, this proves the stated output accuracy.
Expanding $1/\alpha_\varepsilon=\max\{4,4096M\rho^2\sigma^2/(\mu^2\varepsilon^2)\}$
in the horizon gives the complexity order. The baseline $2M$ and the constant
in $P$ are absorbed using $\mu^2\varepsilon<2L$, $\ell>\log4$, and
$H+\sqrt M\ge1$.
\end{proof}

For $\sigma>0$, all four parameter choices yield leading stochastic
complexity $\widetilde O(\varepsilon^{-3})$ at fixed pipeline geometry
and problem constants, under the stated conditions and scalar tuning.

\subsection{Shared Nesterov momentum}
\label{app:nesterov}

We now use $\omega=1$ with a common coefficient $\alpha_s=\alpha$ across
stages. The coefficients in~\eqref{eq:momentum-coefficients} give the
tracking bound for both learning-rate profiles below. All coefficient
sums are over admitted indices $0\le j<T$.

\begin{corollary}[Linear learning rates with shared momentum]
\label{cor:nesterov-shared}
Use $\omega=1$ and $\gamma_s=m_s\gamma$ under the hypotheses of
Theorem~\ref{thm:stagewise-general}.
Let $\alpha_s=\alpha\in(0,1/4]$ and put $h=\eta\gamma$.
The relaxed bound~\eqref{eq:shared-relaxed-bound} holds with its noise
term replaced by
\[
\frac{8\sqrt5\rho\sigma(1+2\mu hH)}{\mu}\sqrt\alpha.
\]
At each fixed $h$, its exact scalar minimizer is
\[
\widehat\alpha_{\mathrm N}(h)=
\begin{cases}
\displaystyle\min\left\{\frac14,
 \left(\frac{13LhM}{\sqrt5\rho\sigma}\right)^{2/3}\right\},&\sigma>0,\\[2pt]
\displaystyle\frac14,&\sigma=0.
\end{cases}
\]
For $0<\varepsilon<F(x^0)-F_*$, let
$\ell=\log\bigl(4(F(x^0)-F_*)/\varepsilon\bigr)$ and choose an integer
horizon satisfying
\[
\begin{aligned}
T&\ge2M,\\
T&\ge\frac{128L\ell}{\mu^2\varepsilon}
 \Biggl[2+\left(\tfrac{25}{2}+12\log M\right)H\\
&\hspace{26mm}
 +13M\max\left\{4,\frac{5120\rho^2\sigma^2}{\mu^2\varepsilon^2}\right\}
 \Biggr].
\end{aligned}
\]
Using its actual $K_T$, take
\[
\boxed{\begin{gathered}
\theta=1-e^{-\ell/K_T},\qquad
h=\frac{4\theta}{\mu(1-8H\theta)},\qquad
\alpha_s=\widehat\alpha_{\mathrm N}(h),\\
\eta=\max\{2\norm{x^0},\,2Th\},\qquad
\gamma=\frac h\eta,\qquad \gamma_s=m_s\gamma.
\end{gathered}}
\]
The denominator is positive and all step and containment conditions hold.
The actual output satisfies the strict accuracy bound of
Section~\ref{app:parameters}. Choosing the smallest such integer horizon gives
\[
\begin{aligned}
T=O\!\Bigg(&\max\left\{
 \frac{L[H(1+\log M)+M]}{\mu^2\varepsilon},\quad
 \frac{LM\rho^2\sigma^2}{\mu^4\varepsilon^3}\right\}\\
&\quad\times\log\frac{4(F(x^0)-F_*)}{\varepsilon}\Bigg).
\end{aligned}
\]
This rate assumes common valid problem constants across the accuracy-dependent runs.
These guarantees require the assumptions, including expected KL with the
stated $\mu$, for the prescribed Nesterov run.
\end{corollary}

\begin{proof}
Write $h=\eta\gamma$.

\paragraph{Bounding the gradient coefficients.}
Fix $t<K_T$. With $C_j=\max_s c_{s,j}$ and
$D_j=\max_s(\alpha/m_s)\mathbf 1_{\{k_sm_s\le j<n_s(t)\}}$,
equation~\eqref{eq:momentum-coefficients} gives
$\max_s\widetilde c_{s,j}\le C_j+D_j$.
A current-window coefficient at distance $r=|j-t|$
requires $m_s\ge r+1$, so
\[
D_j\le\frac{\alpha}{r+1}\mathbf 1_{\{r\le M-1\}}.
\]
Thus
\[
\sum_jD_j\le\alpha(1+2\log M),\qquad
\sum_j|j-t|D_j\le2\alpha(M-1),\qquad
\sum_jD_j^2\le\frac52\alpha^2.
\]
For the last bound, use
$\sum_{n=2}^{\infty}n^{-2}\le1/4+\int_2^\infty x^{-2}dx=3/4$.
Combining with~\eqref{eq:shared-kernel-sums} and
$(C_j+D_j)^2\le(3/2)C_j^2+3D_j^2$ gives
\[
\begin{aligned}
\sum_j(C_j+D_j)&\le\frac94+\frac32\log M
 \le3(1+\log M),\\
\sum_j|j-t|(C_j+D_j)&\le\frac{2M}{\alpha}+2\alpha(M-1),\\
\sum_j(C_j+D_j)^2&\le3\alpha+\frac{15}{2}\alpha^2
 \le\frac{39}{8}\alpha<5\alpha.
\end{aligned}
\]

\paragraph{Initialization, drift, and noise.}
The Nesterov missing mass is no larger than the EMA missing mass.
With $\beta=1-(1-\alpha)^{1/M}\ge\alpha/M$, it is at most
$(1-\beta)^{t+1}$ and satisfies
$t(1-\beta)^{t+1}\le M/(2\alpha)$. The total age bound is at most
\[
\frac{2M}{\alpha}+2\alpha(M-1)+\frac{M}{2\alpha}
\le\frac{21M}{8\alpha}<\frac{3M}{\alpha}.
\]
The general tracking expression therefore gives
\[
\begin{aligned}
\widetilde{\mathcal E}_t\le\gamma\Bigl[
 &(1-\beta)^{t+1}\norm{\nabla F(x^0)}_*\\
 &+6Lh\bigl(H(1+\log M)+M/\alpha\bigr)
 +\sqrt5\rho\sigma\sqrt\alpha\Bigr].
\end{aligned}
\]

\paragraph{Parameter choices and accuracy.}
The initialization and drift envelopes are those used in
Corollary~\ref{cor:stagewise-shared}. Its initialization convolution is
bounded by $M/\alpha$, and $\mu\norm{\nabla F(x^0)}_*\le2L$ at the initial
read gives the same drift coefficient $13M/\alpha$. The noise coefficient
in the tracking bound is $\sqrt5$. The resulting relaxed loss bound has
the form~\eqref{eq:shared-tuning-form} with
\[
\kappa=1,\qquad A=2+\bigl(\tfrac{25}{2}+12\log M\bigr)H,\qquad
B=13M,\qquad C=8\sqrt5.
\]
The shared tuning calculation gives $\widehat\alpha_{\mathrm N}(h)$ and
the prescribed horizon through~\eqref{eq:shared-tuning-comparison}, since
$16C^2=5120$. It gives $\mathcal B_z<4\varepsilon/5$ and
the transfer bound~\eqref{eq:shared-tuning-transfer}, proving the stated
accuracy at the final weights. Expanding the maximum in the horizon gives
the rate.
\end{proof}

\begin{corollary}[Square-root learning rates with shared momentum]
\label{cor:nesterov-sqrt-shared}
Use $\gamma_s=\gamma\sqrt{m_s}$ and $\alpha_s=\alpha\in(0,1/4]$
under the conditions of Corollary~\ref{cor:sqrt-shared},
for the Nesterov run ($\omega=1$).
Its finite bound, parameter choices, convergence rate, and guarantee for
the final weights also hold for this run.
These guarantees require the assumptions, including expected KL with the
stated $\mu$, for the prescribed Nesterov run.
\end{corollary}

\begin{proof}
Use the weighted EMA envelope $C_j$ and missing-mass
coefficient $\pi_t$ from the proof of Corollary~\ref{cor:sqrt-shared}.
The weighted current-window coefficient satisfies, for $r=|j-t|$,
\[
D_j:=\max_s\frac{\alpha}{m_s^{3/2}}
 \mathbf 1_{\{k_sm_s\le j<n_s(t)\}}
\le\frac{\alpha}{(r+1)^{3/2}}
 \mathbf 1_{\{r\le M-1\}}.
\]
Its mass, age, and squared mass are at most
$5\alpha$, $4\alpha\sqrt M$, and $2\alpha^2$, respectively.
The Nesterov missing mass is no larger than the EMA missing mass.
Thus, writing $\kappa=\sqrt M$ and using the bounds on $C_j$ already
proved in that corollary's proof,
\[
\begin{aligned}
\sum_j(C_j+D_j)&\le\frac{49}{12}<5,\\
t\pi_t+\sum_j|j-t|(C_j+D_j)
 &\le\frac{421\kappa}{120\alpha}<\frac{5\kappa}{\alpha},\\
\sum_j(C_j+D_j)^2
 &\le2\sum_jC_j^2+2\sum_jD_j^2
 \le\frac{713}{180}\alpha<4\alpha.
\end{aligned}
\]
These give the same bound on the momentum error with drift coefficient
$10$ and noise coefficient $2$ used for
\eqref{eq:sqrt-shared-bound}. The smaller missing mass also obeys the
same initialization-sum bound. The remaining steps of that proof
therefore apply to the Nesterov trajectory, including the
weaker contraction, containment, and final-model transfer.
\end{proof}

For $\sigma>0$, all three Nesterov parameter choices retain leading
stochastic complexity $\widetilde O(\varepsilon^{-3})$ at fixed pipeline
geometry and problem constants, under the stated conditions and scalar tuning.

\clearpage
\section{Toy experiments with prescribed parameters}
\label{app:toy-experiments}

We run the SCG algorithm with the prescribed parameters on a small problem whose
assumptions can be checked directly. We compare linear and square-root
learning rates with shared and stage-scaled momentum using the four
prescriptions in Section~\ref{app:stagewise-parameters}.

\paragraph{Problem.}
For $S$ stages, the full parameter vector is
$x=(x_1,\ldots,x_S)\in\mathbb R^{3S}$, with stage block
$x_s=(u_s,w_s,v_s)\in\mathbb R^3$ for $s=1,\ldots,S$.
We use Euclidean block norms and the product norm
$\norm{x}=\max_s\norm{x_s}_2$.
The averages $a(x),b(x)$ combine the two signal coordinates across stages.
With logistic loss $h(r)=\log(1+e^{-r})$, define
\begin{equation}
 \begin{aligned}
 a(x)&=\frac1S\sum_{s=1}^S u_s,\qquad
 b(x)=\frac1S\sum_{s=1}^S w_s,\\
 F(x)&=\tfrac12[h(a(x))+h(2b(x))],\qquad
 f(x;\xi)=F(x)+\frac{\sigma}{\sqrt S}\sum_s\xi_s v_s,
 \end{aligned}
 \label{eq:toy-turning}
\end{equation}
Here $\xi=(\xi_1,\ldots,\xi_S)$ is a random sign vector: its coordinates
independently equal $-1$ or $+1$, each with probability $1/2$.
A fresh vector is sampled independently at every microbatch, and
$\sigma\ge0$ controls the noise amplitude.
The sampled loss is $f(x;\xi)$ and its expectation is the loss
$F(x)=\mathbb E_\xi[f(x;\xi)]$. The stochastic gradient for stage $s$ is
\[
\nabla_s f(x;\xi)=\left(
 -\frac{1}{2S(1+e^{a(x)})},\;
 -\frac{1}{S(1+e^{2b(x)})},\;
 \frac{\sigma\xi_s}{\sqrt S}\right).
\]
The two logistic terms allow the direction of $\nabla F$ to change as the
weights move. The third coordinate adds noise without changing $F$.
It affects the update because the Euclidean LMO normalizes all three
components of the stage gradient estimate.
The factor $1/\sqrt S$ keeps the total Euclidean gradient-noise variance
equal to $\sigma^2$ as $S$ changes. Valid constants are
$L=1/2$, $\rho=\sqrt S$, and $F_*=0$.
All weights and momentum buffers start at zero, where
$F(x^0)=\log2$ and $\norm{\nabla F(x^0)}_*=\sqrt5/4$.
The signal components of every sampled gradient are negative.
Window averaging and EMA with $0<\alpha_s\le1$ preserve nonpositive
signal components in the momentum. Hence the Euclidean LMO,
$-d_s/\norm{d_s}_2$ for $d_s\ne0$ and zero otherwise, has nonnegative
signal components. Since $0<\gamma_s\le1$, the SCG update is a convex
combination that preserves $u_s,w_s\ge0$ by induction.
Every mixed read selects published weights, so $a,b\ge0$,
including at initialization.

For $r\ge0$, put $q=e^{-r}\in(0,1]$. Convexity of
$(1+q)\log(1+q)$ and its chord between $q=0,1$ give
$(1+q)\log(1+q)\le2q\log2$, hence
$p(r):=(1+e^r)^{-1}\ge h(r)/(2\log2)$.
At an actual gradient read $y$, abbreviate $a=a(y)$ and $b=b(y)$. Then
\[
\begin{aligned}
\norm{\nabla F(y)}_*
&=\tfrac12\sqrt{p(a)^2+4p(2b)^2}
 \ge\frac{p(a)+p(2b)}{2\sqrt2}\\
&\ge\frac{h(a)+h(2b)}{4\sqrt2\log2}
 =\mu\bigl(F(y)-F_*\bigr),
\qquad \mu=\frac1{2\sqrt2\log2}.
\end{aligned}
\]
This holds for every noise realization. Taking expectations verifies
Assumption~\ref{ass:kl} at every actual gradient read, with the same $\mu$
throughout the runs.

\paragraph{Algorithm and parameters.}
We use Algorithm~\ref{alg:pipeline} with the causal reads in~\eqref{eq:reads},
$\delta_s=S-s$, and $m_s=\max\{1,\delta_s\}$.
At each microbatch, both averages in~\eqref{eq:toy-turning} are computed
from the same mixed model $y^t$, and we evaluate the full gradient
$\nabla f(y^t;\xi^t)$ there. Each complete accumulation window gives one
average gradient, one EMA update, and one SCG update with the
Euclidean LMO. We use stable evaluations of the logistic loss and gradient.
The four choices combine $\gamma_s=m_s\gamma$ or
$\gamma_s=\sqrt{m_s}\gamma$ with shared momentum $\alpha_s=\alpha$ or
stage-scaled momentum $\alpha_s=1-(1-\alpha)^{m_s}$.

We use $S\in\{4,8,16,32,64\}$, noise $\sigma=10^{-3}$,
and loss target $\varepsilon=0.2$.
The smaller noise lets us observe target crossings in short CPU runs.
For every depth and choice, we compute all parameters from
its own prescription:
\eqref{eq:radius}--\eqref{eq:budget} with $\omega=0$ for linear rates with
stage-scaled momentum, \eqref{eq:shared-optimized-prescription} for linear rates with
shared momentum, \eqref{eq:sqrt-shared-prescription} for square-root rates
with shared momentum, and \eqref{eq:toy-sqrt-scaled-prescription}
for square-root rates with stage-scaled momentum.
We use the stated radius and the smallest prescribed integer horizon $T$;
when the radius is given by a lower bound, we take equality.
Every formula uses the actual $S$, $\sigma$, and target $\varepsilon=0.2$.
No optimizer parameter is tuned. The prescribed $T$ sets the learning
rate before training and is not replaced by the observed time to the target.

Each choice uses three seeds on CPU. At each depth, the same random signs
are used across the four choices.
We evaluate the loss at actual published weights after every microbatch
and report the first microbatch at which the average loss of the three
seeds is at most $0.2$. This measured average is distinct from the expected
loss in the theorem. Runs stop after every seed and their average have
reached the target, subject to a limit of
$\min\{T,20\text{ million}\}$ microbatches. The reported first crossing
is recorded at the exact microbatch.
One microbatch is one stochastic full-model gradient; stage $s$ makes
$\lfloor n/m_s\rfloor$ updates after $n$ microbatches.

\paragraph{Results.}
At $\sigma=10^{-3}$, both linear-rate choices reach the target at every
depth (Table~\ref{tab:toy-depth-hits}). Linear rates with stage-scaled
momentum are fastest in every row, taking 25,422 microbatches at $S=4$
and 558,549 at $S=64$. Shared momentum takes 71,628 and 4,525,380,
respectively. The square-root choices become more costly as depth grows.
For every reached setting, all three individual first-crossing
counts equal the reported average-loss crossing.

\begin{table}[!htbp]
\centering
\begin{tabular}{@{}r rrrr@{}}
\toprule
$S$ & Linear/stage-scaled & Linear/shared & Sqrt/stage-scaled & Sqrt/shared \\
\midrule
4 & \textbf{25,422} & 71,628 & 53,513 & 148,971 \\
8 & \textbf{60,964} & 208,086 & 256,375 & 1,619,421 \\
16 & \textbf{132,048} & 521,910 & 1,099,722 & 17,846,087 \\
32 & \textbf{274,213} & 1,454,550 & 6,259,168 & $>20\mathrm M$ \\
64 & \textbf{558,549} & 4,525,380 & $>20\mathrm M$ & $>20\mathrm M$ \\
\bottomrule
\end{tabular}
\caption{Microbatches until the average loss of three seeds reaches $0.2$,
with noise $\sigma=10^{-3}$. Every entry uses its own complete parameter
prescription at the stated $S$, with $\varepsilon=0.2$ in the formulas and as the loss
target. Bold marks the lowest count in each row. The entry $>20\mathrm M$
means the target was not reached within 20 million microbatches.}
\label{tab:toy-depth-hits}
\end{table}

\end{document}